%% file: main.tex
\documentclass{article}

\usepackage[english]{babel}

\usepackage[margin=1.2in]{geometry}
\usepackage{setspace}
\usepackage{graphicx} 
\usepackage{url}

\usepackage{nicefrac}
\usepackage{amssymb,latexsym,amsfonts,amsmath,amsthm}
\usepackage{color}
\usepackage{enumerate}
\usepackage{enumitem}
\usepackage{algorithm}
\usepackage{algorithmic}
\usepackage{bm}
\usepackage{subfigure} 
\usepackage{wrapfig}

\usepackage{mathtools}
\usepackage[titletoc,title]{appendix}
\usepackage[T1]{fontenc}
\usepackage{dsfont}
\usepackage{bbm}

\usepackage{url}
\usepackage[font=small,labelfont=bf]{caption}
\usepackage{hyperref} 
\usepackage{cleveref}
\usepackage{thm-restate}
\usepackage{placeins}
\usepackage{natbib}
\usepackage{booktabs}
\usepackage{minitoc}
\usepackage{thmtools}
\usepackage{thm-restate}
\usepackage{multirow}

\newcommand{\vr}{\mathrm{Var}}

\let\hat\widehat

\theoremstyle{plain}
\newtheorem{theorem}{Theorem}[section]

\newtheorem{lemma}[theorem]{Lemma}

\theoremstyle{definition}
\newtheorem{definition}[theorem]{Definition}
\newtheorem{assumption}[theorem]{Assumption}
\theoremstyle{remark}
\newtheorem{remark}[theorem]{Remark}
\newtheorem*{theorem*}{Theorem}

\usepackage[textsize=tiny]{todonotes}

\usepackage{enumitem}
\setlist{leftmargin=2mm}

\newcommand{\Var}{\mathrm{Var}}

\title{Spatial Localized Approach for LLM Watermarks Detection under Human Edits}
\author{Saptaswa Manna \\
Indian Institute of Science, Bangalore.\\
\texttt{saptaswam@iisc.ac.in}
\and
Eeshan Modak  \\
Indian Institute of Science, Bangalore.\\
\texttt{eeshanvikra1@iisc.ac.in}
\and
Shubhada Agrawal  \\
Indian Institute of Science, Bangalore.\\
\texttt{shubhada@iisc.ac.in}
  \and
  Anant Raj \\
  Indian Institute of Science, Bangalore. \\
  \texttt{anantraj@iisc.ac.in} 
}

\begin{document}

\maketitle
\doparttoc
\faketableofcontents

\begin{abstract}
Detecting watermarked text generated by large language models is challenging when the text is partially edited by humans, resulting in a sparse and unevenly distributed watermark signal. These difficulties are amplified under high-temperature generation, where increased sampling randomness flattens token distributions and substantially reduces the effectiveness of global detection statistics. We propose a localized score-based detection method that addresses these challenges by concentrating on regions of the text where watermark signal remains informative. The approach learns token-level scores using probabilistic classification, adaptively selects windows with higher signal content, and applies bootstrap calibration for data-driven tuning. It does not require knowledge of the contamination rate or access to next-token probabilities, and applies to both sparse and constant contamination regimes. We show that, in the sparse setting, the proposed method achieves optimal detection rates, and that using learned scores instead of oracle scores, preserves these rates. Empirical results demonstrate reliable detection in high-temperature regimes where existing global methods lose power. 
\end{abstract}

\section{Introduction}
\label{intro}

As machine-generated text increasingly matches human quality, distinguishing human-written from LLM-generated content has become difficult, raising concerns for academic integrity, misinformation, and content authenticity. A leading approach to text attribution is \emph{statistical watermarking}, where an LLM embeds a hidden signature during text generation. Modern watermarking schemes act directly on the next-token prediction (NTP) distribution, enabling post-hoc statistical detection.  

Let $\mathcal W$ denote the vocabulary. At each time $t$, the token $X_t\in\mathcal{W}$ is sampled from the NTP distribution
\[
P_{t,w}=\mathbb{P}(X_t=w\mid X_{1:(t-1)}),\;\; w\in\mathcal{W}.
\]
\begin{figure}
\includegraphics[width=0.9\linewidth]{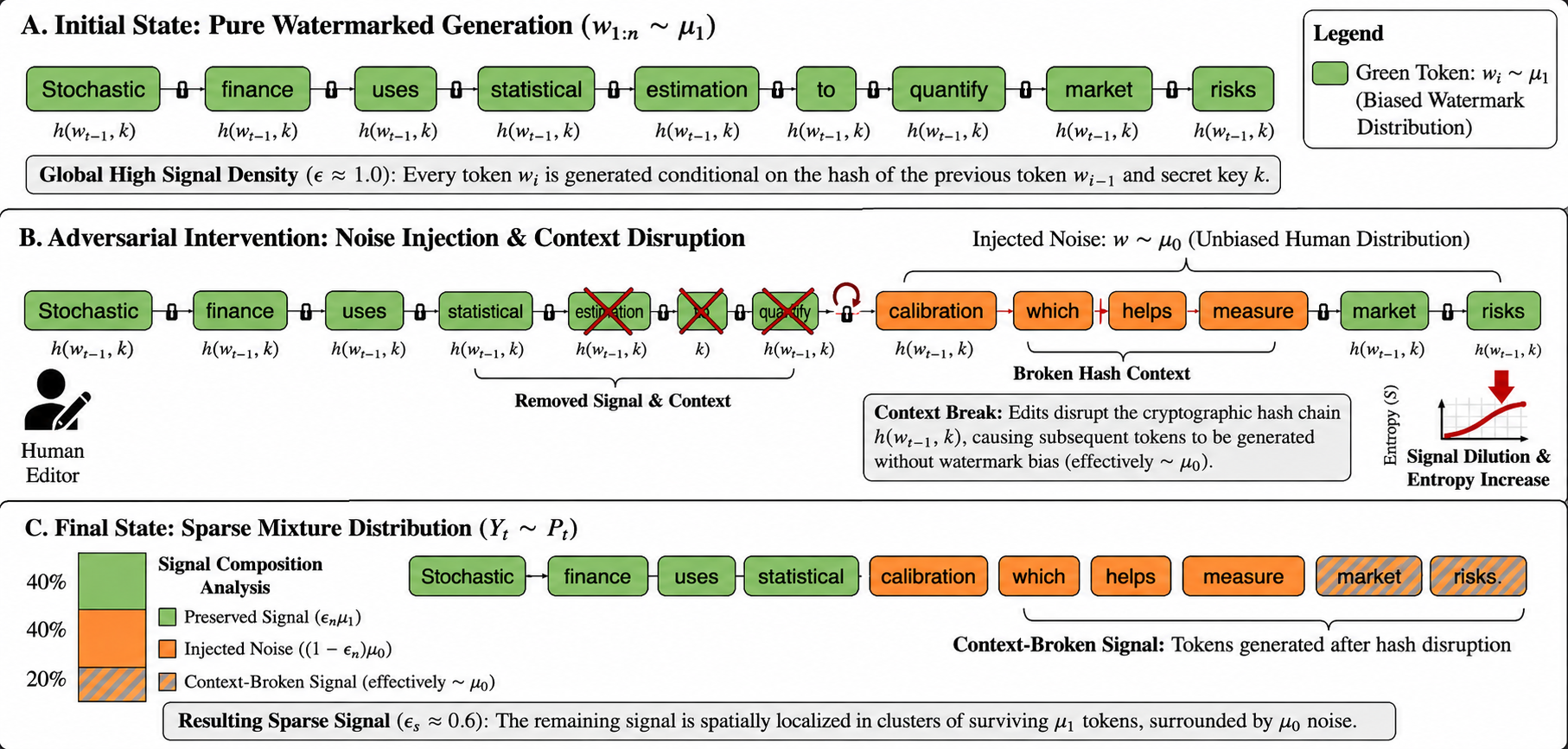}
\caption{Evolution of token-level watermark signal under adversarial human edits.}
\label{paraphrasing example}
\end{figure}
Watermarking modifies this sampling procedure using a secret key, preserving fluency while inducing verifiable statistical dependencies \citep{kirchenbauer2023watermark,aaronson2023watermarking,zhao2023provablerobustwatermarkingaigenerated,zhang2024remark}. One widely used construction is based on the Gumbel-Max trick \citep{aaronson2023watermarking}:
\[
X_t=\arg\max_{w\in\mathcal{W}}
\Bigl\{\log P_{t,w} - \log(-\log \zeta_{t,w})\Bigr\},
\quad \zeta_{t,w}\sim\mathrm{Unif}(0,1),
\]
Given the generated text and the secret key, the verifier reconstructs $\zeta_{t,w}$ and computes the so-called \emph{pivotal statistic} $Y_t=\zeta_{t,X_t}$, where $X_t$ is the actual sampled token. Under text generated independently of the secret key (e.g., human-written text), $Y_t\sim\mathrm{Unif}(0,1)$ i.i.d. and under watermarked text, the distribution of $Y_t$ is shifted in a $P_{t}$-dependent manner, favoring high-probability tokens. This enables statistical watermark detection without access to the model, prompt, or NTP probabilities \citep{aaronson2023watermarking,li2025robust}.

Existing detectors aggregate evidence globally, either by summing token-level scores (evidence) or by testing deviations of the empirical distribution of $\{Y_t\}$ from uniformity \citep{aaronson2023watermarking,kirchenbauer2023watermark,li2025robust}. In practice, such text is often paraphrased or locally edited, breaking the global cryptographic coupling and causing affected tokens to revert to the null distribution \citep{li2025robust}. Consequently, the verifier observes token-level statistics following a mixture model: 
\[
Y_t \sim (1-\epsilon_n)\,P_0+\epsilon_n\,P_{\text{wm},P_t},
\]
where $P_0=\mathrm{Unif}(0,1)$ and $P_{\text{wm},P_t}$ is the watermark-induced distribution for $Y_t$. The contamination level $\epsilon_n$ is generally unknown, may vanish with text length, and is typically spatially clustered. (For future mathematical expressions we write $a_n \asymp b_n$, meaning there exist constants $C_1,C_2>0$ such that $C_1 a_n \le b_n \le C_2 a_n$
for all $n$).

Detection is challenging across regimes: when $\epsilon_n$ is small, the watermark signal is sparse and noise-dominated; when $\epsilon_n$ is larger, global aggregation remains brittle to localized corruption. This challenge is exacerbated at high sampling temperatures, where NTP distributions flatten and the separation between $P_{\text{wm},P_t}$ and $P_0$ diminishes, causing global detectors to lose power even in the absence of edits \citep{li2025robust}.

These limitations motivate a localized detection perspective. Rather than aggregating weak evidence globally, we identify localized regions where the watermark signal remains informative and concentrate statistical power there. By exploiting the clustered anomalous evidence induced by human edits and operating directly on pivotal statistics, this approach remains effective under unknown contamination and high-temperature decoding.

\paragraph{Our key contributions:}
\begin{enumerate}[nosep,leftmargin=*]
\item \textbf{Localized detection under unknown contamination.} We propose a localized score-based test that exploits the spatial clustering induced by human edits (Algorithm \ref{alg:watermark_detection}). Combining distribution-free score learning, adaptive localization of signal-rich regions, and bootstrap-based tuning, the method achieves optimal detection efficiency in the sparse regime $\epsilon_n \asymp n^{-p}$ ($n$ is the number of tokens). While global divergence-based tests such as Tr-GoF \citep{li2025robust} are not tailored well to structured perturbations arising from high-temperature decoding and localized human edits, and can exhibit reduced power in such settings. Our procedure requires neither knowledge of the contamination level nor access to NTP distributions (Theorem \ref{prop:bootstrap_power_expression} and Theorem \ref{thm:detection_boundary}).

  \item 
  \textbf{Optimal efficiency and detection boundary.} In the sparse signal regime $\epsilon_n \asymp n^{-p}$, (for sparsity parameter $p$) we prove that the log-likelihood ratio score $h^*(y) = \log(\frac{dP_1}{dP_0}(y)),$ where $P_0$ is the null and $P_1$ the watermark-induced mixture distribution of pivotal statistic, achieves the maximum class-dependent efficiency among all score-based tests (Theorem \ref{prop:sum_suboptimal}). Also in sparse setting, we derive the detection boundary for testing, for our procedure (Theorem \ref{thm:detection_boundary}).

  \item 
  \textbf{Robust detection under high-temperature decoding.} We show that the localized test remains effective under high-temperature generation (decoding temperature $\tau \ge 0.5$), a regime where Tr-GoF exhibits severe Type~II error degradation \citep{li2025robust}. Learned score functions $\widehat{h}(Y_t)$ and adaptive $\delta$-neighborhood localization amplify residual watermark signal and enable powerful localized test statistics under high-temperature decoding (Theorem \ref{thm:swl_high_temp}), to have better stability of detection.
\end{enumerate}

\subsection{Related Works}
\label{sec:related_works}

Recent work on watermark detection has developed several complementary statistical approaches. \citet{li2025statistical} provide a clean hypothesis-testing formulation based on pivotal statistics and score functions, with Type~I error control without NTP access and a class-dependent efficiency criterion. Their framework is important because it shows that watermark detection can be cast rigorously as a calibrated statistical test; however, the resulting evidence is still aggregated globally, so localized watermark signal can be washed out when the text has been partially edited by humans.

\citet{li2025robust} address this contamination issue by modeling human edits as sparse perturbations and replacing additive aggregation with a truncated goodness-of-fit (Tr-GoF) statistic, parallel to the Higher Criticism literature \citep{DonohoJin2004, Caietal2011, CaiWu2014}. This is a meaningful step toward robustness under edits, but the test remains global in spirit: it asks whether the overall sample looks anomalous, rather than identifying where the informative region lies. Our algorithm, Spatial Windowed Localization (SWL), targets exactly this missing piece by localizing the evidence first and then aggregating it within localized windows, which makes it better suited to mixed human-LLM texts where the watermark survives only in contiguous regions.

A related line of work uses likelihood ratios or NTP-aware weighting. The likelihood-ratio approach~\citep{li2025likelihood} exploits token-level probabilities and can be highly powerful when the true next-token probabilities are available, though they later estimate the NTPs. Its main limitation is practical: it depends on prompt reconstruction or other model-specific information, which can be brittle under edits and expensive to estimate reliably. SWL avoids that dependence while retaining the same statistical-testing perspective, so it is more natural in settings where only the observed text is available.

Recent human-LLM detectors such as AdaDetectGPT~\citep{zhou2025adadetectgptadaptivedetectionllmgenerated} and FastDetectGPT~\citep{bao2024fastdetectgptefficientzeroshotdetection} improve detection through learned witness functions or approximations to likelihood-based statistics. These methods are effective for clean human-versus-LLM discrimination, but they are not designed for contaminated mixtures in which a passage may contain both generated and human-edited spans. By contrast, SWL is explicitly built for mixed content: it does not assume the watermark signal is spread uniformly across the text, and it therefore preserves power when the signal is spatially sparse.

There is also a separate literature on robustness at the generation side. Distortion-free watermarking~\citep{kuditipudi2024robustdistortionfreewatermarkslanguage} and semantic-invariant watermarking (SIR)~\citep{liu2024semanticinvariantrobustwatermark} improve robustness to paraphrasing, insertion, deletion, and semantic shifts. These methods are valuable, but they operate at the watermark-design stage and do not by themselves solve the detector-design problem for edited text. SWL is complementary: it addresses the detection side by recovering localized evidence even after human edits have disrupted the original watermark pattern.

Recent work has also considered watermark detection under post-generation edits. For example, combinatorial pattern-based watermarking was proposed for localization under a fixed pattern structure \cite{xie2025detecting}. Another line of work studies modification-sensitive \emph{reweight} watermarks and introduces dual detection of generation and modification via inconsistent-token statistics \cite{cai2025modification}. These methods are closely tied to their respective watermarking schemes, so we cite them here as complementary, scheme-specific developments rather than directly comparable general baselines.

Overall, the recurring limitation in prior work is that strong watermark evidence is often diluted once the text has been edited or mixed with human-written content. SWL addresses this limitation by combining localized aggregation with calibrated scoring, so that the detector concentrates on the region where evidence is actually present rather than averaging it away across the full text.

\subsection{Organization and Notation:} \label{sec:notation}
Section \ref{sec:background} introduce the watermarking problem and its formulation. Section~\ref{method} presents our framework(SWL) with localized neighborhood testing and data-driven width estimation. Section~\ref{further_discussion} analyzes detection power, optimality, and the detection boundary, and shows gains over Tr-GoF. Section~\cref{sec:expts} reports experiments, with proofs deferred to the appendix.
We will be using the following notation throughout the paper.

\begin{description}[leftmargin=2.8cm, labelwidth=2.5cm, labelsep=0.3cm, itemsep=1pt, parsep=0pt, topsep=2pt]

\item[$\zeta_{t,w}$] Key-dependent pseudorandom variable used by the Gumbel-Max watermark; $\zeta_t$ denotes the collection of key variables at position $t$.

\item[$Y_t$] Pivot statistic; $Y_t=Y(w_t,\zeta_t)$.

\item[$p_t$] Observed $p$-value associated with the observed pivot.

\item[$P_0$, $P_{\mathrm{wm}}$] Null and watermark-induced distribution of the pivot respectively.

\item[$\epsilon_n$] Fraction of watermark evidence remaining after human edits; $P_1=(1-\epsilon_n)P_0+\epsilon_nP_{\mathrm{wm}}$ denotes the mixture alternative.

\item[$K_s^+(F_n(r),F_0(r))$] Divergence kernel based on empirical CDF of the $p$-values and their null CDF.

\item[$r^*$] Estimated location of the strongest deviation from the null.

\item[$\delta$] Localization half-width; $I_{\mathrm{local}}=(r^*-\delta,r^*+\delta)$ is the resulting local window. And $\mathcal{I}_n$ be the set of positions localized by $I_{\mathrm{local}}$; $\mathcal I_n=\{t:p_t\in I_{\mathrm{local}}\},$ and  $n_{\mathrm{local}}=|\{t:p_t\in I_{\mathrm{local}}\}|.$

\item[$h(y)$, $\hat{h}$(y)] Score function and learned estimate of it respectively;

\item[$R_\mathcal{P}(h)$] Class-Dependent Efficiency of score function $h$, which measures how quickly Type~II error vanishes as $n \to \infty$.

\item[$\{\theta_0,\theta_1\}$, $\{V_0,V_1\}$] Means and variances of the localized score under $H_0$ and $H_1^{\mathrm{mix}}$, respectively.

\item[$\gamma_{n,\alpha}$] Critical value for a level-$\alpha$ test.


\item[$\lambda_n^{\mathrm{SWL}}$] Non-centrality parameter of SWL.

\item[$\lambda_n^{\mathrm{Tr}}(\tau),\lambda_n^{\mathrm{SWL}}(\tau)$] Temperature$(\tau)$-dependent non-centrality parameters of Tr-GoF and SWL.

\item[$p,q$] Sparsity and signal-strength tuning parameters, with
$\epsilon_n\asymp n^{-p},$ and
magnitude of the local watermark perturbation $(\Delta_n)\asymp n^{-q}.$

\item[$\pi_j^{(\tau)}$] Temperature-dependent softmax distribution under mechanism $j\in{0,1}$.

\end{description}

\section{Problem Formulation}
\label{sec:background}

To set up our watermark detection framework, we first introduce the standard statistical watermarking approach for LLMs. A model provider embeds a watermark into generated text using a secret key, denoted as $\texttt{Key}$. A user may edit the text, and a verifier who knows $\texttt{Key}$ but not the original text or model  decides whether the observed text is watermarked.
An LLM generates tokens $w_1,\ldots,w_n\in\mathcal{W}$. At position $t$, given context $w_{1:(t-1)}$, it computes a NTP distribution $P_t=(P_{t,w})_{w\in\mathcal{W}}$. To embed a watermark, the model computes $\zeta_t=\mathcal{A}(w_{(t-\kappa):(t-1)},\texttt{Key}),$ where $\mathcal{A}$ is a cryptographic hash and $\kappa$ is a fixed context length, and deterministically selects $w_t=S(P_t,\zeta_t)$ via a decoder $S$ implementing a deterministic sampling rule (e.g., Gumbel-Max). For analysis, $\{\zeta_t\}_{t=1}^n$ are modeled as i.i.d.\ samples from a reference distribution (e.g., uniform or Gumbel), reflecting the pseudo-randomness of the hash $\mathcal{A}$ \citep{kirchenbauer2023watermark,li2025statistical}.

Following \citet{li2025statistical}, detection is based on a pivotal statistic $Y_t=Y(w_t,\zeta_t),$ constructed so that $Y_t\sim P_0$. Classical detectors test
$H_0:\; Y_t\overset{\text{i.i.d.}}{\sim} P_0 
\quad\text{vs.}~
H_1:\; Y_t\sim P_{1,P_t},
$ and aggregate evidence via: $T=\sum_{t=1}^n h(Y_t)$,
for a score function $h$. Performance is characterized by the class-dependent efficiency \citep{li2025statistical}
\begin{align*}
    R_{\mathcal{P}}(h)
= -\inf_{\theta_e \ge0}\sup_{P\in\mathcal{P}}
\Big(\theta_e \mathbb{E}_0[h(Y)] + \log \mathbb{E}_{1,P}[e^{-\theta_e h(Y)}]\Big),
\end{align*}
\raggedbottom
where $\theta_e$ is the exponential tilting parameter, $\mathcal P$ is the collection of all possible NTP distributions, $E_{0}$ and $E_{1,P}$ represent the average with respect to $Y\sim P_{0}$ and $Y\sim P_{1, P_t}$ respectively.

In practice, human edits partially destroy the watermark. Modifying the context window yields $Y_t\sim P_0$, while unedited tokens satisfy $Y_t\sim P_{\text{wm}}$. (For notational simplicity, throughout the rest of the paper, we write $P_{\text{wm}}$ for $P_{\text{wm},P_t}$, the watermark-induced distribution of the pivot). For \(p\in(0,1)\), let \(\epsilon_n\asymp n^{-p}\) denote the unedited-token fraction, yielding the mixture testing problem
\begin{align*}
    H_0\!:\; Y_t\sim P_0
\quad\text{vs.}\quad
H_1^{\mathrm{mix}}\!:\; Y_t\sim (1-\epsilon_n)P_0+\epsilon_n P_{\text{wm}}.
\end{align*} 
Detectability depends on the sparsity parameter \(p\) and NTP regularity $\Delta_n=1-\max_{w\in\mathcal W}P_{t,w}\asymp n^{-q},\; q\in(0,1),$
where larger \(p\) gives sparser signals and larger q corresponds to less
regular NTP distributions due to being approximately degenerate, which weakens watermark signals.

\paragraph{Conditional probabilistic structure.}
We conduct the subsequent analysis conditional on the observed token sequence
$\mathbf{w}=(w_1,\ldots,w_n)$.
For the Gumbel-Max watermark, the verifier reconstructs key-dependent
variables $\{\zeta_{t,w}: t\in[1,n],\, w\in\mathcal{W}\}$, modeled as i.i.d.\
$\operatorname{Unif}(0,1)$ random variables. This choice is natural since
$-\log(-\log \zeta_{t,w})$ has the standard Gumbel distribution, and the choice preserves unbiased categorical sampling through the Gumbel-Max decoder, and yields a simple distribution-free uniform pivot under the human-written null. Hence
$X_t=\arg\max_{w\in\mathcal{W}}
\left\{\log P_{t,w}-\log(-\log\zeta_{t,w})\right\}$
samples from the next-token distribution. 
Operationally, given $\mathbf{w}$ and
$K$, the $\zeta_t$'s are deterministic and hence
$Y_t^{\mathrm{obs}}$ and $p_t$
are observed quantities. The collection of p-values is then used to determine the signal-rich local region $I_{\mathrm{local}}$, and we define
$J_t:=\mathbf{1}\{p_t\in I_{\mathrm{local}}\},\; t=1,\ldots,n.$
Thus, the observed localization produces a realized signal-rich interval $I_{\mathrm{local}}$ and realized
$J_t=\mathbf{1}\{p_t\in I_{\mathrm{local}}\}$. And as the token sequence is given, the signal rich region won't vary as signal will be traced for same LLM-generated tokens relative to human written ones.

Accordingly, the construction has two stages. First, the observed key realization and observed pivots are used to identify $I_{\mathrm{local}}$ and  $(J_t)_{t=1}^n$. Second, conditional on this realized selection, we analyze generic independent key-induced pivots $Y_t=Y(w_t,\zeta_t)$, where $\{\zeta_t\}_{t=1}^n$ are i.i.d.\ draws from the reference distribution. The quantities $I_{\mathrm{local}}$ and $(J_t)_{t=1}^n$ are retained from the observed localization and are not re-estimated in this conditional score analysis.
Consequently, the randomness in $Y_t=Y(w_t,\zeta_t)$ arises only through the theoretical randomization of $\zeta_t$, while $J_t$ remains fixed.

\section{Spatial Localized Approach for Detection}
\label{method}
We introduce a \emph{spatially localized} detection framework for heterogeneous watermark signals arising from human edits and high-temperature decoding.

\subsection{Spatial Windowed Localization: SWL Approach}
The proposed \emph{Spatial Windowed Localization} (SWL) method localizes watermark evidence by identifying signal-rich p-value windows and performing inference only within these regions, thereby filtering noise and concentrating power. The method is based on the likelihood-ratio score $h^*(y)=\log\frac{dP_1}{dP_0}(y),$ 
where \(P_0\) and \(P_1\) denote the pivot distributions under human and paraphrased-watermarked text, respectively. Since \(P_1\) is unknown, \(h^*\) is estimated offline via probabilistic classification~\citep{davison1997bootstrap,bickel1981some}. Proposition~\ref{prop:score_function_estimation} characterizes the resulting estimator \(\hat h\) learned from labeled training data \((Y_i,Z_i)_{i=1}^N\), where $Z_i\in\{0,1\}$ is label, indicating the presence of a watermark. 
\begin{restatable}{proposition}{LRSF}
\label{prop:score_function_estimation}

Given training data $\{(Y_i,Z_i)\}_{i=1}^N$, 
consider the logistic regression estimator
\begin{equation}
\widehat{h^*}(Y)= \hat h(Y)
\;=\; \log\frac{ {\hat{\mathbb{P}}}(Z=1\mid Y)}{1-\hat{\mathbb{P}}(Z=1\mid Y)},
\end{equation}
obtained by maximizing the likelihood

\begin{equation}
\label{lik_h}
  L(\omega,\mathfrak{b})
=\prod_{i=1}^N
\hat{\mathbb{P}}(Z_i\mid Y_i;\omega,\mathfrak{b})^{Z_i}
\bigl(1-\hat{\mathbb{P}}(Z_i\mid Y_i;\omega,\mathfrak{b})\bigr)^{1-Z_i},  
\end{equation}
where $\omega Y+\mathfrak{b}$ is the logit with weight parameter $w$ and bias $\mathfrak{b}$. Then, $\hat{h}(Y)$ serves as an estimate of the score function $h^*(Y) = \log \frac{P_1(Y)}{P_0(Y)}$ up to an additive constant given by the log-class-prior ratio, which does not affect the test statistic or its ranking.
\end{restatable}
Here, $\hat{\mathbb{P}}$ is the empirical estimate from the training data. Proof is given in the Appendix \ref{h_est}.
 
\begin{remark}
    The proposed score function $h^*$ is also optimal in terms of maximizing the class dependent efficiency $(R_{\mathcal{P}}(h))$, discussed in Theorem \ref{prop:sum_suboptimal}. 
\end{remark}
Unlike sum-based methods, we localize watermark signals in the p-value domain. Each observed pivotal statistic $Y_t^\mathrm{obs}$ is transformed into a p-value $(p_t)$ under the null distribution $P_0$. For the Gumbel-Max watermark, for observed pivots $Y_t^\mathrm{obs}$, given the tokens with \(P_0=\mathrm{Unif}(0,1)\), we obtain $p_t=P_0(Y(w_t, \zeta_t)\ge Y_t^\mathrm{obs})=1-Y_t^\mathrm{obs},$ where under null hypothesis, pivot statistic function $Y(w_t, \zeta_t)\sim \mathrm{Unif}(0,1).$

Following the robust detection framework of \citet{li2025robust}, we employ truncated $\phi_s$-divergence to ensure stable localization. The first truncation restricts the domain by defining $p_+=\sup\{p_{(i)}:p_{(i)}\le c^+_{n}\}$, where $p_{(i)}$ are the ordered p-values and $c_n^+\in[0,1]$ is a tuning parameter. The second truncation applies to the divergence kernel. For $u_1 \in (0,1)$ and $u_2 \in (0,1)$,  define $K_s(u_1,v_1) := D_{\phi_s}(\text{Ber}(u_1) \Vert \text{Ber}(v_1))$, the $\phi_s$ divergence between Bernoulli distributions with mean $u_1$ and $v_1$, and let \(K_s^+(u_1,v_1) = K_s(u_1,v_1) \mathbf{1}\{0 < v_1 < u_1 < 1\}\). The generating function is given as
\[
\phi_s(x) = 
\begin{cases} 
x \log x - x + 1 & ,\;s=1, \\ 
\frac{1-s + s x - x^s}{s(1-s)} & ,\;s \neq 0,1, \\ 
-\log x + x - 1 & ,\;s=0.
\end{cases}
\]

Using the truncated divergence kernel, we construct a localized scan statistic that searches for regions where the empirical distribution of p-values deviates most strongly from the null. To formalize this, let $F_n(r)=\tfrac{1}{n}\sum_{t=1}^n \mathbf{1}\{p_t\le r\}$ denote the empirical CDF, and let $F_0$ denote the null CDF. Consider the peak $r^*$ of the truncated divergence, as $r^* = \arg\!\max_{r \in [p_+,1)} K_s^+\big(F_n(r),F_0(r)\big).$ 
We set \(c_n^+=1/\sqrt n\), a classical truncation rate balancing robustness and power~\citep{jager2007goodness,6288546}. The maximizer \(r^*\) identifies the most signal-rich $p$-value region. To avoid instability from a single threshold, we aggregate evidence over a neighborhood around \(r^*\), improving robustness and finite-sample power.

\subsection{Localized Neighborhood and Test Statistic} \label{subsec:loc_nbd}
To aggregate evidence over a neighborhood centered at $r^*$, define
\[
I_{\mathrm{local}}=(r^*-\delta,\;r^*+\delta),
\;\;
n_{\mathrm{local}}=|\{t:p_t\in I_{\mathrm{local}}\}|,
\]
where $\delta>0$ is a data-adaptive bandwidth. Within this region, we aggregate learned scores $\sum_{t\in n_{\mathrm{local}}} \hat h(Y_t)$.
To construct a test statistic with controlled Type~I error, we characterize the null and alternative distributions of scores within $I_{\mathrm{local}}$. Define $\theta$ as the expectation of the score function within the neighborhood: 
\begin{align*}
\theta = \mathbb E[h(Y_i)\mathbf{1}\{p_t\in I_{\mathrm{local}}\}] = \mathbb E[h(Y_i) \mathbf{1}_{(r^* - \delta < p_i < r^* + \delta)}], 
\end{align*} 
with $\theta_0=\mathbb E_{P_0}[h(Y_t)\mathbf{1}\{p_t\in I_{\mathrm{local}}\}]$ and $\theta_1=\mathbb E_{P_1}[h(Y_t)\mathbf{1}\{p_t\in I_{\mathrm{local}}\}].$
Further, $V_0 = \mathrm{Var}_{P_0}[h(Y_t) \mathbf{1}\{p_t\in I_{\mathrm{local}}\}]>0$ be the null variance and for alternative we define $V_1 = \operatorname{Var}_{H_1^{(\mathrm{mix})}}\!\left(
h(Y_t)\mathbf{1}\{p_t\in I_{\mathrm{local}}\}\right)$. The localized test statistic is $ S_{\mathrm{SWL}}(\hat h(Y)):=\sum_{t=1}^n \widehat{h}(Y_t)\mathbf{1}\{p_t\in I_{\mathrm{local}}\}.$ Let $\alpha$ be the level of significance and $\gamma_{n,\alpha}$ be the threshold of detection (see Proposition~\ref{prop:swl_type1} for the expression). We reject $H_0$ in favor of $H_1^{\text{mix}}$ if $S_{\mathrm{SWL}}(\hat h(Y))\ge \gamma_{n,\alpha}$. 

\begin{algorithm}[t]
\caption{Watermark Detection via Spatial Windowed Localized (SWL) Test}
\label{alg:watermark_detection}
\small
\begin{algorithmic}[1]
\REQUIRE Text $\mathcal{T} = (x_1, \ldots, x_n)$ or the token sequence $\mathbf{w}$; watermark scheme; pivot statistic function; stability parameter $c_n^{+}$; trained classifier $\hat{h}$; neighborhood halfwidth $\hat{\delta}$ (obtained via the studentized bootstrap procedure (see Algorithm~\ref{alg:delta}));
significance level $\alpha$.
\ENSURE Decision: $H_0$ (no watermark) or $H_1^{\text{mix}}$ (watermarked).

\STATE Compute pivot : $Y_i = Y(w_i, \zeta_i)$ for $i = 1, \ldots, n$.
\STATE Transform: $p_i = P_0(Y(w_i, \zeta_i)\ge Y_i^\mathrm{obs})= 1- Y_i^\mathrm{obs}.$
\STATE Compute score:
$\widehat{h^*}(Y_i)
=\hat h(Y_i)
=\log\frac{\hat{\mathbb P}(Z=1\mid Y_i)}
{1-\hat{\mathbb P}(Z=1\mid Y_i)}$,
using a classifier trained on reference data under the Gumbel-Max watermarking scheme.
\STATE Localize signal: $(r^* = \arg\max_{r \in [p_+, 1)} K_s^{+}(F_n(r),F_0(r)))$. 
\STATE Define local neighborhood: $I_{\mathrm{local}} := [r^* - \hat{\delta}, r^* + \hat{\delta}]$.
\STATE Compute localized test statistic: $ S_{\mathrm{SWL}}(\hat h(Y)):=\sum_{i=1}^n \widehat{h}(Y_i)\mathbf{1}\{p_i\in I_{\mathrm{local}}\}.$
\IF{$S_{\mathrm{SWL}}(\hat h(Y))\ge \gamma_{n,\alpha}$ \;\text{(see Equation~\eqref{eq:toe})}} 
  \STATE \textbf{Reject} $H_0$ — watermark detected,
\ELSE
  \STATE \textbf{Fail to reject} $H_0$ — no watermark detected.
\ENDIF

\end{algorithmic}
\normalsize
\end{algorithm}
\raggedbottom
The complete procedure is summarized in Algorithm~\ref{alg:watermark_detection}. In the next section, we analyze the threshold calibration and Type~II error analysis and the role of the bandwidth $\delta$ and its impact on detection power.
\section{Statistical Guarantees of SWL}
\label{further_discussion}
This section establishes the statistical guarantees of the proposed SWL detector, covering the error controls, neighborhood selection, power analysis under contamination, fundamental detection limits, and robustness to high-temperature decoding.


\subsection{\textbf{ Type~I Error and Type~II Error Control}}\label{sec:errorcontrol}

The following propositions specify the guarantees associated with the Type~I error control, Type~II error control, and the
corresponding consistency condition for SWL, imposed by the localized window.
The proofs are provided in Appendix~\ref{type1_2_db}. For the proofs, we define the SWL statistic with score function $h(Y_t)$ to be $S_{\mathrm{SWL}}(h)=\sum_{t=1}^n h(Y_t)\mathbf{1}\{p_t\in I_{\mathrm{local}}\},$. The rejection rule is given by $T_{\mathrm{SWL}}(h)
=\mathbf 1\{S_{\mathrm{SWL}}(h)\ge \gamma_{n,\alpha}\}$, where $\gamma_{n,\alpha}$ is the threshold for rejection and $z_{1-\alpha}$ denotes the $(1-\alpha)$ quantile of the standard normal distribution.

\begin{restatable}{proposition}{tycone}[Type~I error control for SWL]
\label{prop:swl_type1}
Let $(Y_t)_{t=1}^n$ be i.i.d.\ observations, given the token sequence, where $Y_t$ and $p_t$ are pivots and the observed p-values respectively. Define the localization window $I_{\mathrm{local}}=(r^*-\delta,r^*+\delta)$, and
$\mathcal I_n=\{t:p_t\in I_{\mathrm{local}}\}.$ Define the SWL statistic
$S_{\mathrm{SWL}}(h)=\sum_{t=1}^n h(Y_t)\mathbf{1}\{p_t\in I_{\mathrm{local}}\},$
where $h$ is a score function.
Define the rejection rule $T_{\mathrm{SWL}}(h)
=\mathbf 1\{S_{\mathrm{SWL}}(h)\ge \gamma_{n,\alpha}\}$, where,
\begin{equation}
\label{eq:toe}
\gamma_{n,\alpha}
=n\theta_0+z_{1-\alpha}\sqrt{nV_0}.
\end{equation}
Then, under $H_0:Y_t\sim P_0$, $P_{H_0}(T_{\mathrm{SWL}}(h)=1)\to \alpha$ as $n\to\infty$.

\end{restatable}
\begin{restatable}{proposition}{tyctwo}[Type~II error bound]
\label{prop:swl_type2} Consider the mixture alternative $H_1^{(\text{mix})}:\quad
Y_t\sim (1-\epsilon_n)P_0+\epsilon_n P_{\mathrm{wm}}.$ Define the conditional mean shift, $\Delta^{\textit{ms}}(h)
:=\mathbb{E}_{P_{\mathrm{wm}}}[h(Y)\mid p_t \in I_{\mathrm{local}}]
-\mathbb{E}_{P_0}[h(Y)\mid p_t \in I_{\mathrm{local}}].$ Then, the Type~II error of SWL satisfies
\[
P_1(T_{\mathrm{SWL}}(h)=0)
\le \exp(- \tfrac{n}{2V_1}(\epsilon_n \rho_\delta \Delta^{\textit{ms}}(h))^2+ o(n)
).
\]
\end{restatable}


\begin{restatable}{remark}{dberror}[Consistency condition for localization]
\label{prop:swl_detection_boundary} A consistency condition for SWL test (asymptotic power $\rightarrow$1) is $n\delta^2 (\epsilon_n \Delta^{\textit{ms}}(h))^2 \to \infty,$ which is equivalent to
$\epsilon_n \Delta^{\textit{ms}}(h) \gg (n\rho_\delta^2)^{-1/2},$ where $\rho_\delta=P(p_t\in I_{\mathrm{local}})$.
\end{restatable}

Collectively, these results justify the first-order error guarantees of the SWL test. Proposition~\ref{prop:swl_type1} provides asymptotic Type~I error control and Proposition~\ref{prop:swl_type2} bounds the Type~II error under a sparse mixture alternative asymptotically.

\subsection{\textbf{ \(\delta\)-Neighborhood Selection}}\label{sec:deltaestimation}

SWL relies on a precise characterization of the local region $I_{\mathrm{local}}$ over which departures from the null hypothesis are statistically detectable. In the absence of such localization, testing procedures may become inefficient, combining weak signal with noise, and leading to diminished power \citep{hall2013bootstrap, efron1979bootstrap, wu_jackknife_1986}. The core objective is therefore to determine the appropriate scale of localization at which deviations from \(H_0\) can be reliably distinguished.

This objective is formalized by characterizing Type~I error control through the existence of a Gaussian pivot \(T_n \sim N(0,1)\) under \(H_0\). Since fluctuations of order one are typical under the null, meaningful detection requires aggregating the signal over a neighborhood whose scale $\delta$ is large enough to capture an $O(1)$ shift in $T_n$. This criterion determines the localization scale at which the signal can be separated from the noise.

\begin{restatable}{remark}{tc}
\label{tc}
Under standard regularity conditions for parametric models, it is well known that the MLE (Maximum Likelihood Estimation)‑based studentized statistic $T_n$ is asymptotically N(0,1) under $H_0$. Therefore, rejecting $H_0$ when $|T_n| > z_{1-\alpha/2}$ yields asymptotic Type~I error $\alpha$. See \citet[Chapter 6]{lehmann1998theory} for details. However, we provide a proof in Appendix~\ref{proof_t1} for completeness.
\end{restatable}

Once a detectable \(\delta\)-neighborhood is identified, its width determines the effective number of observations contributing to detection and thus governs the tradeoff between statistical power and localization. This dependence is quantified by the following lemma.

\begin{restatable}{lemma}{nloc}[Local Sample Size Scaling]
\label{lem:nlocal_delta}
For a target point $r^*$ with local density $d(r^*) > 0$, the neighborhood $I_{\mathrm{local}} = [r^* - \delta, r^* + \delta]$ contains $n_{\mathrm{local}}(\delta)$ observations, where:
$\mathbb{E}[n_{\mathrm{local}}(\delta)] = 2n d(r^*)\,\delta + o(\delta)$,
and hence $\mathbb{E}[n_{\mathrm{local}}(\delta)] \propto \delta$ as $\delta \to 0$. Moreover, $\frac{n_{\mathrm{local}}(\delta)}{\mathbb{E}[n_{\mathrm{local}}(\delta)]} \xrightarrow{p} 1$ under appropriate asymptotics. 
    \end{restatable}

\noindent The proof of Lemma~\ref{lem:nlocal_delta} is given in Appendix~\ref{proof_t1}.

\noindent Lemma~\ref{lem:nlocal_delta} ensures that the effective sample size within the localization window grows at rate $n\delta$, which justifies the adopted Local Asymptotic Normality (LAN)
scaling used (see subsection~\ref{lanjust2}) and the sparse-contamination regime in Corollary~\ref{sparse_ncp}.
From a theoretical perspective, the neighborhood width \(\delta\) can be chosen to maximize test power. While the optimal neighborhood width for maximizing finite-sample power can be well-defined for any given sample size, it does not always admit a closed-form expression and cannot be characterized within the Local Asymptotic Normality (LAN) framework. We therefore adopt a data-driven alternative based on the studentized bootstrap, that aims to capture the finite-sample behavior and adjust to the unknown local signal-to-noise ratio. 

We use a nested bootstrap strategy to estimate $\hat{\delta}$ for which algorithmic details are provided in Appendix~\ref{stu_boot_delta}. Fix $B > 0$. For bootstrap replications $b=1, \dots, B,$ let
$r^{*(b)}=\arg\max_r K_s^+(F_n^{(b)}(r),r)$.
Using inner bootstrap resampling, we compute within-sample variances $\widehat{\sigma}_b^2$ and define the nested standard error $\widehat{\mathrm{SE}}_{\mathrm{nest}}^{\mathrm{obs}}
=
\sqrt{\frac{1}{B_{\mathrm{out}}}\sum_{b=1}^{B_{\mathrm{out}}}\widehat{\sigma}_b^2},
$ where $B_\mathrm{out}$ is the number of outer bootstrap resamples to estimate the distribution of $r^*$.

\begin{restatable}{proposition}{ddnc}
\label{prop:delta_neighborhood}

Using a studentized bootstrap, the neighborhood width is estimated as
\[
\hat{\delta}
=\widehat{\mathrm{SE}}_{\mathrm{nest}}^{\mathrm{obs}}\, z_{1-\alpha/2}
=\frac{\hat{\sigma}}{\sqrt{n}}\, z_{1-\alpha/2}.
\]
This yields a data-adaptive neighborhood
$(r^*-\hat{\delta},\,r^*+\hat{\delta})$
that captures sampling uncertainty and enables valid local testing.
\end{restatable}

\noindent Proof is provided in Appendix~\ref{stu_boot_delta}. 
The resulting neighborhood automatically adapts to data complexity, becoming wider for volatile maximizers and narrower for stable ones.

\begin{restatable}{remark}{bcs}
\label{prop:bootstrap_computational}
Compared to the theoretical power maximizer, the studentized bootstrap estimator requires no grid tuning, enables continuous optimization, and avoids Lepski-type multiplicity penalties of order $\sqrt{2\log M}$ for grid size $M$ \citep{wias_mods_00003998, collier2017optimaladaptiveestimationlinear}. 
It is therefore computationally more effective.
\end{restatable}

\noindent Additional proofs and details of other estimation methods for $\delta$ are deferred to Appendix ~\ref{alt_method}. Next, we derive the explicit power formula induced by this neighborhood and analyze its dependencies.

\subsection{Local Power Analysis under Contamination}\label{sec:localpower}

We analyze the power of the SWL test under contaminated alternatives. To derive detection power, we localize the test around the peak
$r^*=\arg\max_r K_s(r)$
and restrict attention to the neighborhood
$I_{\mathrm{local}}=[r^*-\delta,r^*+\delta]$.
The resulting localized statistic admits a clean asymptotic characterization. Following standard practice in sparse-mixture detection, we adopt the LAN framework as our working assumption for the local alternative, since it yields a non-degenerate limiting power and enables meaningful comparison of tests.

\begin{restatable}{theorem}{pe}
\label{prop:bootstrap_power_expression}

Consider local alternative $H_1^{(n)}$ satisfying $\theta_1
=\theta_0
+{\delta_a}/{\sqrt{n}},$ 
which we adopt as our working framework under Local Asymptotic Normality, where $\delta_a$ is some local signal parameter. Then $(\sum_{t=1}^n h(Y_t)\mathbf{1}\{p_t\in I_{\mathrm{local}}\} - n\theta_0)/{\sqrt{nV_0}}
\xrightarrow{d}
N(\lambda^{\mathrm{SWL}},1)$, with  $\lambda^{\mathrm{SWL}}
={\delta_{\text{shift}}\sqrt{n}}/{\sqrt{V_0}},$ where $\lambda^{\mathrm{SWL}}$ is non-centrality parameter for SWL test, and $\delta_{\text{shift}} = \theta_1-\theta_0$.
Further, for moderate or large positive $\lambda^{\mathrm{SWL}}$, the asymptotic power is: $
\mathrm{Power}_{\mathrm{local}}
=\Phi\!\left(\lambda^{\mathrm{SWL}}-z_{1-\alpha/2}\right),
$ where $\Phi(.)$ represents the cumulative distribution function (CDF) of the standard normal distribution.
\end{restatable}

\noindent The proof is provided in Appendix~\ref{bootpower}.  

\noindent When contamination is not vanishing, the power expression must account for variance inflation. The next corollary gives the exact power under fixed contamination, followed by a characterization showing recovery of the sparse-regime limit.

\begin{restatable}{corollary}{fcp}[Fixed Contamination Power]
\label{thm:fixed_contamination_power}
For fixed $\epsilon\in(0,1)$, for moderate or large positive $\lambda^{\mathrm{SWL}}$, the asymptotic power is 
$1-\Phi(
({z_{1-\alpha/2}-\lambda^{\mathrm{SWL}}})\tfrac{\sqrt{V_0}}{\sqrt{V_1}})$, 
where
$
\lambda^{\mathrm{SWL}}
=\tfrac{\sqrt{n}}{\sqrt{V_0}}
{\epsilon(\theta_{\mathrm{wm}}-\theta_0)}$, and
 $\tfrac{V_1}{V_0}
=1+\tfrac{\epsilon}{{V_0}}(1-\epsilon)(\theta_{\mathrm{wm}}-\theta_0)^2.$
\end{restatable}

\begin{restatable}{corollary}{srn}[Sparse Regime Non-Centrality]
\label{sparse_ncp}
In the sparse contamination regime
$\epsilon_n=m/\sqrt{n}$ with fixed $m>0$, (some signal intensity parameter),
the non-centrality parameter satisfies $
\lambda^{\mathrm{SWL}}
=m\frac{\theta_{\mathrm{wm}}-\theta_0}{\sqrt{V_0}}.$
\end{restatable}
Proofs of the corollaries are given in Appendix~\ref{fcp1}. The tradeoff between power and neighborhood half-width $(\delta)$ is discussed in section \ref{delta_dependancy}.



\subsection{Detection Limits in the Sparse Regime and Optimality of our score function}

We now study watermark detection in the sparse asymptotic regime, where the signal weakens due to editing and distributional flattening. 
Specifically, the contamination rate satisfies $\epsilon_n \asymp n^{-p}$ (editing dilution) with light-edit regime $p\in(0,1/2]$ (while for the other regime $p \in (1/2,1)$, detection is asymptotically quite impossible for any test, regardless of the NTP distributions, so no subtle boundary analysis is needed), while the NTP regularity obeys
$1-\max_w P_{t,w} \asymp n^{-q}$ with $q\in(0,1)$ (tuning parameter for NTP distribution regularity). 
Larger values of $p$ and $q$ make detection harder.
The resulting detection boundary determines whether watermarking is detectable at all.

Although likelihood-ratio based procedure \citep{li2025likelihood} achieve strong detection power, but they require knowledge of $\epsilon_n$ and the full collection of NTPs $\{P_t\}$, rendering them impractical. 
We show that the proposed SWL test achieves the optimal boundary using only observable quantities.

\begin{restatable}{theorem}{odb}
\label{thm:detection_boundary}
In the sparse regime $\epsilon_n \asymp n^{-p}$, where $p\in(0,1/2]$ controls the sparsity level of contamination and $0<q<1$ characterizes the signal strength (regularity), SWL exhibits a sharp consistency threshold at $q+2p = 1$. Specifically, it is \emph{consistent} (power $\to 1$) when $q+2p<1$, whereas for $q+2p>1$ its power converges to the nominal level $\alpha$, rendering the watermark asymptotically undetectable by SWL.
\end{restatable}

\noindent We refer the reader to Appendix~\ref{pt49} for proof. Below, we examine the optimality of our score function.

\begin{restatable}{theorem}{oss} 
\label{prop:sum_suboptimal}

With null distribution $P_0$ and alternative $P_1\ll P_0$, for any measurable score function $h:\mathcal{Y}\to\mathbb{R}$, and exponential tilting parameter $\theta_e$, define the Chernoff exponent
\small\[
C_h(P_1\|P_0)
:=\sup_{\theta_e\ge 0}
\left\{-\theta_e\,\mathbb{E}_{P_0}[h(Y)]
-\log\mathbb{E}_{P_1}\!\left[e^{-\theta_e h(Y)}\right]
\right\}.
\] \normalsize
Here $P_1 \ll P_0$ denotes that $P_1$ is absolutely continuous with respect to $P_0$, so that the likelihood ratio $\frac{dP_1}{dP_0}$ is well-defined almost everywhere under $P_0$.
Then the log-likelihood ratio score $h^*(y)=\log\frac{dP_1}{dP_0}(y)$ maximizes $C_h(P_1\|P_0)$ (uniquely up to affine transformations), and for any $h$ not affinely related to $h^*$,
$
C_h(P_1\|P_0)\leq C_{h^*}(P_1\|P_0)\leq D_{\mathrm{KL}}(P_1\|P_0),
$ where $D_{\mathrm{KL}}(P_1\|P_0)$ is KL-divergence between $P_0$ and $P_1$. Furthermore, we also have:
\begin{equation}
R_\mathcal{P}(h) < R_\mathcal{P}(h^*)
\end{equation}
\end{restatable}

\noindent \textbf{Implications:}
Standard sum-based tests \citep{li2025statistical}, using heuristic scores such as
$h_{\mathrm{ars}}(y)=-\log(1-y)$ or $h_{\mathrm{log}}(y)=\log y$,
achieve only the suboptimal boundary $q+p=1/2$.
By contrast, SWL combined with localization recovers the $q+2p=1$ boundary. This boundary was shown to be \textit{information-theoretically optimal} in \citep{li2025robust}.
The likelihood-ratio score function $h^*=\log(dP_1/dP_0)$ achieves the maximal efficiency rate.
A detailed discussion of this optimality under class-dependent efficiency, is provided in Appendix~\ref{app:score_function_connect}.

\noindent Having established detection boundary and score function's optimality in class dependent efficiency, we next demonstrate the superiority of SWL over Tr-GoF in high-temperature regimes (\(\tau>0.5\)), where NTPs become  flat.


\subsection{Improvement in Stability of detection under High-Temperature using SWL}
\label{swl_at_hightemp}

Tr-GoF detects watermarking via a global $\phi_s$-divergence between the empirical
$p$-value distribution $F_n(r)$ and the uniform null $F_0(r)=r$.
This strategy degrades under high-temperature decoding (\(\tau\ge 0.5\)). Let \(\pi_0^{(\tau)}\) and \(\pi_1^{(\tau)}\) denote the temperature-dependent next-token softmax distributions under the null and alternative token-generation mechanisms. As temperature($\tau$) increases, the softmax $\pi_t(w)=\exp(l_t(w)/\tau)/z_t$ flattens, yielding
$\pi_j^{(\tau)}(w)\approx \frac{1}{|\mathcal W|}, \; j\in\{0,1\},$ for both human and watermarked text, where $\mathcal W$ denotes the finite token vocabulary of the language model, $l_j(w)$ are logits for token $w$ under model $j\in\{0,1\}$.
Consequently, the separation between the null and alternative token-generation distributions shrinks with temperature. In particular, the information available to global divergence-based tests decays as \(\tau\) increases, and the Tr-GoF statistic $\sup_{r\in[p_+,1)} K_s^+(F_n(r),F_0(r))$
approaches its null behavior in the high-temperature regime, leading to substantial power loss.

Denote, $ M_1 :=|\mathcal W|$, $\Delta l(w)=l_0(w)-l_1(w)$,  $C_{\mathrm{KL}}=\frac{1}{2M_1}\sum_{w\in\mathcal W}
(\Delta l(w)-\overline{\Delta l}
)^2,
\; \text{and}\;
\overline{\Delta l}=
\tfrac{1}{M_1}
\sum_{w\in\mathcal W}\Delta l(w).$
The following lemma formalizes this phenomenon by showing that the KL divergence between watermarked and null distributions decays inversely with temperature.

\begin{restatable}{lemma}{kld}
\label{lem:kl_decay}
Let us denote vocabulary size as $ M_1 :=|\mathcal W|<\infty$ and define softmax distributions
\[
\pi_j^{(\tau)}(w)=\frac{\exp(l_j(w)/\tau)}{Z_j(\tau)},
\qquad 
Z_j(\tau)=\sum_{v\in\mathcal W}\exp(l_j(v)/\tau),
\quad j=0,1,
\]
where $l_j:\mathcal W\to\mathbb R$ are bounded logits.
Let $\Delta l(w)=l_0(w)-l_1(w)$.
Then as $\tau\to\infty$,
\[
D_{\mathrm{KL}}\!\left(\pi_0^{(\tau)}\|\pi_1^{(\tau)}\right)
=\frac{C_{\mathrm{KL}}}{\tau^{2}}+O(\tau^{-3}),
\]
where
\[
C_{\mathrm{KL}}=\frac{1}{2M_1}\sum_{w\in\mathcal W}
\Big(\Delta l(w)-\overline{\Delta l}
\Big)^2,
\;\;
\overline{\Delta l}=
\frac{1}{M_1}
\sum_{w\in\mathcal W}\Delta l(w).
\]
In particular,
\[
D_{\mathrm{KL}}(\pi_0^{(\tau)}\|\pi_1^{(\tau)}) \to 0
\quad\text{as }\tau\to\infty,
\]
and for sufficiently large $\tau$, the function 
$\tau\mapsto D_{\mathrm{KL}}(\pi_0^{(\tau)}\|\pi_1^{(\tau)})$
is strictly decreasing.
\end{restatable}
We refer the reader to Appendix~\ref{temp_better} for a proof. Despite the collapse of global divergence, human edits induce spatially clustered
perturbations that generate localized deviations in the $p$-value distribution.
These deviations remain detectable at the signal-rich location
$r^*=\arg\max_r K_s^+(F_n(r),F_0(r))$.
Instead of relying on the diminishing magnitude of this residual peak, SWL exploits its
\emph{location} to select an adaptive testing window, enabling reliable detection even when
global methods fail.
This limitation of Tr-GoF is also observed empirically in \cite{li2025robust}, where for overall range of 
$\tau$, the Type~II error increases sharply (e.g., from $0.1$ at $\tau=0.3$ to
$0.6$ or higher for larger $\tau$).

SWL restores power through three coupled mechanisms.
First, it learns an adaptive score $\widehat{h}(Y_t) = \log(\tfrac{\widehat{P}(H_1\mid Y_t)}{1-\widehat{P}(H_1\mid Y_t)})$ via logistic regression on labeled reference data (Proposition~\ref{prop:score_function_estimation}), remaining sensitive to residual
directional separation even when the global densities flatten.
Second, inference is localized to
$I_{\mathrm{local}}=(r^*-\delta^*,\,r^*+\delta^*)$, where edit clustering amplifies the
effective contamination rate from $\epsilon_n\asymp n^{-p}$ to
$\epsilon_n/|I_{\mathrm{local}}|$ (section~\ref{sec:deltaestimation}).
Finally, SWL aggregates the learned scores within the window, rather than $p$-values. Adaptive scoring, localization, and score aggregation together recover the remaining edit-induced signal at high temperature. The following theorem formalizes this robustness, showing that SWL maintains non-vanishing power as temperature increases, unlike Tr-GoF. A detailed proof of these results is provided in Appendix~\ref{temp_better}.

\begin{restatable}{theorem}{swls}
\label{thm:swl_high_temp}
Let \(\pi_j^{(\tau)}(w)=\exp(l_j(w)/\tau)/Z_j(\tau)\), \(j=0,1\), with bounded logits and finite vocabulary.
Assume a sparse local alternative contamination proportion \(\epsilon_n \asymp n^{-p}\), 
and signal magnitude \(\Delta_n \asymp n^{-q}\).
Then

\medskip
\noindent
(i) The Tr-GoF test has non-centrality parameter
$\lambda_n^{\mathrm{Tr}}(\tau)
\asymp n \epsilon_n D_{\mathrm{KL}}(\pi_0^{(\tau)}\|\pi_1^{(\tau)}) \asymp n^{1-p-2q}/\tau^2.$
At the detection boundary \(q+2p=1\), this reduces to
$\lambda_n^{\mathrm{Tr}}(\tau)
\asymp n^{-1+3p}/\tau^2,$ which depends on \(p\) (the sparsity component) and may vanish or decay with temperature.

\medskip
\noindent
(ii) The SWL test has non-centrality parameter $\lambda_n^{\mathrm{SWL}}(\tau) = n^{\frac12 - p - \frac q2} C_0(\tau),$ where $C_0(\tau)= \Theta(1)$, uniformly over $\tau$. In particular, at the boundary \(q+2p=1\),
$\lambda_n^{\mathrm{SWL}}(\tau)=C_0(\tau)=\Theta(1),$
yielding non-vanishing asymptotic power.

\medskip
\noindent
Consequently, SWL maintains a stable non-centrality parameter at the detection boundary, while Tr-GoF is affected by temperature attenuation. This leads to improved stability of detection under high-temperature regimes.
\end{restatable}

\section{Experiments } \label{sec:expts}

We evaluate the performance of SWL against baselines (see Appendix~\ref{exp_res} for detailed experiments).

\begin{figure}[ht]
\begin{minipage}[b]{.49\textwidth}
\centering
\includegraphics[width=\textwidth]{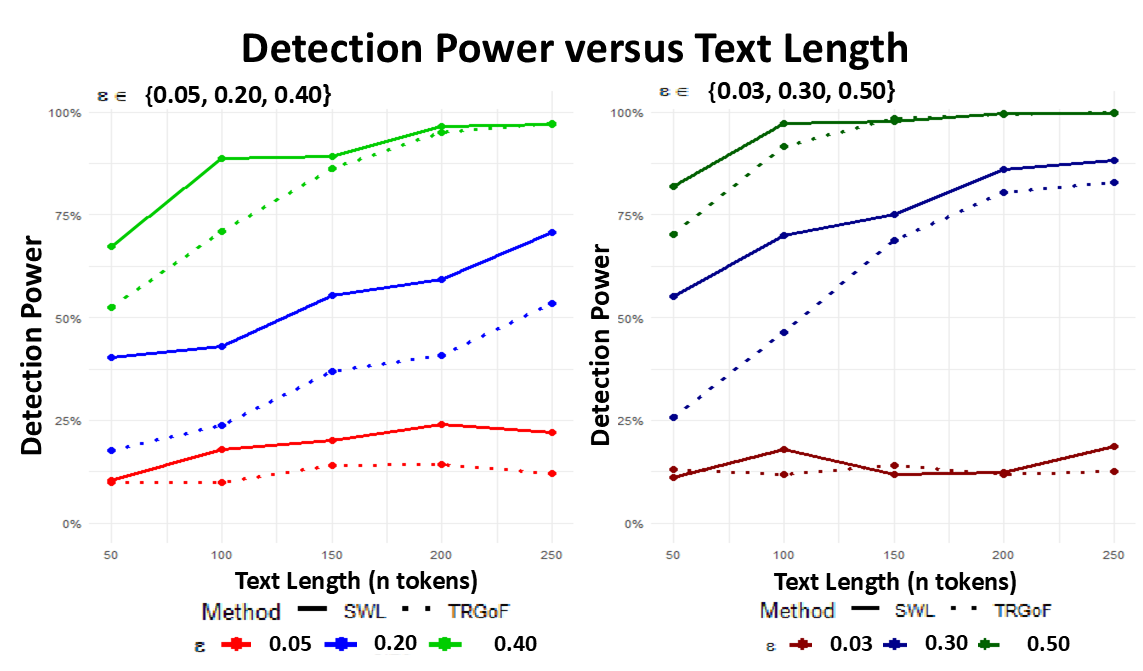}
\caption{Detection across contamination rates }
\label{fig:exp1}
\end{minipage}
\hfill
\begin{minipage}[b]{.49\textwidth}
\centering
\includegraphics[width=\linewidth]{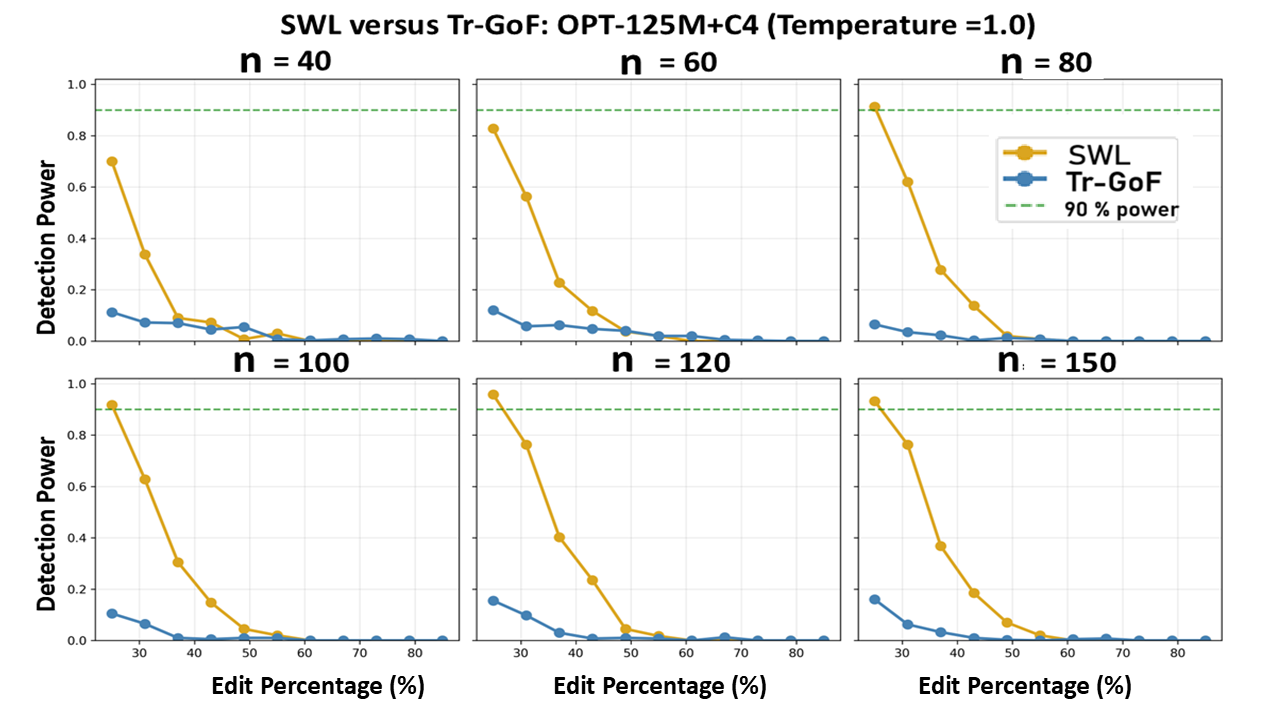}
\caption{Power curve at $\tau=1.0$, with edits }
\label{fig:real-edit-tolerance}
\end{minipage}
\end{figure}

\noindent{\bf Real-World Robustness.} Using OPT-125M and other bigger models like OPT-1.3B, Llama-2-7B, Mistral-7B on the C4 dataset at high temperature ($\tau=1.0$), we simulate a challenging detection environment characterized by faint watermarks. Figure~\ref{fig:real-edit-tolerance} shows (a) SWL maintains significantly higher detection power than Tr-GoF under 25\% substitution edits. Notably, SWL retains its performance advantage up to 85\% edit rates, validating its localized resilience in high-entropy regimes.
   
\noindent{\bf Synthetic Experiments.} To isolate the impact of watermark degradation, we model the signal as a mixture
$Y_i \sim (1-\epsilon) \text{U}(0,1) + \epsilon \text{Beta}(4,6)$, where $\epsilon$ denotes the signal fraction. In sparse regimes (e.g., $\epsilon=0.05$), SWL achieves up to 20\% power gains over Tr-GoF (see Figure~\ref{fig:exp1}). We attribute this improvement to SWL’s localized windowing strategy, which effectively mitigates the signal dilution that typically compromises global methods like Tr-GoF.

\begin{figure}[ht]
\begin{minipage}[b]{.49\textwidth}
\centering
\includegraphics[width=\linewidth]{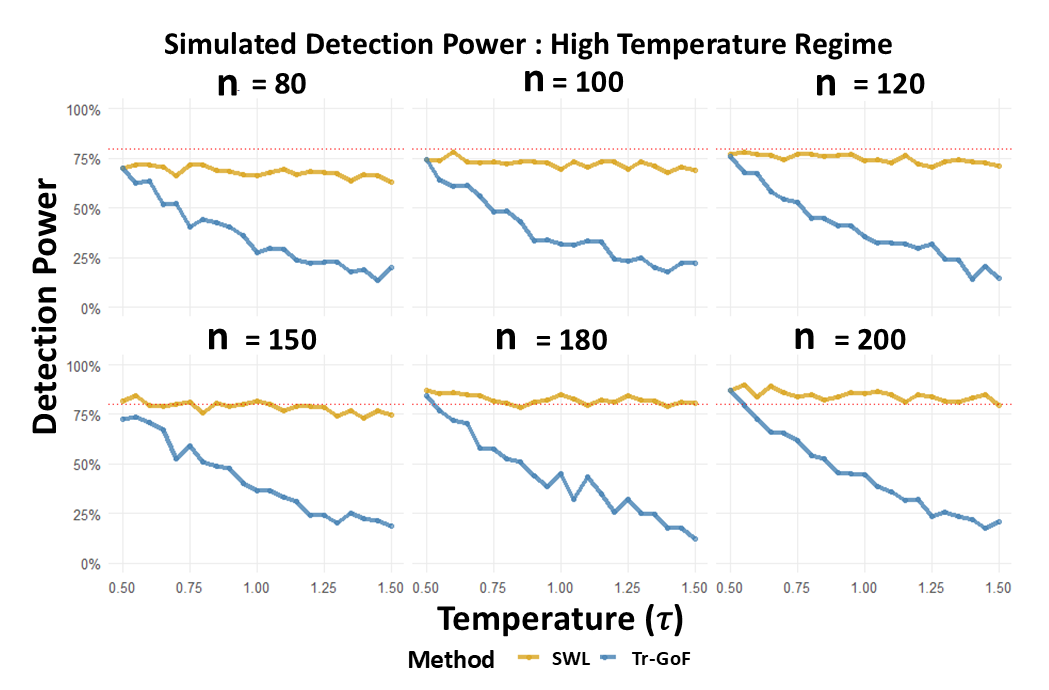}
\caption{Comparison near boundary \(q+2p=1\) across temperature ($\tau$) }
\label{fig:exp2}
\end{minipage}
\hfill
\begin{minipage}[b]{.49\textwidth}
\centering
\includegraphics[width=\linewidth]{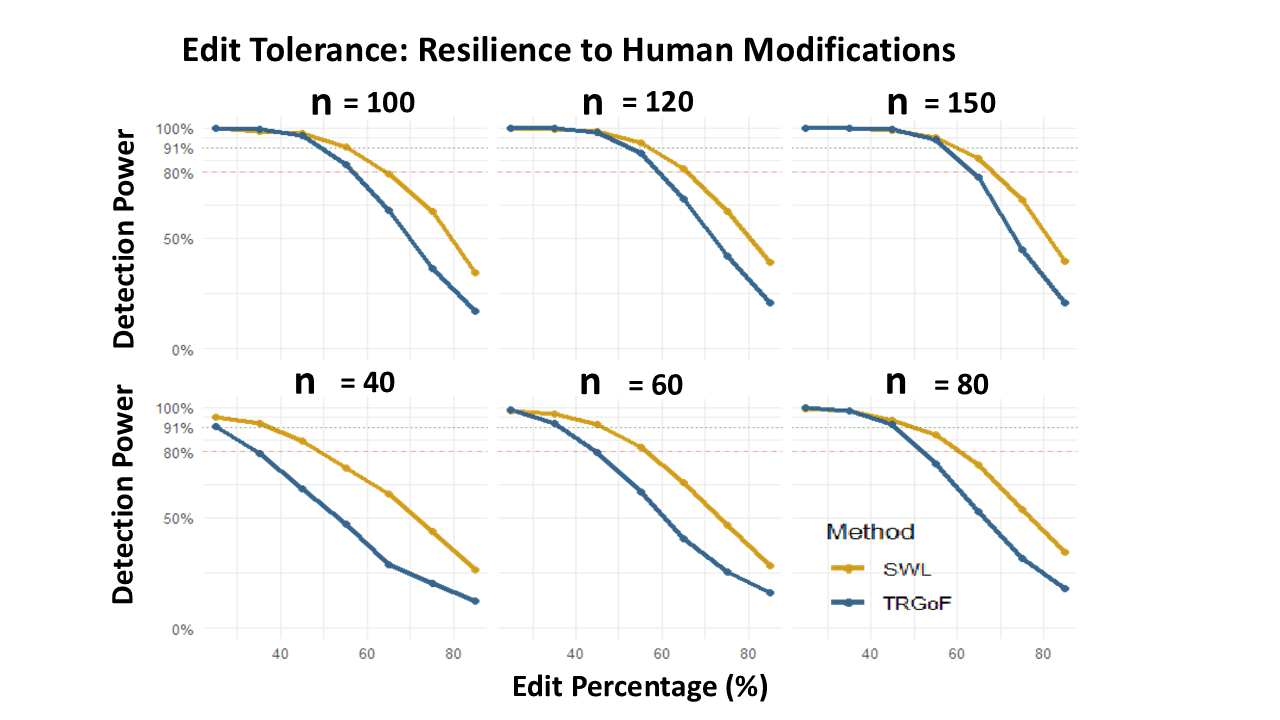}
\caption{Detection power versus edit percentage across text lengths (n tokens)}
\label{fig:exp3}
\end{minipage}
\end{figure}

\noindent{\bf Temperature Sensitivity.} In Figure \ref{fig:exp2} we vary temperature $\tau \in [0.5, 1.5]$. While Tr-GoF collapses (70$\%$  $\to$ 21$\%$ ) as the watermark distribution flattens, SWL's detection power doesn't collapse that early by focusing on the residual mode, and SWL maintains superior detection power over Tr-GoF even under substitution edits at temperature 1.0, with both outperforming the 90$\%$ target threshold across token lengths 40 to 150 at high temp 1.0. Near the detection boundary $q+2p=1$, we can see the effect of SWL’s ability to isolate local signal density, whereas global estimators average the signal with noise.
\raggedbottom
 Furthermore, in Figure \ref{fig:exp3}, under 70$\%$  manual editing, SWL retains 68.9\% power ($n=150$) compared to 52.5$\%$ for Tr-GoF, showing a relatively higher \textbf{edit tolerance} for SWL.

\raggedbottom

\raggedbottom

\newpage

\section{Conclusion} 
We studied watermark detection for LLM-generated text in the presence of contamination, including paraphrasing, localized edits, and high-temperature decoding, where existing global detectors are provably fragile. We proposed a localization-based framework that operates on pivotal statistics and adaptively concentrates statistical power on signal-rich regions, achieving optimal detection efficiency and sharp rates in the sparse contamination regime while remaining effective at high temperatures. The method requires neither access to NTPs nor the knowledge of contamination levels, demonstrating that localization enables robust watermark detection under adversarial edits and weak signals.

\section*{Acknowledgments}
Anant Raj is supported by  a grant from Ittiam Systems Private Limited through the Ittiam Equitable AI Lab, ANRF's Prime Minister Early Career Grant (ANRF/ECRG/2024/003259) and Pratiksha Trust's Young Investigator Award.

\bibliography{Reference}
\bibliographystyle{plainnat}
\clearpage
\newpage
\appendix
\part{Appendix}
\parttoc
\input{appendix_all}

\end{document}

%% file: appendix_all.tex

\section{Estimation of Score Function(h)}
\label{h_est}

\subsection{Proof of Proposition \ref{prop:score_function_estimation}}

\LRSF* 

\begin{proof}
Consider a labeled  training data $\{(Y_i, Z_i)\}_{i=1}^n$, where $Y_i$s are text pivots and $Z_i$s are corresponding label such that for any $i$,
\[
Z_i = 
\begin{cases}
1, \;\; \text{text is watermarked } (\text{with human edits})\\
0, \;\; \text{text  is human written.} 
\end{cases}
\]
For a new data point $\{(Z,Y)\}$, we will estimate $P(Z=1|Y)$ using the parameters $(\omega , \mathfrak{b})$ obtained from the maximum likelihood estimation (MLE) on the training data $\{(Y_i, Z_i)\}_{i=1}^n$, as described next. We fit a model to the training data using MLE. Given a training data \(\{(Y_i,Z_i); i=1,2,...,N\}\),
where \(Y_i\) is pivotal statistic and \(Z_i=\{0,1\}\) is the true label, we estimate \(\omega, \mathfrak{b}\) by maximizing likelihood function,
\begin{equation}
    L(\omega,\mathfrak{b}) =  \prod_{i=1}^N P(Z_i | Y_i; \omega, \mathfrak{b})^{Z_i} \cdot [1 - P(Z_i | Y_i; \omega, \mathfrak{b})]^{1-Z_i}
\end{equation}
and accordingly, minimize the cross entropy loss,
\begin{align}
\ell(\omega, \mathfrak{b}) &:= -\frac{1}{N} \sum_{i=1}^N \Bigl[ Z_i \log P(Z_i=1|Y_i; \omega,\mathfrak{b}) + (1-Z_i) \log P(Z_i=0|Y_i; \omega,\mathfrak{b}) \Bigr],
\end{align}
where, we take 
\[P(Z=1|Y) = \dfrac{1}{1+e^{-(\omega Y+\mathfrak{b})}},\] 
with \(\omega\) being the weight parameter and \(\mathfrak{b}\) the bias parameter. Thus, if \((\omega .Y+\mathfrak{b}) \to \infty\), then \(P(Z=1|Y) \to 1\) (i.e. almost surely watermarked), if \((\omega Y+\mathfrak{b}) \to -\infty\) then \(P(Z=1|Y) \to 0\) (i.e. almost surely human written), if \((\omega Y+ \mathfrak{b}) \to 0\), then \(P(Z=1|Y) \to 0.5\) (i.e. equally uncertain). 

For binary classification, log-odds (logarithm of ratio of odds in favor of alternative hypothesis case) from logistic regression calculates the log Bayes factor (the ratio of likelihoods under the two classes, comparing alternative versus null distributions) with a certain constant given by class priors (see \cite{Sugiyama_Suzuki_Kanamori_2012, 149496}).
The score function involves the log-likelihood ratio 
$h^*(Y) = \log \frac{P_1(Y)}{P_0(Y)} = \log \frac{P(Y|Z=1)}{P(Y|Z=0)}$, 
which depends on the class-conditional densities that are typically unknown. 
Direct estimation of these densities is often difficult, especially in high-dimensional settings. 

Instead, we estimate the posterior probability $P(Z=1|Y)$ via a discriminative model. 
By Bayes' rule,
\[
\frac{P(Z=1|Y)}{P(Z=0|Y)}
=\frac{P(Y|Z=1)}{P(Y|Z=0)} \cdot \frac{P(Z=1)}{P(Z=0)}.
\]
Using the logistic regression estimate $\hat{\mathbb{P}}(Z=1|Y)$, we compute the log-odds
$\log \frac{\hat{\mathbb{P}}(Z=1|Y)}{1 - \hat{\mathbb{P}}(Z=1|Y)}= \log \frac{\hat{\mathbb{P}}(Z=1|Y)}{\hat{\mathbb{P}}(Z=0|Y)}.$

At the population level, the log-odds satisfies
\begin{align}
&\log \frac{P(Z=1|Y)}{P(Z=0|Y)}
= \log \frac{P(Y|Z=1)}{P(Y|Z=0)} 
+ \log \frac{P(Z=1)}{P(Z=0)}.  \\ \notag
& \implies \log \frac{P(Y|Z=1)}{P(Y|Z=0)} = \log \frac{P(Z=1|Y)}{P(Z=0|Y)} - \log \frac{P(Z=1)}{P(Z=0)}
\end{align}
Motivated by this, we estimate the proposed score function using logistic regression up to an additive constant and define
\[
\widehat{h}(Y)
=\log \frac{\hat{\mathbb{P}}(Z=1|Y)}{1 - \hat{\mathbb{P}}(Z=1|Y)}.
\]
The additive constant $\log \frac{P(Z=1)}{P(Z=0)}$ is irrelevant for testing because it shifts all scores uniformly and cancels when computing the test statistic relative to its null expectation. Since the training data is constructed so that observations with $Z=1$ correspond to watermarked text and $Z=0$ to human-written text, the class-conditional distributions $P(Y|Z=1)$ and $P(Y|Z=0)$ provide empirical approximations to the target distributions $P_1(Y)$ and $P_0(Y)$, respectively.
 Thus, the log-odds $\hat{h}(Y)$ in logistic regression is an asymptotic approximation to our proposed score function $h^*(Y) = \log\frac{P_1(Y)}{P_0(Y)}$, up to an additive constant which does not affect the test statistic or its ranking and thus  irrelevant for testing.

\end{proof}



\section{Proofs for Propositions \ref{prop:swl_type1}, \ref{prop:swl_type2} and \ref{prop:swl_detection_boundary}}
\label{type1_2_db}

Given the observed tokens and the realized local interval
$I_{\mathrm{local}}$ (obtained from the observed $p$-values), the indicators
$\mathbf{1}\{p_t\in I_{\mathrm{local}}\}$ are fixed for the conditional analysis. Hence the randomness in
$h(Y_t)\mathbf{1}\{p_t\in I_{\mathrm{local}}\}$
arises only through $h(Y_t)$, where $Y_t=Y(w_t,\zeta_t)$ depends on the
i.i.d.\ pseudorandom keys $\zeta_t$. Consequently, the localized score terms
are conditionally independent across $t$.

\subsection{Pre-requisites: Local window and effective sample size}
\label{subsec:swl_prereq}

Let $(Y_t)_{t=1}^n$ be i.i.d.\ random pivots conditional on the observed token sequence $\mathbf{w}$ and the p-values $p_t$ are functions of the token sequence.
Define the localization window with obtained $r^*$ and estimated $\delta$,  $I_{\mathrm{local}}=(r^*-\delta,r^*+\delta)$ and the corresponding index set $\mathcal I_n=\{t: p_t\in I_{\mathrm{local}}\}.$ Let $n_{\mathrm{local}}:=|\mathcal I_n|$ denote the number of observations inside the window. Since $n_{\mathrm{local}}
= \sum_{t=1}^n \mathbf 1\{p_t\in I_{\mathrm{local}}\},$ it follows that
$n_{\mathrm{local}}\sim \mathrm{Binomial}(n,\rho_\delta),$
where $\rho_\delta=P(p_t\in I_{\mathrm{local}})=\int_{r^*-\delta}^{r^*+\delta} d(r)\,dr$ and $d(\cdot)$ denotes the density of $p_t$. Equivalently, the SWL statistic can be written as
$S_{\mathrm{SWL}}(h)
=\sum_{t=1}^n h(Y_t)\mathbf{1}\{p_t\in I_{\mathrm{local}}\}.$ 
\begin{assumption}[Smooth density of p-values]
\label{assump:smooth_density}
The p-values \(p_t\) have a density \(d(\cdot)\) that is twice continuously differentiable in a neighborhood of \(r^*\), with \(d(r^*)>0\) and \(d''(r^*)\) bounded.
\end{assumption}
\begin{lemma}[Local window probability]
\label{lem:rho_delta}
Under Assumption~\ref{assump:smooth_density}, as \(\delta\to 0\),
\[
\rho_\delta = \int_{r^*-\delta}^{r^*+\delta} d(r)\,dr
= 2\delta\, d(r^*) + O(\delta^3),
\]
and in particular \(\rho_\delta = 2\delta d(r^*) + o(\delta)\).
\end{lemma}
\begin{proof}
By a Taylor expansion around $r^*$,
\[
d(r)=d(r^*)+ d'(r^*)(r - r^*)+ \frac{1}{2} d''(r^*)(r - r^*)^2
+ o\big((r - r^*)^2\big).
\]
Integrating over the symmetric interval $I_{\mathrm{local}} = (r^*-\delta, r^*+\delta)$, we obtain
\begin{align*}
\rho_\delta
&=\int_{r^*-\delta}^{r^*+\delta} d(r)\,dr \\
&=\int_{r^*-\delta}^{r^*+\delta} d(r^*)\,dr
+ \int_{r^*-\delta}^{r^*+\delta} d'(r^*)(r - r^*)\,dr 
+ \frac{1}{2} \int_{r^*-\delta}^{r^*+\delta} d''(r^*)(r - r^*)^2\,dr\\
&+ \int_{r^*-\delta}^{r^*+\delta} o\big((r - r^*)^2\big)\,dr.
\end{align*}
By symmetry of the interval, the linear term vanishes:
$\int_{r^*-\delta}^{r^*+\delta} (r-r^*)\,dr = 0$. Also
\[\int_{r^*-\delta}^{r^*+\delta} d(r^*)\,dr = 2\delta d(r^*),\;
\int_{r^*-\delta}^{r^*+\delta} (r - r^*)^2\,dr = \frac{2\delta^3}{3},\] and for small neighborhood, 
\[
\int_{r^*-\delta}^{r^*+\delta} o\big((r-r^*)^2\big)\,dr
=o\!\left(\int_{r^*-\delta}^{r^*+\delta} (r-r^*)^2\,dr\right)
=o(\delta^3).\]
Thus,
\[
\rho_\delta
=2\delta d(r^*)+ \frac{d''(r^*)}{3}\delta^3+ o(\delta^3)
=2\delta d(r^*) + O(\delta^3).
\]
In particular, 
\begin{align}
\label{dtrh}
    \rho_\delta = 2\delta d(r^*) + o(\delta) \;\;\text{as}\; \delta \to 0.
\end{align}
\end{proof}
Hence
$\mathbb E[n_{\mathrm{local}}]=n\rho_\delta,
\;
\operatorname{Var}(n_{\mathrm{local}})=n\rho_\delta(1-\rho_\delta).$
Define $\xi_n=
\frac{n_{\mathrm{local}}-n\rho_\delta}{\sqrt{n\rho_\delta}}.$
Then $\operatorname{Var}(\xi_n)=1-\rho_\delta\le1,$
so $\xi_n=O_p(1)$
\footnote{Here, $O_p(1)$ denotes stochastic boundedness, while the notation $o_p(1)$
denotes convergence to zero in probability, that is,
$\xi_n=O_p(1)$ means that $\{\xi_n\}$ remains bounded in probability,
whereas $\xi_n=o_p(1)$ means $\xi_n\xrightarrow{p}0$.}
and therefore
\begin{equation}
\label{n_rho_delta}
    n_{\mathrm{local}}=n\rho_\delta + O_p(\sqrt{n\rho_\delta}).
\end{equation}
Next we will prove the propositions regarding error control.

\tycone*

\begin{proof}

Under the null hypothesis $H_0$, the pairs $Y_t$'s are i.i.d.\ across t, given the token sequences, where $Y_t \sim P_0$ and the p-values $p_t$. Define the SWL statistic as
\[
S_{\mathrm{SWL}}(h)=\sum_{t=1}^n h(Y_t)\mathbf{1}\{p_t\in I_{\mathrm{local}}\}.
\]
Since $Y_t$'s are i.i.d.\ across $t$, given the token sequences, it follows that $\{h(Y_t)\mathbf{1}\{p_t\in I_{\mathrm{local}}\}\}_{t=1}^n$ are i.i.d.\ random variables under $H_0$.
Define the mean and variance:
$\theta_0 := \mathbb E_{P_0}[h(Y_t)\mathbf{1}\{p_t\in I_{\mathrm{local}}\}] = \mathbb E_{P_0}[h(Y_t)\mathbf{1}\{p_t\in I_{\mathrm{local}}\}],\;\;V_0 := \operatorname{Var}_{P_0}(h(Y_t)\mathbf{1}\{p_t\in I_{\mathrm{local}}\}).$
Then,
\[
S_{\mathrm{SWL}}(h) = \sum_{t=1}^n h(Y_t)\mathbf{1}\{p_t\in I_{\mathrm{local}}\}, \quad 
\mathbb E_{P_0}[S_{\mathrm{SWL}}(h)] = n\theta_0, \quad 
\operatorname{Var}_{P_0}[S_{\mathrm{SWL}}(h)] = nV_0.
\]
By the classical central limit theorem,
$\frac{S_{\mathrm{SWL}}(h)-n\theta_0}
{\sqrt{n\,V_0}}
\;\stackrel{d}{\longrightarrow}\;
N(0,1).$

Consider the one-sided test with rejection rule
$T_{\mathrm{SWL}}(h)=\mathbf 1\{S_{\mathrm{SWL}}(h)\ge \gamma_{n,\alpha}\},$ then the threshold is 
\[
\gamma_{n,\alpha}= n\theta_0 + z_{1-\alpha}\sqrt{n V_0},
\]
and $z_{1-\alpha}$ denotes the $(1-\alpha)$ quantile of the standard normal distribution.
Then,
\[
P_{H_0}(T_{\mathrm{SWL}}(h)=1)=P_{H_0}\!\left(
\frac{S_{\mathrm{SWL}}(h)-n\theta_0}{\sqrt{nV_0}}\ge z_{1-\alpha}\right)\;\to\;\alpha.
\]
This establishes asymptotic Type~I error control for the SWL test.
\end{proof}

\tyctwo*

\begin{proof}

We write the SWL statistic as
$S_{\mathrm{SWL}}(h)
=\sum_{t=1}^n h(Y_t)\mathbf{1}\{p_t\in I_{\mathrm{local}}\}.$
The mean and variance under $H_1^{(\mathrm{mix})}$:
\[
\theta_1:= \mathbb E_{P_1}\!\left[
h(Y_t)\mathbf{1}\{p_t\in I_{\mathrm{local}}\}\right],\quad
V_1:= \operatorname{Var}_{P_1}\!\left(
h(Y_t)\mathbf{1}\{p_t\in I_{\mathrm{local}}\}\right).
\]
Similarly, under $H_0$,
\[
\theta_0:= \mathbb E_{P_0}\!\left[h(Y_t)\mathbf{1}\{p_t\in I_{\mathrm{local}}\}\right],\quad
V_0:= \operatorname{Var}_{P_0}\!\left(h(Y_t)\mathbf{1}\{p_t\in I_{\mathrm{local}}\}
\right).
\]
Therefore,
$\mathbb E_{P_1}[S_{\mathrm{SWL}}(h)]
= n \theta_1.$ 
Now for any $\theta_e \ge 0$, by exponential Markov inequality,
\[
P_{P_1}(S_{\mathrm{SWL}}(h) < \gamma_{n,\alpha})
\le
e^{\theta_e \gamma_{n,\alpha}}
\mathbb{E}_{P_1}\!\left[
e^{-\theta_e S_{\mathrm{SWL}}(h)}
\right].
\]
Using independence across $t$, 
\begin{align*}
\mathbb{E}\!\left[
e^{-\theta_e S_{\mathrm{SWL}}(h)}
\right]=\prod_{t=1}^n
\mathbb{E}_{P_1}\!\left[
\exp\!\big(-\theta_e h(Y_t)\mathbf{1}\{p_t\in I_{\mathrm{local}}\}
\big)
\right] = \left(M_I(\theta_e)\right)^n,
\end{align*}
where $M_I(\theta_e)
:=\mathbb{E}_{P_1}\!\left[
\exp\!\big(-\theta_e h(Y)\mathbf{1}\{p\in I_{\mathrm{local}}\}
\big)\right].$ Thus,
\begin{align}
   \log P_1(T_{\mathrm{SWL}}(h)=0)
\le
\theta_e \gamma_{n,\alpha}
+ n \log M_I(\theta_e). 
\end{align}
Using the threshold $\gamma_{n,\alpha}
= n\theta_0 + z_{1-\alpha}\sqrt{nV_0},$ we obtain
\begin{align}
\log P_1(T_{\mathrm{SWL}}(h)=0)
&\le \theta_e \Big(n\theta_0 + z_{1-\alpha}\sqrt{nV_0}\Big)+ n \log M_I(\theta_e) \notag \\
&=n\Big(\theta_e \theta_0 + \log M_I(\theta_e)\Big)+ o(n).
\label{eq:main_bound}
\end{align}
Since $\log M_I(\theta_e)$ is the cumulant-generating function(CGF) of $(-h(Y_t)\mathbf{1}\{p_t\in I_{\mathrm{local}}\})$, its first two
Taylor coefficients at $\theta_e=0$ are determined by the mean and variance of $(-h(Y_t)\mathbf{1}\{p_t\in I_{\mathrm{local}}\})$.
Therefore assuming $\mathbb{E}[|h(Y_t)|^3] < \infty$, and for small $\theta_e$,
a Taylor expansion gives 
\[\log M_I(\theta_e)
=-\theta_e \theta_1+\frac{\theta_e^2}{2}V_1+ o(\theta_e^2).\]
Substituting into \eqref{eq:main_bound},
\begin{align}
\log P_1(T_{\mathrm{SWL}}(h)=0)
&\le
n\left(\theta_e \theta_0-\theta_e \theta_1+\frac{\theta_e^2}{2}V_1\right)+ o(n) \notag\\
&= \label{logph1}
n\left(-\theta_e(\theta_1 - \theta_0)+\frac{\theta_e^2}{2}V_1\right)
+ o(n).
\end{align}
Now by definition,
\begin{align}
\theta_1
&= \mathbb{E}_{P_1}\!\left[
h(Y_t)\mathbf{1}\{p_t \in I_{\mathrm{local}}\}
\right] \\
&= (1-\epsilon_n)\mathbb{E}_{P_0}\!\left[h(Y_t)\mathbf{1}\{p_t \in I_{\mathrm{local}}\}\right]
+ \epsilon_n \mathbb{E}_{P_{\mathrm{wm}}}\!\left[h(Y_t)\mathbf{1}\{p_t \in I_{\mathrm{local}}\}\right].
\end{align}
Thus,
\[\theta_1 - \theta_0
=\epsilon_n \left(
\mathbb{E}_{P_{\mathrm{wm}}}\!\left[h(Y_t)\mathbf{1}\{p_t \in I_{\mathrm{local}}\}\right]
-\mathbb{E}_{P_0}\!\left[h(Y_t)\mathbf{1}\{p_t \in I_{\mathrm{local}}\}\right]
\right).\]
Now we use the fact that $\mathbb{E}_{P}\!\left[h(Y_t)\mathbf{1}\{p_t \in I_{\mathrm{local}}\}\right]
=\mathbb{E}_{P}[h(Y_t)\mid p_t \in I_{\mathrm{local}}]\cdot P(p_t \in I_{\mathrm{local}}),$
so that
\begin{align}
\theta_1 - \theta_0
&=
\epsilon_n \rho_\delta
\left(\mathbb{E}_{P_{\mathrm{wm}}}[h(Y_t)\mid p_t \in I_{\mathrm{local}}]-\mathbb{E}_{P_0}[h(Y_t)\mid p_t \in I_{\mathrm{local}}]\right)= \epsilon_n \rho_\delta \Delta^{\textit{ms}}(h).
\end{align}
Substituting this back in \ref{logph1}, we obtain
\begin{align}
\log P_1(T_{\mathrm{SWL}}(h)=0)
\le n\left(-\theta_e \epsilon_n \rho_\delta \Delta^{\textit{ms}}(h)
+\frac{\theta_e^2}{2}V_1\right)+ o(n),
\end{align}
where the remainder term aggregates all higher-order contributions arising from both the moment generating function expansion and the mixture perturbation error.

Now define, $f_b(\theta_e)
=\frac{1}{2}\theta_e^2 V_1
-\theta_e \epsilon_n \rho_\delta \Delta^{\textit{ms}}(h).$
Differentiating, both sides w.r.t. $\theta_e$, we get 
$f_b'(\theta_e)
=V_1 \theta_e-\epsilon_n \rho_\delta \Delta^{\textit{ms}}(h),
\;\; f_b''(\theta_e)=V_1>0.$
Thus setting $f_b'(\theta_e)=0$ gives the minimizer
\[
\theta_e^\star=\frac{\epsilon_n \rho_\delta \Delta^{\textit{ms}}(h)}{V_1}.
\]
Substituting $\theta_e^\star$, yields 
$f_b(\theta_e^\star)=
\frac{1}{2}
\frac{(\epsilon_n \rho_\delta \Delta^{\textit{ms}}(h))^2}{V_1}
-\frac{(\epsilon_n \rho_\delta \Delta^{\textit{ms}}(h))^2}{V_1} 
=-\frac{(\epsilon_n \rho_\delta \Delta^{\textit{ms}}(h))^2}{2V_1}.$
Therefore,
\[
\log P_1(T_{\mathrm{SWL}}(h)=0)
\le- n\frac{(\epsilon_n \rho_\delta \Delta^{\textit{ms}}(h))^2}{2V_1}
+ o(n).
\]
Equivalently,
\[
P_1(T_{\mathrm{SWL}}(h)=0)
\le \exp\!\left(- n\frac{(\epsilon_n \rho_\delta \Delta^{\textit{ms}}(h))^2}{2V_1}+ o(n)
\right),
\]
where the remainder term $o(n)$ is negligible relative to the leading term, i.e.,
$o(n)=o\!\left(n(\epsilon_n \rho_\delta)^2\right)$, and hence the exponent is negative and diverges to $-\infty$ whenever $n(\epsilon_n \rho_\delta)^2\to\infty$. This establishes an exponential bound on the Type~II error probability.

\end{proof}

\dberror*


\section{Proofs of Remark \ref{tc} and Lemma \ref{lem:nlocal_delta}}
\label{proof_t1}

\tc*
\begin{proof}
Assume that $\{X_i\}_{i=1}^n$ are i.i.d.\ from $P_{\theta^*}$ under $H_0:\theta=\theta^*$, where $\theta^*$ is an interior point of the parameter space. Assume standard regularity conditions for parametric maximum likelihood estimation (MLE): (i) the log-likelihood is twice continuously differentiable in a neighborhood of $\theta^*$; (ii) differentiation under the integral sign is valid; (iii) the Fisher information
$I(\theta^*) = \Var_{\theta^*}(\psi(X;\theta^*))$ is finite and strictly positive; and (iv) the MLE $\hat\theta_n$ is consistent.

Let $\ell_n(\theta) = \sum_{i=1}^n \log p(X_i|\theta),
\;\;
\psi(x;\theta) = \frac{\partial}{\partial\theta}\log p(x|\theta)$
denote the log-likelihood and score function, respectively.
The MLE satisfies the score equation
\[
0 = \frac{\partial \ell_n(\hat\theta_n)}{\partial\theta}
  = \sum_{i=1}^n \psi(X_i;\hat\theta_n).
\]
\paragraph{Taylor expansion of the score.}
By a first-order Taylor expansion of the score around $\theta^*$,
\[
0=\sum_{i=1}^n \psi(X_i;\theta^*)+\sum_{i=1}^n
\frac{\partial \psi(X_i;\tilde\theta_n)}{\partial\theta}
(\hat\theta_n-\theta^*),
\]
where $\tilde\theta_n$ lies between $\hat\theta_n$ and $\theta^*$. Divide by $\sqrt{n}$ to obtain
\[
\frac{1}{\sqrt{n}}
\sum_{i=1}^n \psi(X_i;\theta^*)=-\left[\frac{1}{n}\sum_{i=1}^n
\frac{\partial \psi(X_i;\tilde\theta_n)}{\partial\theta}
\right]\sqrt{n}(\hat\theta_n-\theta^*).
\]
Under $H_0$, $E_{\theta^*}[\psi(X;\theta^*)]=0$ and $\Var_{\theta^*}(\psi(X;\theta^*)) = I(\theta^*).$
By the Central Limit Theorem, we can have $\frac{1}{\sqrt{n}}
\sum_{i=1}^n \psi(X_i;\theta^*)
\;\xrightarrow{d}\;
N(0, I(\theta^*))$ and by the Law of Large Numbers and consistency of $\hat\theta_n$, we get
\[
\frac{1}{n}\sum_{i=1}^n\frac{\partial \psi(X_i;\tilde\theta_n)}{\partial\theta}\;\xrightarrow{p}\;E_{\theta^*}\!\left[\frac{\partial \psi(X;\theta^*)}{\partial\theta}\right]
=- I(\theta^*),
\]
where the last equality follows from the information identity.

\paragraph{Asymptotic distribution of the MLE.}
Combining the previous two limits and applying Slutsky's theorem \citep[Theorem 5.5.17]{casella2002statistical} yields $\sqrt{n}(\hat\theta_n-\theta^*)
\;\xrightarrow{d}\;
N(0, I(\theta^*)^{-1}).$

Next define the Fisher information estimator as
$\hat I_n=\frac{1}{n}\sum_{i=1}^n\psi^2(X_i;\hat\theta_n).$ By the Law of Large Numbers and the consistency of $\hat\theta_n$,
$\hat I_n \xrightarrow{p} I(\theta^*).$
Consider the studentized statistic
\[
T_n=\sqrt{n}(\hat\theta_n-\theta^*)\sqrt{\hat I_n}.
\]
Since $\sqrt{n}(\hat\theta_n-\theta^*) \xrightarrow{d} N(0,I(\theta^*)^{-1})$
and $\sqrt{\hat I_n}\xrightarrow{p}\sqrt{I(\theta^*)}$,
an application of Slutsky's theorem yields 
$T_n \xrightarrow{d} N(0,1).$

\paragraph{Asymptotic Type~I error.}

Let $z_{1-\alpha/2}$ denotes the $(1-\alpha/2)$ quantile of the standard
normal distribution.
Then we get
\[
\lim_{n\to\infty}
P_{\theta^*}(|T_n| > z_{1-\alpha/2})=\alpha,
\quad \text{as} \;\; T_n \xrightarrow{d} N(0,1).
\]
Thus the test has asymptotic size $\alpha$ under $H_0$.
\end{proof}

\nloc*
\begin{proof}[Proof of Lemma~\ref{lem:nlocal_delta}]
We know that $n_{\mathrm{local}}(\delta)$ be number of observations for which $p_t \in (r^*-\delta, r^*+\delta)\}$.
Since the $p_t$ are i.i.d.\ given the underlying texts, with density $d(\cdot)$, the count $n_{\mathrm{local}}(\delta)$ follows a $\mathrm{Binomial}(n, P(p_t \in (r^*-\delta, r^*+\delta)))$ distribution, where
$P(p_t \in (r^*-\delta, r^*+\delta)) = \int_{r^*-\delta}^{r^*+\delta} d(x)\,dx.$
Under the assumption that $d(\cdot)$ is continuous at $r^*$ and $d(r^*) > 0$, from \ref{dtrh}, we can write
\[
 P(p_t \in (r^*-\delta, r^*+\delta)) = 2\delta d(r^*) + o(\delta) \;\;\text{as}\; \delta \to 0.
\]
As $\delta \to 0$, therefore, $\mathbb{E}[n_{\mathrm{local}}(\delta)] = n\,P(p_t \in (r^*-\delta, r^*+\delta)) = n \bigl(2\delta\,d(r^*) + o(\delta)\bigr) = 2n d(r^*)\,\delta + o(\delta).$
This shows that $\mathbb{E}[n_{\mathrm{local}}(\delta)] \propto \delta$ as $\delta \to 0$. Finally, since $n_{\mathrm{local}}(\delta) \sim \mathrm{Binomial}(n,P(p_t \in (r^*-\delta, r^*+\delta)))$ and $(n. P(p_t \in (r^*-\delta, r^*+\delta))) \to \infty$ (e.g., as $n \to \infty$ and $\delta \to 0$ with $n\delta \to \infty$), the law of large numbers implies,
\[
\frac{n_{\mathrm{local}}(\delta)}{\mathbb{E}[n_{\mathrm{local}}(\delta)]} \xrightarrow{p} 1,
\]
which completes the proof. Lemma~\ref{lem:nlocal_delta} ensures that the effective sample size inside the localization window has a scaling rate of $n\delta$.
\end{proof}
\vspace{-0.8cm}


\section{Estimating \(\delta\) by Studentized Bootstrap Method (Algorithm for Proposition \ref{prop:delta_neighborhood})}
\label{stu_boot_delta}

\begin{algorithm}[H]
\caption{Studentized Nested Bootstrap Estimation of Localization Width $\delta$}
\label{alg:delta} \small
\begin{algorithmic}[1]
\REQUIRE Observed p-values $\{p_1,\dots,p_n\}$; outer bootstrap size $B_{\mathrm{out}}$; inner bootstrap size $B_{\mathrm{in}}$; significance level $\alpha$
\ENSURE Estimated localization half-width $\hat{\delta}$

\STATE \textbf{Step 1: Compute observed maximizer}
\STATE Compute empirical CDF $F_n$ from $\{p_t\}$
\STATE Compute $r^* = \arg\max_r K_s^{+}(F_n(r), r)$

\STATE \textbf{Step 2: Outer bootstrap loop}
\FOR{$b = 1$ to $B_{\mathrm{out}}$}
    \STATE Resample $\{p_1^{(b)},\dots,p_n^{(b)}\}$ with replacement from $\{p_t\}$
    \STATE Compute $F_n^{(b)}$
    \STATE Compute bootstrap maximizer $r^{*(b)} = \arg\max_r K_s^{+}(F_n^{(b)}(r), r)$
    
    \STATE \textbf{Inner bootstrap (variance estimation)}
    \FOR{$c = 1$ to $B_{\mathrm{in}}$}
        \STATE Resample $\{p_1^{(b,c)},\dots,p_n^{(b,c)}\}$ with replacement from $\{p_t^{(b)}\}$
        \STATE Compute $F_n^{(b,c)}$
        \STATE Compute $r^{*(b,c)} = \arg\max_r K_s^{+}(F_n^{(b,c)}(r), r)$
    \ENDFOR
    \STATE Compute within-bootstrap variance
    $
    \hat{\sigma}_b^2 = \frac{1}{B_{\mathrm{in}}-1}\sum_{c=1}^{B_{\mathrm{in}}}(r^{*(b,c)}-\bar{r}^{*(b)})^2
    $
\ENDFOR

\STATE \textbf{Step 3: Aggregate standard error}
\STATE $\widehat{\mathrm{SE}}_{\mathrm{nested}} = \sqrt{\frac{1}{B_{\mathrm{out}}}\sum_{b=1}^{B_{\mathrm{out}}} \hat{\sigma}_b^2}$

\STATE \textbf{Step 4: Localization width}
\STATE $\hat{\delta} = \widehat{\mathrm{SE}}_{\mathrm{nested}} \cdot z_{1-\alpha/2}$

\end{algorithmic}\normalsize
\end{algorithm}

    where, 
\begin{itemize}
    \item $r^{*(b)}$: Outer bootstrap maximizer from sample $b$ 
    \item $r^{*(b,c)}$: Inner bootstrap maximizer from outer sample $b$, inner sample $c$
    \item $F_n^{(b)}$: Empirical CDF of outer bootstrap sample $b$
    \item $F_n^{(b,c)}$: Empirical CDF of inner bootstrap sample $(b,c)$
    \item Here $p_t^{(b)}$ denotes the $t^{\text{th}}$ observation in the $b^{\text{th}}$ outer bootstrap
sample obtained by resampling with replacement from the original data
    \item $\{p_t\}_{t=1}^n$.
Similarly, $p_t^{(b,c)}$ denotes the $t^{\text{th}}$ observation in the $c^{\text{th}}$ inner
bootstrap sample drawn with replacement from the outer bootstrap sample
$\{p_t^{(b)}\}_{t=1}^n$.

\end{itemize}

\begin{lemma}[Nested Bootstrap Consistency]
\label{res:nested}
Assume $T(F) = \arg\max_r K_s(F(r), r)$ is Hadamard differentiable at $F_0$ with influence function $\phi_F$. 
With $B_{\mathrm{out}}, B_{\mathrm{in}} \to \infty$,
\[
\sqrt{n} \; \widehat{\mathrm{SE}}_{\mathrm{nested}} \;\stackrel{p}{\longrightarrow}\; \sigma.
\]
where $\delta_{p_i}$ is the Dirac delta (point mass) at sample point $p_i$ and $\sigma^2 = \mathbb{E}_F[\phi_F(\delta_p - F)^2]$ is the asymptotic variance of the estimator $T(F_n)$ for $r^* = T(F_0)$.
\end{lemma}
\begin{proof}
    The result follows from the functional delta method (which gives the asymptotic linearity and variance formula) and bootstrap consistency for Hadamard differentiable functionals~\cite{vdvW1996}. See also~\cite{vdvW2000} for extensions.
\end{proof}

\subsection{Proof for Proposition~\ref{prop:delta_neighborhood}}
\ddnc*

\begin{proof}
Let $T(F)=\arg\max_{r\in\mathcal R} K_s(F(r),r)$ denote the localization functional at the regular operating point used for calibration
Assume that, in this neighborhood, the population criterion admits a unique interior maximizer $r^*$ and is twice continuously differentiable with strictly negative curvature at $r^*$. 
Under these regularity conditions, $T$ is Hadamard differentiable at the population distribution corresponding to the regular operating regime, so the functional delta method applies and yields
\[
\sqrt{n}\bigl(T(F_n)-T(F_0)\bigr)=\phi_F(\mathbb G_n)+o_p(1).
\]
where \(\mathbb{G}_n=\sqrt{n}(F_n-F_0)\) is the empirical process.
Consequently, $\sqrt{n}\bigl(T(F_n)-T(F_0)\bigr)\stackrel{d}{\to}N(0,\sigma^2),$ for some asymptotic variance \(\sigma^2\).
The inner bootstrap yields a consistent estimate of the conditional variance of the bootstrap maximizer by bootstrap consistency for Hadamard differentiable functionals, and averaging these conditional variance estimates over the outer bootstrap produces a consistent estimator of this variance scale.
The nested bootstrap consistently estimates this variance scale, and by Lemma~\ref{res:nested},
\[
\sqrt{n}\,\widehat{\mathrm{SE}}_{\mathrm{nested}}
\stackrel{p}{\longrightarrow}\sigma.
\]
Define $\hat{\sigma}
:=\sqrt{n}\,\widehat{\mathrm{SE}}_{\mathrm{nested}},$
so that \(\hat{\sigma}\stackrel{p}{\longrightarrow}\sigma\).
Therefore,
\[
\hat{\delta}=z_{1-\alpha/2}\,\widehat{\mathrm{SE}}_{\mathrm{nested}}
=\frac{\hat{\sigma}}{\sqrt n}\,z_{1-\alpha/2}.
\]

\end{proof}
Bootstrap trades a little power for safety. It avoids overfitting the noise, but it pays for that caution with weaker detection. However, the value of the localization width, that is theoretically power optimal, is a function of unknown parameters, such as the true noise level and the local sensitivity of the score function, which are not easily estimated in practice. It is for this reason that the bootstrap method is an attractive alternative. While the bootstrap method is conservative and not always power optimal, it provides a robust and practical solution that works well in finite samples without needing to explicitly estimate the unknown parameters.


\section{Advantage of using Studentised Bootstrap method over a most feasible alternative method (Lepski's Approach) for \(\delta\)'s Estimation and Comparison}
\label{alt_method}
\textbf{Goal}: Select $\hat{\delta}$ to maximize power while maintaining Type~I error control at level $\alpha$.

\subsection{Justification for Remark \ref{prop:bootstrap_computational}}

\bcs*

\begin{proof}
Let $\theta_k^w = P\bigl(p_t \in I_{\mathrm{local}}(\delta_k)\bigr).$
Under $H_0$, $\mathbb{E}[\hat{\theta}_k^w] = \theta_{0,k}^w$, while under $H_1^{\mathrm{mix}}$, $\mathbb{E}[\hat{\theta}_k^w] = \theta_{1,k}^w > \theta_{0,k}^w$.
Since $C_n(\delta_k)$ is the count of samples in $I_{\mathrm{local}}(\delta_k)$, then $C_n(\delta_k) = \sum_{t=1}^n \mathbf{1}\{p_t \in I_{\mathrm{local}}(\delta_k)\},$
Each observation falls independently in the neighborhood
\(I_{\mathrm{local}}(\delta_k)\) with probability \(\theta_k^w\).
Assume that \(\{\mathbf{1}\{p_t \in I_{\mathrm{local}}(\delta_k)\}\}_{t=1}^n\) are independent Bernoulli variables with success probability \(\theta_k^w\).
Then we have $C_n(\delta_k) \sim \mathrm{Binomial}(n,\theta_k^w).$
Therefore $\hat{\theta}_k^w = \frac{C_n(\delta_k)}{n},
\;\;
\mathrm{Var}(\hat{\theta}_k^w)=\frac{\theta_k^w(1-\theta_k^w)}{n}.$

Under $H_0$ this becomes
\[
\mathrm{Var}(\hat{\theta}_k^w)=\frac{\theta_{0,k}^w(1-\theta_{0,k}^w)}{n},
\]
so the standard error is
\[
\sigma_k=\sqrt{\frac{\theta_{0,k}^w(1-\theta_{0,k}^w)}{n}}.
\]
The confidence interval is $I_k =
\left[\hat{\theta}_k^w - \sigma_k \eta,\;\hat{\theta}_k^w + \sigma_k \eta\right].$ By the classical central limit theorem for Bernoulli averages (equivalently, for the binomial proportion estimator), we have $\frac{\hat{\theta}_k^w-\theta_{0,k}^w}{\sigma_k}\xrightarrow{d} N(0,1)$ as $n \to \infty$.
To maintain coverage $1-\alpha$ over $M$ grid points by union bound, we require \\$\mathbb{P}_0(\text{at least one CI misses } \theta_{0,k}^w) \leq \alpha,$ 
 i.e. we want the overall probability of false rejection to be controlled at level $\alpha$. To control family-wise error i.e. P(false rejection anywhere),
$P_0(\text{reject }H_0)\leq P_0(\text{some CI misses})\leq\alpha.$ Here, CI denotes confidence interval. Therefore,

\begin{align}
P(\text{At least one miss})
&= \mathbb{P}\!\left(\bigcup_{k=1}^M
\{|\hat{\theta}_k^w-\theta_{0,k}^w|>\sigma_k \eta\}\right) \notag\\
&\le \sum_{k=1}^M
\mathbb{P}_0\Bigl(
|\hat{\theta}_k^w-\theta_{0,k}^w|>\sigma_k \eta
\Bigr) \le \sum_{k=1}^M 2\Phi(-\eta)
= 2M\Phi(-\eta),
 \notag
\end{align}
which gives $2M \Phi(-\eta) \le \alpha$, and can be rearranged further as
\[
    2M \Phi(-\eta) \le \alpha 
     \implies \Phi(-\eta) \le \frac{\alpha}{2M} 
     \implies  -\eta \le \Phi^{-1}(\dfrac{\alpha}{2M}) 
     \implies \eta \ge \Phi^{-1}(1-\dfrac{\alpha}{2M}). 
\]
(Using the standard Gaussian tail approximation, $\Phi^{-1}(1-x)\asymp \sqrt{2\log(1/x)} \quad\text{as }x\downarrow 0$.)
Thus, yielding the Bonferroni-adjusted critical value $\eta = \sqrt{2\log(2M/\alpha)}= \sqrt{2\log M}\,(1+o(1))  \approx \sqrt{2\log M} \quad \text{as}$
$M \to \infty.$ Lepski's approach selects $\hat{\delta}_{\text{Lepski}} = \delta_{\hat{k}}$ such that $\hat{k}=\max\left\{k \in \{1,\dots,M\}:\bigcap_{j \le k} I_j \ne \emptyset\right\}$ i.e. the largest window where all confidence intervals remain mutually consistent.     
\end{proof}

\paragraph{Remark}
Under standard bootstrap regularity conditions, the studentized bootstrap consistently
approximates the sampling distribution of the adaptive statistic. Since the bootstrap
resamples approximate a single sampling distribution rather than constitute separate
hypothesis tests, no multiplicity correction over the $B$ resamples is required; hence
the asymptotic one-sided critical value remains $z_{1-\alpha}$.


\section{Theoretical Derivation of Local Asymptotic Power Expression}
\label{power_derive}

Let \(\theta\) be the expectation of our score function within the neighborhood around \(r^*\) i.e. $\theta =\mathbf E[h(Y_i) \mathbf{1}\{p_t\in I_{\mathrm{local}}\}] = \mathbf E[h(Y_i) \mathbf{1}_{( r^* - \delta < p_i < r^* + \delta)}].$
And, under adopted LAN(Local Asymptotic Normality) setup our hypotheses are, 

$\text{Under } H_0 \text{ (human written):} \;\;
\theta_0 = \mathbf E_{P_0}[h(Y_i) \mathbf{1}\{p_t\in I_{\mathrm{local}}\}]$ and 

$\text{Under } H_1^{(n)} \text{ (LLM + edits):} \;\;
\theta_1 =  \mathbf E_{H_1 ^{(n)}}[h(Y_i) \mathbf{1}\{p_t\in I_{\mathrm{local}}\}]=\theta_0 + \frac{\delta_a}{\sqrt{n}}.$ 
\subsection{LAN as working framework for our sparse-mixture setup.}
\label{lanjust2}
\begin{figure}[h]
\centering
\includegraphics[scale=0.6]{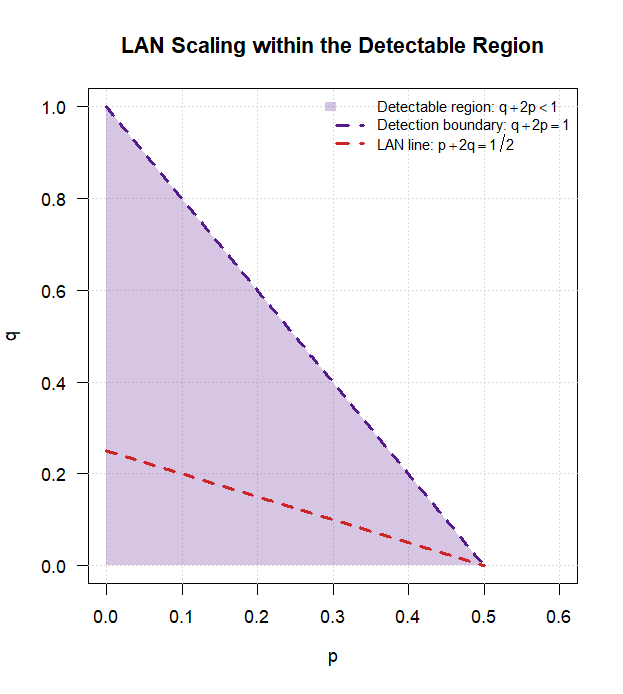}
\caption{For LAN scaling, obtained $p+2q=1/2$ lies within the detectable region $q+2p<1$ for $0<p\le\tfrac{1}{2}$.}
\label{fig:landet}
\end{figure}

LAN is a framework for studying the alternatives that approach the null as $n\to \infty$, typically at the $n^{-1/2}$
scale. This scaling with a local signal parameter $(\delta_a)$, is standard as a working framework in
sparse-mixture detection and corresponds to the critical regime where the
signal strength is neither too weak (impossible detection) nor too
strong (trivial detection). 
Under this regime, the standardized mean shift has a finite, non-zero limit, yielding a non-degenerate local asymptotic power (strictly between $\alpha$ and $1$), 
enabling a meaningful comparison of tests and derivation of sharp detection boundaries. 
In our sparse-mixture model with contamination fraction $\epsilon_n \asymp n^{-p}$ and 
local perturbation $\Delta_n \asymp n^{-q}$, the per-observation mean shift is
$\theta_1 - \theta_0
\asymp n^{-p} \cdot n^{-2q} = n^{-(p+2q)}$ (also from Equation \eqref{drifteq}).
Thus, comparing with LAN scaling we get $-(p+2q)=-0.5$ i.e.
$p+2q = 1/2$, which lies strictly inside the detectable region $q+2p < 1$, for $p \in (0, 1/2]$ (see Figure~\ref{fig:landet}).  
Without this scaling, the non-centrality parameter 
would either diverge (power $\to 1$, trivial detection) or vanish (power $\to \alpha$, indistinguishable from null), making test comparison impossible. Thus LAN is used as an working framework rather than replacing the sparse mixture model.
\paragraph{Justification of the $1/\sqrt{n}$ type scaling in (LAN) rate:}
Assume the parametric model $\{P_\vartheta:\vartheta\in\Theta\}$ satisfies the
\emph{local asymptotic normality (LAN)} property at $\vartheta_0$ (true parameter value under null model) i.e. for every fixed $u$ (local parameter shift)
the log-likelihood ratio admits the expansion
\[
\log\frac{dP_{\vartheta_0+u/\sqrt{n}}^{(n)}}{dP_{\vartheta_0}^{(n)}}
= u^\top Z_n - \frac{1}{2}u^\top I_{\vartheta_0}u + o_{P_{\vartheta_0}}(1),
\qquad
Z_n \Rightarrow \mathcal{N}(0,I_{\vartheta_0}),
\]
where $I_{\vartheta_0}$ is the Fisher information and $Z_n$ is the central sequence.
Consequently, under the local alternatives $\vartheta_n=\vartheta_0+u/\sqrt{n}$, any regular
test statistic has an asymptotic non-degenerate (typically non-central normal) limit, yielding
non-trivial limiting power strictly between $\alpha$ and $1$. In contrast, perturbations larger
than $1/\sqrt{n}$ lead to power $\to 1$ (trivial detection), whereas smaller perturbations lead
to power $\to \alpha$ (indistinguishable from the null).
(See Van der Vaart or Le Cam's asymptotic theory \citep{van2000asymptotic, lecam1986asymptotic, lecam1972limits}).
\newpage
We have our steps for testing : 
\begin{enumerate}
    \item Identify $r^* = \arg\max_{r \in [p_+, 1)} K_s^{+}(F_n(r),F_0(r))$
    \item Localize to neighborhood $[r^* - {\delta}, r^* + {\delta}]$ 
    \item Define standardized test statistic (here considering the equivalent test for comparing with Tr-GoF, though our original test is sum score statistics based.)
    \[
T_n^{\mathrm{local}} = \frac{\sum_{t=1}^n h(Y_t) \mathbf{1}(p_t \in I_{\mathrm{local}}) - n\theta_0}{\sqrt{n V_0}},
\]
where $V_0 = \mathrm{Var}_{P_0}[h(Y_i) \mathbf{1}\{p_t\in I_{\mathrm{local}}\}]$.

\end{enumerate}
\paragraph{Remark (Locality and Effective Sample Size).}
The locality of the procedure is encoded through the indicator 
$\mathbf{1}(p_i \in I_{\mathrm{local}})$, which restricts the statistic to a neighborhood around $r^*$. The corresponding effective sample size is 
$n_{\mathrm{local}} \asymp \rho_\delta\, n$, where $\rho_\delta = P_0(p_i \in I_{\mathrm{local}})$. 

In the local asymptotic parametrization, this dependence is absorbed into the local signal parameter $\delta_a$, so that the shift is written as 
$\theta_1 = \theta_0 + \delta_a / \sqrt{n}$. Thus, the “locality” is reflected through the definition of $\delta_a$, while the asymptotic scaling is expressed in terms of the global sample size $n$.


\subsection{Local Asymptotic Power Expression [Details Related to Theorem \ref{prop:bootstrap_power_expression}]}
\label{bootpower}

In this section, we will prove Theorem~\ref{prop:bootstrap_power_expression}. For this, we need some auxiliary results, that we prove first.

\begin{lemma}
\label{lem:variance_contamination_local}
Under the localized mixture alternative
$H_1^{\mathrm{mix}}: Y_i \sim (1-\epsilon_n)P_0 + \epsilon_n P_{\mathrm{wm}}$ for $i$ such that $p_i\in I_{\mathrm{local}}$,
the variance of the score function satisfies
\[
V_1=(1-\epsilon_n)V_0+\epsilon_n V_{\mathrm{wm}}
+\epsilon_n(1-\epsilon_n)(\theta_{\mathrm{wm}}-\theta_0)^2.
\]
\end{lemma}

\begin{proof}

\begin{align}
H_0 &: Y_i \sim P_0, \notag\\
H_1^{\text{mix}} &: Y_i \sim (1-\epsilon_n)P_0 + \epsilon_n P_{\text{wm}}, \;\; p_i\in I_{\mathrm{local}}. \notag
\end{align}
Consider the localized setup where
$\theta_0 = \mathbb{E}_{P_0}[h(Y_i)\mathbf{1}\{p_t\in I_{\mathrm{local}}\}]$ and 
$V_0 = \mathrm{Var}_{P_0}(h(Y_i)\mathbf{1}\{p_t\in I_{\mathrm{local}}\})$.
Similarly,
$\theta_{\mathrm{wm}} = \mathbb{E}_{P_{\mathrm{wm}}}[h(Y_i)\mathbf{1}\{p_t\in I_{\mathrm{local}}\}]$ and 
$V_{\mathrm{wm}} = \mathrm{Var}_{P_{\mathrm{wm}}}(h(Y_i)\mathbf{1}\{p_t\in I_{\mathrm{local}}\})$.
Now,
$V_1=\mathrm{Var}_{P_1}(h(Y_i)\mathbf{1}\{p_t\in I_{\mathrm{local}}\})
=\mathbb{E}_{P_1}[h(Y_i)^2\mathbf{1}\{p_t\in I_{\mathrm{local}}\}]
-\mathbb{E}_{P_1}^2[h(Y_i)\mathbf{1}\{p_t\in I_{\mathrm{local}}\}].$

Also, we get
$\mathbb{E}_{P_1}[h(Y_i)\mathbf{1}\{p_t\in I_{\mathrm{local}}\}]
=(1-\epsilon_n)\theta_0+\epsilon_n\theta_{\mathrm{wm}}$ 
and $\mathbb{E}_{P_1}[h(Y_i)^2\mathbf{1}\{p_t\in I_{\mathrm{local}}\}]
=(1-\epsilon_n)(V_0+\theta_0^2)+\epsilon_n(V_{\mathrm{wm}}+\theta_{\mathrm{wm}}^2).$ Therefore,
\begin{align}
V_1 &= [(1-\epsilon_n)(V_0+\theta_0^2)+\epsilon_n(V_{\mathrm{wm}}+\theta_{\mathrm{wm}}^2)] - [(1-\epsilon_n)\theta_0+\epsilon_n\theta_{\mathrm{wm}}]^2 \notag\\
&= [(1-\epsilon_n)(V_0+\theta_0^2)+\epsilon_n(V_{\mathrm{wm}}+\theta_{\mathrm{wm}}^2)] - [\theta_0+\epsilon_n(\theta_{\mathrm{wm}}-\theta_0)]^2. \notag\\
&= (1-\epsilon_n)V_0+\epsilon_n V_{\mathrm{wm}}+ (1-\epsilon_n)\theta_0^2+\epsilon_n\theta_{\mathrm{wm}}^2 - [\theta_0^2+2\epsilon_n\theta_0(\theta_{\mathrm{wm}}-\theta_0)+\epsilon_n^2(\theta_{\mathrm{wm}}-\theta_0)^2]. \notag
\end{align}
Now, the shift (\(V1 - (1-\epsilon_n)V_0 + \epsilon_n V_{wm}\)) that we encounter here is, 
\begin{align}
\text{Shift} &= (1-\epsilon_n)\theta_0^2+\epsilon_n\theta_{\mathrm{wm}}^2-\theta_0^2 -2\epsilon_n\theta_0(\theta_{\mathrm{wm}}-\theta_0)-\epsilon_n^2(\theta_{\mathrm{wm}}-\theta_0)^2 \notag\\
&= \epsilon_n(\theta_{\mathrm{wm}}^2-\theta_0^2)-2\epsilon_n\theta_0(\theta_{\mathrm{wm}}-\theta_0)-\epsilon_n^2(\theta_{\mathrm{wm}}-\theta_0)^2 \notag\\
&= \epsilon_n(\theta_{\mathrm{wm}}-\theta_0)(\theta_{\mathrm{wm}}+\theta_0-2\theta_0)-\epsilon_n^2(\theta_{\mathrm{wm}}-\theta_0)^2 \notag\\
&= \epsilon_n(\theta_{\mathrm{wm}}-\theta_0)^2-\epsilon_n^2(\theta_{\mathrm{wm}}-\theta_0)^2 \notag\\
&= \epsilon_n(1-\epsilon_n)(\theta_{\mathrm{wm}}-\theta_0)^2. \notag
\end{align}
Thus, the final expression of $V_1$ is
\begin{equation}
V_1=(1-\epsilon_n)V_0+\epsilon_n V_{\mathrm{wm}}+\epsilon_n(1-\epsilon_n)(\theta_{\mathrm{wm}}-\theta_0)^2.
\end{equation}

\end{proof}

\begin{remark}
\label{rmg}
Moreover, in the localized setup and in sparse regime $\epsilon_n \asymp n^{-p}$ with $p\in(0,1/2]$,
we have $V_1/V_0 \to 1$.
\end{remark}

\begin{proof}

Consider the localized setup with index set $\mathcal I_n=\{i: p_i\in I_{\mathrm{local}}\}$ and size $n_{\mathrm{local}}=|\mathcal I_n|$. The variables $\{Y_i\}_{i\in\mathcal I_n}$ are independent under both $H_0$ and $H_1^{\mathrm{mix}}$, given the observed token sequence $\mathbf{w} = (w_1,\ldots,w_n)$, and hence form a triangular array with independent entries.
Thus, 
$\mathrm{Var}_{P_1}\!\left(\sum_{t=1}^n h(Y_t)\mathbf{1}(p_t \in I_{\mathrm{local}})\right)
= \sum_{t=1}^n \mathrm{Var}_{P_1}(h(Y_t)\mathbf{1}(p_t \in I_{\mathrm{local}}))
= n V_1.$ (see~\ref{sec:background})
Note that $\theta_1 = \mathbb{E}_{P_1}[h(Y)\mathbf{1}\{p_t\in I_{\mathrm{local}}\}]$ already incorporates localization through the indicator function. Hence, sums scale with the global sample size $n$, rather than $n_{\mathrm{local}}$.
Now, the standardized test statistic is
\[
T_n^{\mathrm{local}} =  \frac{\sum_{t=1}^n h(Y_t) \mathbf{1}(p_t \in I_{\mathrm{local}}) - n\theta_0}{\sqrt{n V_0}}.
\]
Hence,
\[
\mathrm{Var}_{P_1}(T_n^{\mathrm{local}})
= \frac{\mathrm{Var}_{P_1}\!\left(\sum_{t=1}^n h(Y_t) \mathbf{1}(p_t \in I_{\mathrm{local}})\right)}{nV_0}
= \frac{nV_1}{nV_0}
= \frac{V_1}{V_0}.
\]
From Lemma~\ref{lem:variance_contamination_local},
\[
\frac{V_1}{V_0}
= (1-\epsilon_n) + \epsilon_n \frac{V_{\mathrm{wm}}}{V_0}
+ \epsilon_n (1-\epsilon_n)\frac{(\theta_{\mathrm{wm}}-\theta_0)^2}{V_0}.
\]
Since $n_{\mathrm{local}}\to\infty$ in probability and the summands are conditionally independent and hence a standard triangular-array CLT yields $T_n^{\mathrm{local}} \stackrel{d}{\longrightarrow} N\!\left(0,\frac{V_1}{V_0}\right).$
For the unconditional CLT, we can use Anscombe's theorem \citet[Theorem 3.1]{Gut2009StoppedRandomWalks}.

\medskip
As per the setup \(\epsilon_n \asymp n^{-p},\; p \in (0, 1/2]\) ((as also described in \cite{li2025robust}), if \(n \to \infty \;\; then\;\; \epsilon_n \to 0\), so \(\dfrac{V_1}{V_0}\longrightarrow 1\). Under the sparse regime, we have $\frac{V_1}{V_0} \to 1$, yielding asymptotic variance of $T_n^{\mathrm{local}}$ as $1$.
In general (e.g., under fixed contamination), the limiting variance is $\frac{V_1}{V_0} \neq 1$, and this variance inflation can be accounted in the power expression.
Thus, under the sparse regime, the asymptotic variance converges to $1$.
\end{proof}
Also another related discussion be for our test, we have 
the localized statistic: (after standardization of our sum based statistic)
$T_n^{\mathrm{local}} = \frac{\sum_{t=1}^n h(Y_t)\,\mathbf{1}(p_t \in I_{\mathrm{local}}) - n \theta_0}{\sqrt{n V_0}}$,
where $\theta_0 = E_{H_0}[h(Y_i) \mathbf{1}\{p_t\in I_{\mathrm{local}}\}]$ and $V_0 = Var_{H_0}[h(Y_i)\mathbf{1}\{p_t\in I_{\mathrm{local}}\}]$. And we have \(I_{\mathrm{local}}=(r^*-\delta, r^*+\delta)\). Therefore, 

\begin{align}
\label{exsh}
    T_{n}^{\mathrm{local}} &= \frac{\sum_{t=1}^n h(Y_t)\,\mathbf{1}(p_t \in I_{\mathrm{local}}) - n\theta_1 + n\theta_1 - n\theta_0}{\sqrt{n V_0}} \nonumber \\
    &= \frac{\sum_{t=1}^n h(Y_t)\,\mathbf{1}(p_t \in I_{\mathrm{local}}) - n\theta_1}{\sqrt{n V_0}} + \frac{n(\theta_1 - \theta_0)}{\sqrt{n V_0}}.
\end{align}
Thus the non-centrality parameter is the mean shift of the statistic under the alternative relative to its null mean, measured in units of
the null standard deviation and therefore we take the excess shift
$\frac{n(\theta_1 - \theta_0)}{\sqrt{n V_0}}$ as the non-centrality
parameter.
\pe*

\begin{proof}
The sparse-mixture model determines the exact mean and variance under
$H_1^{\mathrm{mix}}$. To study non-degenerate local asymptotic power,
we additionally consider the sequence of mixture alternatives for which
the induced localized-score shift satisfies

Under the mixture alternative $H_1^{\mathrm{mix}}$, the mean and variance are given by $\theta_1$ and $V_1$ as derived above. In the sparse regime $\epsilon_n \to 0$, to study non-degenerate local asymptotic power,
we additionally consider the sequence of mixture alternatives for which
the induced localized-score shift satisfies
\[
H_1^{(n)}:\quad \theta_1 = \theta_0 + \frac{\delta_a}{\sqrt{n}},
\]
and analyze the asymptotic distribution under this local alternative. By using Remark \ref{rmg}, we can have
\[
    \frac{\sum_{t=1}^n h(Y_t)\,\mathbf{1}(p_t \in I_{\mathrm{local}}) - n\theta_1}{\sqrt{n V_1}} \xrightarrow{d} \mathcal{N}(0, 1).
\]
Under the adopted LAN-style local-power parametrization for the localized score,
\citep{lecam1972limits,van2000asymptotic}, $\theta_1$ approaches $\theta_0$ at a rate of $O(1/\sqrt{n})$). The variance also behaves accordingly. Thus, $V_1 \to V_0$ as $n \to \infty$. 
Now by Slutsky's Theorem \citep[Theorem 5.5.17]{casella2002statistical}, we can replace the denominator $\sqrt{V_1}$ with $\sqrt{V_0}$ and it does not change the asymptotic distribution:
\begin{equation}
    Z^{(d)} = \frac{\sum_{t=1}^n h(Y_t)\,\mathbf{1}(p_t \in I_{\mathrm{local}}) - n\theta_1}{\sqrt{n V_0}} \xrightarrow{d} \mathcal{N}(0, 1).
\end{equation}
\paragraph{The Non-Centrality Parameter:} 
 Now for $\delta_{\text{shift}} = \theta_1 - \theta_0$, we had the following expression from equation \eqref{exsh}: 
\[
    \text{Excess shift} = \frac{n(\theta_1 - \theta_0)}{\sqrt{n V_0}} 
    = \dfrac{\delta_{\text{shift}} \sqrt{n}}{\sqrt{V_0}}.
\]
And we defined this shift as the non-centrality parameter $\lambda^{\mathrm{SWL}}$ such that $\lambda^{\mathrm{SWL}} = \frac{\delta_{\text{shift}} \sqrt{n}}{\sqrt{V_0}}$. And by bootstrap consistency: $\hat{\sigma}_n \xrightarrow{p} \sqrt{V_0}$. Now by combining, \(T_{n}^{\mathrm{local}} = Z^{(d)} + \lambda^{\mathrm{SWL}}\), since $Z^{(d)} \stackrel{asy}{\sim} \mathcal{N}(0,1)$, the final asymptotic distribution is
\begin{equation}
    T_{n}^{\mathrm{local}} =  \frac{\sum_{t=1}^n h(Y_t) \mathbf{1}(p_t \in I_{\mathrm{local}}) - n\theta_0}{\sqrt{n V_0}} = \frac{\sum_{p_i\in I_{\mathrm{local}}} h(Y_i) - n\theta_0}
{\sqrt{nV_0}}\xrightarrow{d} \mathcal{N}(\lambda^{\mathrm{SWL}}, 1).
\end{equation}
Equivalently, for asymptotics:
\[
    \sum_{p_i \in I_{\mathrm{local}}} h(Y_i) \sim \mathcal{N}(n\theta_1, n V_0), \;\; \text{under $H_1^{(n)}$}.
\]
For moderate or large positive $\lambda^{\mathrm{SWL}} > 0$, the second term is negligible, so we take our power expression as 
${\text{Power}_{\text{local}} = \Phi(\lambda^{\mathrm{SWL}} - z_{1-\alpha/2})}$.
\end{proof}

\subsection{Proof of Corollary \ref{thm:fixed_contamination_power}}
\label{fcp1}
\fcp*

\begin{proof}

 Now let us analyze the problem in the fixed regime where the contamination fraction $\epsilon \in (0, 1)$ is finite and then validate its consistency with the asymptotic sparse regime. Here we analyze $H_1^{\text{mix}}$ rather than the local $H_1^{(n)}$ since the contamination level does not vanish asymptotically.
This complements the sparse regime by characterizing behavior under non-vanishing contamination levels.

Let $Y_1, \dots, Y_n$ be pivots. We define the localized window around the estimated peak $r^*$ as $I_{\mathrm{local}} = [r^* - \delta, r^* + \delta]$ and the window width is $2\delta$.
\begin{align}
    H_0&: Y_i \sim P_0 \quad \text{(Null/Human)}\\
    H_1^{\text{mix}}&: Y_i \sim (1-\epsilon)P_0 + \epsilon P_{\text{wm}} \quad \text{(Watermarked)}.
\end{align}

Signal (mean shift) is
\begin{equation}
\delta_{\text{shift}}= (\theta_1 - \theta_0 )=  \epsilon(\theta_{\text{wm}} - \theta_0).
\end{equation}
The variance under $H_1^{\text{mix}}$ is \(V_1 = Var_{P_1}[h(Y)]\) and by law of total variance for $Y_i \sim (1-\epsilon)P_0 + \epsilon P_{\text{wm}}$ is $V_1 = \mathbb{E}[\text{Var}(h(Y_i)|Z^{(a)}] + \text{Var}(\mathbb{E}[h(Y_i)|Z^{(a)}])$, where $Z^{(a)} \sim \text{Bernoulli}(\epsilon)$. Hence, we get
\begin{align*}
\mathbb{E}[\text{Var}(h(Y_i)|Z^{(a)})] &= (1-\epsilon)V_0 + \epsilon \text{Var}_{\text{wm}}[h(Y)],\\
\text{Var}(\mathbb{E}[h(Y_i)|Z^{(a)}]) &= \epsilon(1-\epsilon)(\theta_{\text{wm}} - \theta_0)^2.
\end{align*}
Thus, \(V_1 = (1-\epsilon) V_0 + \epsilon . \vr_{\text{wm}}[h(Y)] + \epsilon(1-\epsilon)(\theta_{\text{wm}} - \theta_0)^2\).
For concentrated watermarks, where $\vr_{\text{wm}}[h(Y)]$ is small, then $V_1 \approx V_0 + \epsilon(1-\epsilon)(\theta_{\text{wm}} - \theta_0)^2$ and non-centrality parameter is
\begin{equation}
\lambda^{\mathrm{SWL}} = \frac{n(\theta_1 - \theta_0)}{\sqrt{n V_0}} = \sqrt{n} \frac{\theta_1 - \theta_0}{\sqrt{V_0}}.
\end{equation}
Therefore, under $H_1^{\text{mix}}$,
$T_n^{\mathrm{local}} \sim N(\lambda^{\mathrm{SWL}}, \frac{V_1}{V_0})$, where
\begin{equation}
\label{eq:v1v0}
 \frac{V_1}{V_0} = 1 + \frac{\epsilon(1-\epsilon)(\theta_{\text{wm}} - \theta_0)^2}{V_0},
\end{equation}
and the non-centrality parameter is
\begin{equation}
\label{eq:lambda_local}
\lambda^{\mathrm{SWL}} = \sqrt{n} \frac{\epsilon(\theta_{\text{wm}} - \theta_0)}{\sqrt{V_0}}.
\end{equation}

\paragraph{Exact Formula in Fixed Regime}

In the fixed contamination regime with finite $\epsilon \in (0,1)$, we get our power expression using equations \eqref{eq:v1v0},\eqref{eq:lambda_local}.

\begin{equation}
\text{Type~II Error: } \beta = \Phi\left( \frac{z_{1-\alpha/2} - \sqrt{n} \frac{\epsilon(\theta_{\text{wm}} - \theta_0)}{\sqrt{V_0}}}{\sqrt{1 + \frac{\epsilon(1-\epsilon)(\theta_{\text{wm}} - \theta_0)^2}{V_0}}} \right),
\end{equation}

\begin{equation}
\text{Power: } 1 - \beta = 1 - \Phi\left( \frac{z_{1-\alpha/2} - \lambda^{\mathrm{SWL}}}{\sqrt{V_1/V_0}} \right).
\end{equation}
\end{proof}
But again asymptotic power of the two-sided test is
\[
\Phi\!\left(\frac{\lambda^{\mathrm{SWL}}-z_{1-\alpha/2}}{\sqrt{V_1/V_0}}\right)
+
\Phi\!\left(\frac{-\lambda^{\mathrm{SWL}}-z_{1-\alpha/2}}{\sqrt{V_1/V_0}}\right).
\]
Thus for moderate or large positive $\lambda^{\mathrm{SWL}}$, the second term
is negligible, yielding the approximation, 
$1-\Phi\!\left(\frac{z_{1-\alpha/2}-\lambda^{\mathrm{SWL}}}{\sqrt{V_1/V_0}}\right).$


\subsection{Proof of Corollary \ref{sparse_ncp}}
\paragraph{For Sparse Contamination Regime:}

\srn*
\begin{proof}

In the sparse regime, the contamination fraction decreases with sample size. Specifically, let \(\epsilon_n = \frac{m}{\sqrt{n}}\), where, $m > 0$ is a fixed constant (signal intensity parameter). As $n \to \infty$, contamination $\epsilon_n \to 0$ (vanishing), but scaled signal $\sqrt{n} \epsilon_n = m$ remains constant.

If we substitute $\epsilon_n = m / \sqrt{n}$ into the non-centrality formula, we get $\lambda^{\mathrm{SWL}} = \sqrt{n} \frac{\epsilon_n (\theta_{\text{wm}} - \theta_0)}{\sqrt{V_0}}= \sqrt{n} \frac{\frac{m}{\sqrt{n}} (\theta_{\text{wm}} - \theta_0)}{\sqrt{V_0}}
= m \frac{\theta_{\text{wm}} - \theta_0}{\sqrt{V_0}}. $
Therefore in the sparse contamination regime with $\epsilon_n = m / \sqrt{n}$ as $n \to \infty$, for moderate or large positive
$\lambda^{\mathrm{SWL}}$, we get our limiting power as
$1 - \Phi\!\left(z_{1-\alpha/2}-m\,\frac{\theta_{\mathrm{wm}} - \theta_0}{\sqrt{V_0}}
\right)$.

In the sparse local regime, the non-centrality parameter is conserved in the limit, with \(\lambda^{\mathrm{SWL}} = \frac{m(\theta_{\text{wm}} - \theta_0)}{\sqrt{V_0}}\)
, which depends on the signal intensity $m$.
In the process, by sparsity suppressing contamination, the variance inflation factor is subject to $V_1/V_0 \to 1$, and therefore for moderate or large positive
$\lambda^{\mathrm{SWL}}$, the asymptotic power assumes the form $1 - \Phi(z_{1-\alpha/2} -\lambda^{\mathrm{SWL}})$. This limit is non-degenerate and critically depends on the scaling $\epsilon_n = m/\sqrt{n}$ which maintains the intrinsic detection difficulty; if a fixed contamination proportion $\epsilon$ is used, then the power would instead be an asymptotic regime of triviality. 
The formula for fixed $\epsilon$ is the general case and the sparse formula is the limit when contiguous.

\end{proof}

\section{How Power has Delta (\(\delta\)) dependency}
\label{delta_dependancy}

\subsection*{Neighborhood Width and Power Tradeoff}
\label{subsec:delta_tradeoff}

Let's denote $V_{\mathrm{total}}(\delta)
:=\mathrm{Var}_{P_0}\!\bigl(h(Y)\mathbf{1}{(p_t\in(r^*-\delta,r^*+\delta))}\bigr),$ which is a rename for $V_0$ in order to emphasize and study the total variance effect and further tradeoff. The localization width $\delta$ affects power through two competing
mechanisms: signal accumulation and variance inflation.
Recall that the non-centrality parameter is
\[
\lambda^{\mathrm{SWL}}(\delta)
=
\frac{\delta_{\text{shift}} \sqrt{n}}
{\sqrt{V_{\mathrm{total}}(\delta)}}.
\]

\paragraph{Signal accumulation.}
As the neighborhood expands, the number of contributing observations grows. Recall that $\rho_\delta
= P(p_t \in I_{\mathrm{local}})
= 2\delta\, d(r^*) + o(\delta)$ and under the mixture alternative, $\delta_{\text{shift}} = \theta_1 - \theta_0$, which can be written as
$\epsilon_n \left( \mathbb{E}_{P_{\mathrm{wm}}}[h(Y_t)\mathbf{1}(p_t \in I_{\mathrm{local}})] - \theta_0 \right).$
Using the local perturbation model (see prerequisite of \ref{lpm})
$h(Y_t)=\log(1+\Delta_n \iota(Y_t))=\Delta_n \iota(Y_t)+O(\Delta_n^2)$, where $\iota(Y_t)$ denotes the mean-zero function describing the direction (shape) of the local signal perturbation. As the window captures the signal region, we have $\mathbb{E}_{P_{\mathrm{wm}}}[h(Y_t)\mathbf{1}(p_t \in I_{\mathrm{local}})]
\asymp \Delta_n \rho_\delta.$
Hence,
\[
\delta_{\text{shift}} \asymp \epsilon_n \Delta_n \rho_\delta
\asymp \epsilon_n \Delta_n \delta.
\]

\paragraph{Variance structure under localization (intuition).}

The variance expression is
$V_{\mathrm{total}}(\delta)
= \mathrm{Var}_{P_0}\!\bigl(h(Y)\mathbf{1}(p_t \in I_{\mathrm{local}})\bigr).$
This variance has two components: (i) randomness from whether an observation falls inside the localization window, and (ii) heterogeneity of the score within the window.
We write
\[
V_{\mathrm{total}}(\delta)
=\mathbb{E}_{P_0}\!\big[h^2(Y)\mathbf{1}(p_t \in I_{\mathrm{local}})\big]
-
\Big(\mathbb{E}_{P_0}\!\big[h(Y)\mathbf{1}(p_t \in I_{\mathrm{local}})\big]\Big)^2.
\]
Assuming the joint distribution admits a smooth density around $r^*$, we expand both terms locally. Let $r$ denote the pivot and write conditional expectations as smooth functions of $r$. Then
\[
\mathbb{E}[h^k(Y)\mathbf{1}(p_t \in I_{\mathrm{local}})]
=\int_{r^*-\delta}^{r^*+\delta}
\mathbb{E}[h^k(Y)\mid r]\; d(r)\,dr, \quad k=1,2.
\]
By a Taylor expansion of $\mathbb{E}[h^k(Y)\mid r]$ and $d(r)$ around $r^*$ and using symmetry of the interval, first-order terms cancel and we obtain
$\mathbb{E}[h^k(Y)\mathbf{1}(p_t \in I_{\mathrm{local}})]
= a_k \delta + b_k \delta^3 + o(\delta^3), \quad k=1,2,...$
for constants $a_k,b_k$ depending on derivatives at $r^*$.
Substituting into the variance expression yields
\[
V_{\mathrm{total}}(\delta)
= c_1 \delta + c_2 \delta^3 + o(\delta^3),\quad c_1>0,\; c_2>0,
\]
where $c_1$ arises from the leading-order mass of the window and $c_2$ captures second-order heterogeneity effects. Thus, while local heterogeneity induces a quadratic effect in the window width, it is dominated by the linear scaling arising from indicator randomness.

\paragraph{Tradeoff.}
Combining the signal and variance behavior, the non-centrality parameter satisfies
\[
\lambda^{\mathrm{SWL}}(\delta)\asymp
\frac{\epsilon_n \Delta_n \sqrt{n}\,\delta}{\sqrt{c_1 \delta + c_2 \delta^3}}.
\]
For very small $\delta$, the leading term in the denominator is $c_1 \delta$, and hence $\lambda^{\mathrm{SWL}}(\delta)\asymp
\epsilon_n \Delta_n \sqrt{n}\,\sqrt{\delta},$
which vanishes as $\delta \downarrow 0$ due to insufficient signal accumulation. For large $\delta$, the higher-order variance term $c_2 \delta^3$ becomes dominant, yielding
$\lambda^{\mathrm{SWL}}(\delta)
\asymp \epsilon_n \Delta_n \sqrt{n}\,\frac{\delta}{\delta^{3/2}}
= \epsilon_n \Delta_n \sqrt{n}\,\delta^{-1/2},$
which decreases as $\delta$ grows due to variance inflation.
Therefore, $\lambda^{\mathrm{SWL}}(\delta)$ increases for small $\delta$ and decreases for large $\delta$, implying the existence of a finite interior maximizer $\delta^*$.

\section{Deriving Detection Boundary for Our Test and Finding Connection of This Boundary with Choice of Score Function}


\textbf{Prerequisites : }
\label{lpm}
Let our observation sequence be $Y^n = (Y_1, \dots, Y_n)$. And we have,
\begin{align}
    H_0 &: Y_t \sim P_0, \quad \forall \;t=1,\dots,n \\
    H_1^{\text{mix}} &: Y_t \sim P_1 = (1 - \epsilon_n)P_0 + \epsilon_n P_{\text{wm}}, \quad \forall \; t=1,\dots,n
\end{align}
where
 $\epsilon_n \asymp n^{-p}$ is the sparsity level (for $p \in (0, 1/2]$).
We assume local perturbation such that that the watermarked density admits,
\begin{equation}
\label{purt}
    f_1(y) = f_0(y)\big(1 + \Delta_n \iota(y)\big) + o(\Delta_n),
\end{equation} 
where $\Delta_n \asymp n^{-q}$ with $0<q<1$, and the perturbation function satisfies 
$\int \iota(y) f_0(y)\,dy = 0$ and $\int \iota(y)^2 f_0(y)\,dy = \Theta(1)$. Where the first condition ensures that $f_1$ integrates to one and thus defines a valid density, while the second prevents degeneracy by requiring the local signal to have non-vanishing energy.

This formulation corresponds to a local contiguous alternative 
in the sense of Le Cam’s theory and is standard in nonparametric 
testing and LAN-type asymptotic regimes 
\citep{van2000asymptotic, tsybakov2009nonparametric, ingster2012nonparametric}.


\subsection*{Proof of the Theorem \ref{thm:detection_boundary}}
\odb*
\label{pt49}
\begin{proof}

We first show the first part. Asymptotically, for a signal with regularity
$\Delta_n \asymp n^{-q}$, the optimal region is a small window centered at $r^*$ with radius $\delta$,
\[
I_{\mathrm{local}}=(r^*-\delta,r^*+\delta).
\]
The effective localization scale is governed by the signal regularity. 
In particular, detection is driven by windows whose null probability mass is of the same order as the signal strength, i.e.
$P_0(p_t\in I_{\mathrm{local}})\asymp \delta \asymp \Delta_n \asymp n^{-q}$
\footnote{The signal contribution grows with the window width $\delta$ only until the window fully captures the localized signal region of size $\Delta_n$. Beyond this scale, the signal saturates while variance continues to increase. Balancing these two regimes yields the optimal choice $\delta \asymp \Delta_n \asymp n^{-q}$, i.e. $\delta$ is deterministic localization scale determined by n and q. 

Optimality is therefore understood in terms of rate adaptivity within the admissible detection class, rather than exact recovery of the unknown regularity parameter $q$.
}.
Conditioned on the observed token
sequence $\mathbf w$, the pivot $Y_t$ (and hence $h(Y_t)$) is independent
of the localization indicator. Consequently,
$h(Y_t) \perp \mathbf{1}(p_t \in I_{\mathrm{local}}),
\; h(Y_t)^2 \perp \mathbf{1}(p_t \in I_{\mathrm{local}}).$

For $H_0$ (Null): Under the local perturbation model, in \ref{purt}, we can get
\[ h(Y_t) = \log \frac{f_1(Y_t)}{f_0(Y_t)} 
= \log\!\big(1 + \Delta_n \iota(Y_t) + o(\Delta_n)\big),\quad \text{with } \int \iota(y) f_0(y)\,dy = 0.\]
Using the Taylor expansion $\log(1+x)=x-\frac{x^2}{2}+O(x^3)$,
\footnote{This $x$ is only used here to represent the general mathematical expansion of $\log(1+x)$ and not to represent any other variable corresponding to the proof.} we obtain $h(Y_t) = \Delta_n \iota(Y_t) - \frac{1}{2}\Delta_n^2 \iota(Y_t)^2 + O(\Delta_n^3),$ and hence $h(Y_t)^2 = \Delta_n^2 \iota(Y_t)^2 + o(\Delta_n^2).$ Taking expectation under $P_0$ and using $\int \iota(y)^2 f_0(y)\,dy = \Theta(1)$, we get
$\mathbb{E}_{P_0}[h(Y_t)^2] = \Theta(\Delta_n^2).$
Now we know $V_0 = \mathrm{Var}_{P_0}\big(h(Y_t)\mathbf{1}(p_t \in I_{\mathrm{local}})\big)$ and
since $h(Y_t)^2$ and $\mathbf{1}(p_t \in I_{\mathrm{local}})$ are independent under $H_0$, given the observed tokens, we have
\[
\mathbb{E}_{P_0}[h(Y_t)^2 \mathbf{1}(p_t \in I_{\mathrm{local}})]
= \mathbb{E}_{P_0}[h(Y_t)^2] \cdot P_0(p_t\in I_{\mathrm{local}})
\asymp \Delta_n^2 \cdot n^{-q}.
\]
Further, $\mathbb{E}_{P_0}[h(Y_t)] = O(\Delta_n^2)$, hence
$\theta_0 = \mathbb{E}_{P_0}[h(Y_t)\mathbf{1}(p_t \in I_{\mathrm{local}})]
= O(\Delta_n^2 \cdot n^{-q}),$
so $\theta_0^2$ is negligible compared to the second moment.
Therefore, we get $V_0 \asymp \Delta_n^2 \cdot n^{-q}.$

For $H_1^{\text{mix}}$ (Alternative): Consider the mixture alternative $P_1=(1-\epsilon_n)P_0+\epsilon_n P_{\text{wm}},$
where $\epsilon_n \asymp n^{-p}$. Then
\begin{align*}
\theta_1 = \mathbb{E}_{P_1}[h(Y_t) \mathbf{1}(p_t \in I_{\mathrm{local}})] = (1-\epsilon_n)\theta_0 + \epsilon_n \mathbb{E}_{P_{\text{wm}}}[h(Y_t) \mathbb{I}(p_t \in I_{\mathrm{local}})].
\end{align*}
Define the signal (drift) such that,
\begin{align}
    \text{Drift} &= \mathbb{E}_{P_1} [h(Y_t)\mathbf{1}(p_t \in I_{\mathrm{local}})] - \mathbb{E}_{P_0} [h(Y_t)\mathbf{1}(p_t \in I_{\mathrm{local}})] \notag\\
    &= (1-\epsilon_n)\theta_0 + \epsilon_n \mathbb{E}_{P_{\text{wm}}}[h(Y_t) \mathbf{1}(p_t \in I_{\mathrm{local}})] - \mathbb{E}_{P_0}[h(Y_t) \mathbf{1}(p_t \in I_{\mathrm{local}})] \notag\\
    &=  \epsilon_n \left( \mathbb{E}_{P_{\text{wm}}}[h(Y_t)\mathbf{1}(p_t \in I_{\mathrm{local}})] - \theta_0 \right)
\end{align}
Using the local perturbation model 
$h(Y_t)=\log(1+\Delta_n \iota(Y_t))=\Delta_n \iota(Y_t)+O(\Delta_n^2)$, 
and the fact that the window captures the signal region, we have
$\mathbb{E}_{P_{\mathrm{wm}}}[h(Y_t)\mathbf{1}(p_t \in I_{\mathrm{local}})]
\asymp \Delta_n \cdot P_{\mathrm{wm}}(p_t\in I_{\mathrm{local}}).$
Since the pivot distribution is only locally perturbed under the watermark, then $P_{\mathrm{wm}}(p_t\in I_{\mathrm{local}}) \asymp P_1(p_t\in I_{\mathrm{local}})\asymp P_0(p_t\in I_{\mathrm{local}})\asymp n^{-q}$, and it follows that
\[
\mathbb{E}_{P_{\text{wm}}}[h(Y_t)\mathbf{1}(p_t \in I_{\mathrm{local}})]
\asymp \Delta_n \cdot n^{-q}.
\]
Hence, $\theta_1 - \theta_0 \asymp \epsilon_n \Delta_n n^{-q}.$
Substituting the contamination $\epsilon_n \asymp n^{-p}$, for all observations,
\begin{equation}
\label{drifteq}
{\text{Total Drift }} \asymp n \cdot \epsilon_n \cdot \Delta_n \cdot n^{-q}= n^{1-p-2q}\; \text{and per-observation drift is = }\epsilon_n \cdot \Delta_n \cdot n^{-q}= n^{-(p+2q)}.
\end{equation}
And the statistic $T_n^{\mathrm{local}}$ under $H_1^{\text{mix}}$ is,
\[
T_n^{\mathrm{local}} = \frac{\sum_{t=1}^n h(Y_t) \mathbf{1}(p_t \in I_{\mathrm{local}}) - n\theta_0}{\sqrt{n V_0}} = \frac{\sum_{t=1}^n h(Y_t) \mathbf{1}(p_t \in I_{\mathrm{local}}) - n\theta_1}{\sqrt{n V_0}} + \frac{n(\theta_1 - \theta_0)}{\sqrt{n V_0}}.
\]
 The second term is the non-centrality parameter $\lambda^{\mathrm{SWL}}_n$ which scales as  
\[
  \text{SNR (Signal to Noise Ratio)} \asymp \frac{n^{1-p-2q}}{\sqrt{n. n^{-3q}}}= \frac{n^{1-p-2q}}{n^{\frac{1}{2} - \frac{3q}{2}}}= n^{\frac{1}{2} - p - \frac{q}{2}},
\]
since $\Delta_n \asymp n^{-q}$, $V_0 \asymp n^{-2q} \cdot n^{-q} = n^{-3q}.$

\paragraph{ Detection Condition.}
Now, for having the power approaching 1, we require the two distributions to be as distinguishable as it can, thus $\lambda^{\mathrm{SWL}}_n \to \infty$:
\[
\lambda^{\mathrm{SWL}}_n \to \infty \iff \frac{1}{2} - p - \frac{q}{2} > 0.
\]
While our power expression being $\Phi(\lambda^{\mathrm{SWL}}_n - z_{1-\alpha/2})$, gives asymptotic power 1 having large $\lambda^{\mathrm{SWL}}$.
Therefore, $1 - 2p - q > 0 \implies q + 2p < 1.$
Thus, we can say that our statistic consistently detects the watermark exactly when $q + 2p < 1$.

We now show the second part. Now if $q + 2p > 1$, then $\lambda^{\mathrm{SWL}}_n \to 0$. 
Under a two-sided test at level $\alpha$, the asymptotic power is given by
$\Phi(\lambda^{\mathrm{SWL}}_n - z_{1-\alpha/2}) + \Phi(-\lambda^{\mathrm{SWL}}_n - z_{1-\alpha/2})$.
If $\lambda^{\mathrm{SWL}}_n \to 0$, this converges to
\[
\Phi(- z_{1-\alpha/2}) + \Phi(- z_{1-\alpha/2}) = \alpha.
\]
Hence, the power approaches the nominal level, implying that the test becomes asymptotically powerless in this regime $q + 2p > 1$.
\end{proof}
Thus, we also theoretically get our detection boundary to be \(q+2p=1\), which indeed matches with that of Truncated Goodness of Fit (Tr-GoF) test's optimal detection boundary.

\section{Optimality of the Proposed Score Function for Maximizing Class-Dependent Efficiency}
\label{app:score_function_connect}

\begin{definition}[Class-Dependent Efficiency Rate]
\label{def:efficiency_rate}
For a score function $h$ and class $\mathcal{P}$, the class-dependent efficiency rate is defined as the exponential decay rate of Type~II error:
\begin{equation}
R_\mathcal{P}(h) := \lim_{n \to \infty} \frac{-\log P_1(\sum_{t=1}^n h(Y_t)\leq \gamma_{n,\alpha})}{n},
\end{equation}
where $\gamma_{n,\alpha}$ is the critical value controlling Type~I error at level $\alpha$. Equivalently for null and alternative distribution $P_0$ and $P_1$, we have 
\begin{equation}
R_\mathcal{P}(h) = -\inf_{\theta_e \ge 0} \sup_{P \in \mathcal{P}} \left\{ \theta_e \mathbb{E}_{P_0}[h(Y)] + \log \mathbb{E}_{P_1}[\exp(-\theta_e h(Y))] \right\}, \text{(see \citep{li2025statistical})}.
\end{equation}
\end{definition}
The efficiency $R_\mathcal{P}(h)$ measures how quickly Type~II error vanishes as $n \to \infty$. Higher efficiency implies faster detection at a given sample size and parameter configuration.

\subsection{Proof of Theorem \ref{prop:sum_suboptimal}}

\oss*

\begin{proof}

To analyze the Chernoff exponent, we introduce its variational objective as a function of the tilting parameter $\theta_e$.
Define for $\theta_e \ge 0$,
$\phi_h(\theta_e, P):=-\theta_e\,\mathbb{E}_{P_0}[h(Y)]-\log\mathbb{E}_{P}\!\big[e^{-\theta_e h(Y)}\big],$ for all $P \in \mathcal P$,
so that the Chernoff exponent is
$C_h(P\|P_0)=\sup_{\theta_e\ge 0}\phi_h(\theta_e, P).$
We first record the basic identities for $h^*(y)=\log\frac{dP_1}{dP_0}(y)$:
\[
\mathbb{E}_{P_1}\!\big[e^{-\theta_e h^*(Y)}\big]
=\int\left(\frac{dP_1}{dP_0}(y)\right)^{-\theta_e}\,dP_1(y)
=\int\left(\frac{dP_0}{dP_1}(y)\right)^{\theta_e}\,dP_1(y),
\]
and in particular at $\theta_e=1$, $\mathbb{E}_{P_1}\!\big[e^{- h^*(Y)}\big]
=\int \frac{dP_0(y)}{dP_1(y)}\,dP_1(y)
=\int dP_0(y)=1,$ so $\log\mathbb{E}_{P_1}[e^{-h^*(Y)}]=0$.
Next, we use the Donsker-Varadhan (Gibbs) variational representation of the KL divergence:
for any measurable function $f_a$ with $\mathbb{E}_{P_0}[e^{f_a}]<\infty$,
\begin{equation}
\label{eq:dv}
\mathbb{E}_{P_1}[f_a(Y)]-\log\mathbb{E}_{P_0}\!\big[e^{f_a(Y)}\big]\le D_{\mathrm{KL}}(P_1\|P_0),
\end{equation}
and equality is attained (uniquely up to an additive constant) at
$f_a(y)=\log\frac{dP_1}{dP_0}(y)$ (equivalently, $f_a=h^*$) \citep{DonskerVaradhan1983, belghazi2021minemutualinformationneural}.

\medskip
\paragraph{Measure alignment and application of Donsker-Varadhan (DV).}
Let $L(y):=\frac{dP_1}{dP_0}(y)$ denote the likelihood ratio. Then, we have
\[
\mathbb{E}_{P_1}\!\big[e^{-\theta_e h(Y)}\big]
=\mathbb{E}_{P_0}\!\big[L(Y)e^{-\theta_e h(Y)}\big]
=\mathbb{E}_{P_0}\!\big[\exp(\log L(Y)-\theta_e h(Y))\big].
\]
Hence, the Chernoff functional can be written as
\[
\phi_h(\theta_e,P)=-\theta_e\,\mathbb{E}_{P_0}[h(Y)]
-\log \mathbb{E}_{P_0}\!\big[\exp(\log L(Y)-\theta_e h(Y))\big].
\]
Define $f_a(Y):=\log L(Y)-\theta_e h(Y).$
Then $\phi_h(\theta_e,P)=-\theta_e\,\mathbb{E}_{P_0}[h(Y)]
-\log \mathbb{E}_{P_0}\!\big[e^{f_a(Y)}\big].$
Since
$\mathbb{E}_{P_1}[f_a(Y)]=\mathbb{E}_{P_1}[\log L(Y)]
-\theta_e \mathbb{E}_{P_1}[h(Y)]=D_{\mathrm{KL}}(P\|P_0)
-\theta_e \mathbb{E}_{P}[h(Y)],$
the Donsker-Varadhan inequality implies
\[
\mathbb{E}_{P_1}[f_a(Y)]-\log \mathbb{E}_{P_0}\!\big[e^{f_a(Y)}\big]
\le D_{\mathrm{KL}}(P\|P_0).
\]
Rearranging yields
\begin{equation}
\label{d1}
\phi_h(\theta_e, P) \le D_{\mathrm{KL}}(P\|P_0)+\theta_e\!\left(
\mathbb{E}_{P}[h(Y)]- \mathbb{E}_{P_0}[h(Y)]
\right).
\end{equation}
Equation \eqref{d1} shows that the Chernoff objective can be
embedded into the Donsker-Varadhan variational framework.
By \eqref{eq:dv}, the variational objective
$\mathbb{E}_{P_1}[f_a(Y)]
-\log \mathbb{E}_{P_0}\!\big[e^{f_a(Y)}\big]$
is maximized uniquely (up to additive constants) by
$f_a(y)=\log\frac{dP_1}{dP_0}(y)$, attaining value
$D_{\mathrm{KL}}(P_1\|P_0)$. Therefore, the largest achievable Chernoff exponent is attained by the log-likelihood ratio score i.e. $h^*(y)=\log\frac{dP_1}{dP_0}(y)$, up to an additive constant.
Consequently,
\begin{equation}
\label{eq:optimality}
C_h(P_1\|P_0)\le C_{h^*}(P_1\|P_0)=D_{\mathrm{KL}}(P_1\|P_0).
\end{equation}
 For any $h$, not aligned with $\log \frac{dP_1}{dP_0}$, the inequality is strict. Now define the efficiency loss
\begin{equation}
\Delta R(h) :=R_{\mathcal P}(h^*)-R_{\mathcal P}(h).
\end{equation}
Assume that for any suboptimal score function $h$, there exists some constant $u>0$ such that for all $P \in \mathcal P$, $\sup_{\theta_e \ge 0} \phi_h(\theta_e, P)
\le
\sup_{\theta_e \ge 0} \phi_{h^*}(\theta_e, P) - u.$
Taking infimum over $P \in \mathcal P$ gives
\begin{align}
\label{sup1}
\inf_{P \in \mathcal P} \sup_{\theta_e \ge 0} \phi_h(\theta_e, P)
\le \inf_{P \in \mathcal P} \sup_{\theta_e \ge 0} \phi_{h^*}(\theta_e, P) - u.
\end{align}
Now, since $\sup_{\theta_e \ge 0} \phi_{h^*}(\theta_e, P)
= D_{\mathrm{KL}}(P\|P_0),$
we obtain
\[
\inf_{P \in \mathcal P} \sup_{\theta_e \ge 0} \phi_{h^*}(\theta_e, P)
=\inf_{P \in \mathcal P} D_{\mathrm{KL}}(P\|P_0).
\]
We interpret $\phi_h(\theta_e, P)$ as a two-player game with $\theta_e$ and $P$ as adversarial variables. On the other hand, the minimax inequality holds,
\[
\sup_{\theta_e \ge 0} \inf_{P \in \mathcal P} \phi_h(\theta_e, P)
\le \inf_{P \in \mathcal P} \sup_{\theta_e \ge 0} \phi_h(\theta_e, P).
\]
Therefore,
\begin{align}
   R_{\mathcal P}(h)= \sup_{\theta_e \ge 0} \inf_{P \in \mathcal P} \phi_h(\theta_e, P) \le \inf_{P \in \mathcal P} \sup_{\theta_e \ge 0} \phi_h(\theta_e, P). 
\end{align}
Moreover, since
\[
R_{\mathcal P}(h^*)
= \sup_{\theta_e \ge 0} \inf_{P \in \mathcal P} \phi_{h^*}(\theta_e, P)\le \inf_{P \in \mathcal P} \sup_{\theta_e \ge 0} \phi_{h^*}(\theta_e, P),
\]
we obtain $R_{\mathcal P}(h)\le R_{\mathcal P}(h^*) - u_1,$ using \ref{sup1}.
Thus for $u>0$,
\[
R_{\mathcal P}(h) < R_{\mathcal P}(h^*).
\]
\medskip
The strict inequality follows from the existence of a nonzero efficiency gap for suboptimal score functions. Thus, we call $h^*$ the optimal score maximizing Class-Dependent Efficiency (CDE).

\end{proof}

\section{Comparative Analysis of SWL and Tr-GoF Under \\High-Temperature Regimes}
\label{temp_better}

As per \cite{li2025statistical}, the pivotal statistic \(Y_t= Y(w_t,\zeta_t)\) is such constructed that under \(H_0\) (Human written), \(Y_t\) follows a known reference distribution \(P_0\), but under \(H_1^{\text{mix}}\) (watermarked with possible edits), \(Y_t \sim P_1\) actually depends on Next Token Prediction distributions (NTP's). Now If the LLM corresponds with temperature($\tau$) or the tokens undergo some entropy for being next token (see \cite{li2025exploring}), the NTP can be modeled using temperature dependence as (by softmax transformation)
\[
\pi_t^{(\tau)}(w) = \frac{\exp(l_t(w)/\tau)}{Z_t(\tau)}, \quad Z_t(\tau) = \sum_{w'} \exp(l_t(w')/\tau),
\]
where \(\pi_0^{(\tau)}\) and \(\pi_1^{(\tau)}\) denote the temperature-dependent next-token softmax distributions under the null and alternative token-generation mechanisms and \(l_t(w)\) be logits at position t. Thus the signal part of pivot \(Y_t\) depends on \(\pi_t^{(\tau)}(w)\) and hence on \(\tau\). It is constructed to be independent of marginal distribution of \(w_t\) under \(H_0\). 
By construction of the pivot under \(H_0\), \(Y_t\) follows the fixed reference law \(P_0\) independent of any LLM temperature parameter.

\subsection{Proof for Lemma \ref{lem:kl_decay}}

\kld*

\begin{proof}
Let \(M_1:=|\mathcal W|\). Since $|\mathcal W|<\infty$ and the logits are bounded,
we may expand uniformly in $\tau^{-1}$.
For each $j\in\{0,1\}$,
\[
\exp(l_j(w)/\tau)=1+\frac{l_j(w)}{\tau}+\frac{l_j(w)^2}{2\tau^2}
+O(\tau^{-3}).
\]
Summing over $w$ gives
\[
Z_j(\tau)=M_1+\frac{1}{\tau}\sum_{v}l_j(v)+\frac{1}{2\tau^2}\sum_{v}l_j(v)^2+O(\tau^{-3}).
\]
Let $\bar l_j = \frac{1}{M_1}\sum_{v}l_j(v),$ then
\[Z_j(\tau)=M_1\left(1+\frac{\bar l_j}{\tau}+\frac{1}{2\tau^2}\overline{l_j^2}
\right)+O(\tau^{-3}),
\]
where $\overline{l_j^2}=M_1^{-1}\sum_v l_j(v)^2$.
Using the expansion $(1+x)^{-1}=1-x+x^2+O(x^3)$,
\footnote{This $x$ is only used here to represent the general mathematical expansion of $(1+x)^{-1}$ and not to represent any other variable corresponding to the proof. }
we obtain
\[\frac{1}{Z_j(\tau)}
=\frac{1}{M_1}\left(1-\frac{\bar l_j}{\tau}
+\frac{\bar l_j^2-\frac12\overline{l_j^2}}{\tau^2}\right)
+O(\tau^{-3}).
\]
Multiplying numerator and denominator expansions yields
\[
\pi_j^{(\tau)}(w)=\frac{1}{M_1}+\frac{1}{\tau M_1}\big(l_j(w)-\bar l_j\big)+O(\tau^{-2}).
\]
Hence
\[
\pi_1^{(\tau)}(w)-\pi_0^{(\tau)}(w)=\frac{1}{M_1\tau}\Big(\Delta l(w)-\overline{\Delta l}\Big)+O(\tau^{-2}).
\]
Since $\pi_j^{(\tau)}(w)=M_1^{-1}+O(\tau^{-1})$,
we may use the quadratic expansion of KL divergence
around the uniform distribution:
\[
D_{\mathrm{KL}}(\pi_0^{(\tau)}\|\pi_1^{(\tau)})
=\frac{1}{2}\sum_{w}\frac{(\pi_1^{(\tau)}(w)-\pi_0^{(\tau)}(w))^2}
{\pi_0^{(\tau)}(w)}+O(\|\pi_1^{(\tau)}-\pi_0^{(\tau)}\|^3).
\]
Since $\pi_0^{(\tau)}(w)=M_1^{-1}+O(\tau^{-1})$,
we obtain
\[
D_{\mathrm{KL}}(\pi_0^{(\tau)}\|\pi_1^{(\tau)})=\frac{M_1}{2}\sum_{w}(\pi_1^{(\tau)}(w)-\pi_0^{(\tau)}(w))^2+O(\tau^{-3}).
\]
Substituting the difference expansion,
\[
D_{\mathrm{KL}}(\pi_0^{(\tau)}\|\pi_1^{(\tau)})=\frac{M_1}{2}\sum_{w}\left(\frac{\Delta l(w)-\overline{\Delta l}}{M_1\tau}\right)^2+O(\tau^{-3}),
\]
which simplifies to
\[
D_{\mathrm{KL}}=\frac{1}{2 M_1 \tau^2}\sum_{w}\Big(\Delta l(w)-\overline{\Delta l}\Big)^2 +O(\tau^{-3})=\frac{C_{\mathrm{KL}}}{\tau^{2}}+O(\tau^{-3}).
\]
where
\(C_{\mathrm{KL}}=\frac{1}{2M_1}\sum_{w\in\mathcal W}
\Big(\Delta l(w)-\overline{\Delta l}
\Big)^2.\)
This proves the expansion and establishes that
$D_{\mathrm{KL}}(\tau)\to 0$ as $\tau\to\infty$.
Finally, since the leading coefficient $C_{\mathrm{KL}}\ge 0$
and is strictly positive whenever $\Delta l$ is not constant,
we have for sufficiently large $\tau$,
\[
\frac{d}{d\tau}D_{\mathrm{KL}}(\tau)=-\frac{2C_{\mathrm{KL}}}{\tau^3}+O(\tau^{-4})<0,
\]
which establishes eventual strict monotonicity.
\end{proof}

\subsection{Proof for Theorem \ref{thm:swl_high_temp}}

\swls*

\begin{proof}
We analyze the two procedures separately.

\paragraph{(i) Behavior of Tr-GoF : }

Here $\pi_0^{(\tau)}$ and $\pi_1^{(\tau)}$ denote the temperature-dependent next-token softmax distributions under the null and alternative token-generation mechanisms. By Lemma~\ref{lem:kl_decay},
\[
D_{\mathrm{KL}}\!\left(\pi_0^{(\tau)}\|\pi_1^{(\tau)}\right)
=\frac{C_{\mathrm{KL}}}{\tau^2}+O(\tau^{-3}).
\]
To relate the logit difference to the local signal strength $\Delta_n$, we assume that under the watermark model, the temperature dependent softmax distributions admit a multiplicative perturbation
\[
\pi_1^{(\tau)}(w) = \pi^{(\tau)}_0(w)\big(1 + \Delta_n \iota_1(w)\big) + o(\Delta_n),
\quad \sum_w \pi^{(\tau)}_0(w)\iota_1(w)=0, 
\]
where $\iota_1(w)$ denotes the mean-zero function describing the direction (shape) of the local signal perturbation.
Taking logarithms, $\Delta l(w) := l_1(w) - l_0(w)= \log \pi^{(\tau)}_1(w) - \log \pi^{(\tau)}_0(w)= \log(1 + \Delta_n \iota_1(w)).$
Now using the expansion $\log(1+x)=x-\frac{x^2}{2}+O(x^3),$
we obtain $ \Delta l(w) = \Delta_n \iota_1(w) - \frac{1}{2}\Delta_n^2 \iota_1(w)^2 +O(\Delta_n^3).$ Therefore, $\Delta l(w) = \Delta_n \iota_1(w) + O(\Delta_n^2).$
Substituting into the KL expansion from Lemma~\ref{lem:kl_decay}, we obtain
\[
D_{\mathrm{KL}}(\pi_0^{(\tau)}\|\pi_1^{(\tau)})
= \Theta\!\left(\frac{\Delta_n^2}{\tau^2}\right).
\]
Under the sparse mixture model, where $\epsilon_n \asymp n^{-p}$,
only an $\epsilon_n$ fraction of tokens contribute signal, yielding the non-centrality parameter
\[
\lambda_n^{\mathrm{Tr}}(\tau)
\asymp n \epsilon_n D_{\mathrm{KL}} \asymp n.n^{-p}.\dfrac{n^{-2q}}{\tau^2} = \frac{n^{1-p-2q}}{\tau^2}.
\]
Therefore at detection boundary $q+2p=1$, this reduces to $\lambda_n^{\mathrm{Tr}}(\tau) \asymp \frac{n^{-1+3p}}{\tau^2},$ which may vanish or decay with temperature.

\paragraph{(ii) Behavior of SWL (temperature-refined) :}

In the temperature dependent setting, let's denote the watermarked distribution as $P_{\mathrm{wm}}^{(\tau)}$ and the mixture alternative distribution as $P_1^{(\tau)}$. And we define the pure signal
\[
\Delta_{\mathrm{wm}}(\tau)
:= \mathbb{E}_{P_{\mathrm{wm}}^{(\tau)}}[h(Y_t)\mathbf{1}\{p_t\in I_{\mathrm{local}}\}]
- \mathbb{E}_{P_0}[h(Y_t)\mathbf{1}\{p_t\in I_{\mathrm{local}}\}],
\]
and the mixture drift
\[
\Delta(\tau)
:= \mathbb{E}_{P_1^{(\tau)}}[h(Y_t)\mathbf{1}\{p_t\in I_{\mathrm{local}}\}]
- \mathbb{E}_{P_0}[h(Y_t)\mathbf{1}\{p_t\in I_{\mathrm{local}}\}]
= \epsilon_n \Delta_{\mathrm{wm}}(\tau).
\]
where mixture distribution is $P_1^{(\tau)} = (1-\epsilon_n)P_0 + \epsilon_n P_{\mathrm{wm}}^{(\tau)}$ and $\epsilon_n \asymp n^{-p}$. We assume that $P_0$ and $P_{\mathrm{wm}}^{(\tau)}$ are absolutely continuous with respect to a common dominating measure, with corresponding densities $f_0$ and $f_{\mathrm{wm}}^{(\tau)}$. We analyze an asymptotic regime in which temperature dependent watermark distribution $P_{\mathrm{wm}}^{(\tau)}$ is locally contiguous to $P_0$,
and can therefore be approximated via the perturbation model
\[
f_{\mathrm{wm}}^{(\tau)}(y)
= f_0(y)\big(1 + \Delta_n \iota_\tau(y)\big) + o(\Delta_n),\; \text{with}\; \int \iota_\tau(y) f_0(y)\,dy = 0,
\]
where $\iota_\tau(y)$ denotes the mean-zero function describing the direction (shape) of the local signal perturbation and $\Delta_n \asymp n^{-q}$ governs the signal strength. Writing the pure signal in integral form, $\Delta_{\mathrm{wm}}(\tau)
= \int_{I_{\mathrm{local}}} h(y)\big(f_{\mathrm{wm}}^{(\tau)}(y) - f_0(y)\big)\,dy.$ Substituting the perturbation expansion, we get
$\Delta_{\mathrm{wm}}(\tau)
= \int_{I_{\mathrm{local}}} h(y)\left[\Delta_n f_0(y)\iota_\tau(y) + o(\Delta_n)\right] dy.$
And separating the leading term, we obtain
\begin{align}
    \Delta_{\mathrm{wm}}(\tau)
= \Delta_n \int_{I_{\mathrm{local}}} h(y) f_0(y)\iota_\tau(y)\,dy + o(\Delta_n).
\end{align}
Define the normalized score $\widetilde{h}(y)
:= \frac{h(y) - \mathbb{E}_{P_0}[h(Y_t)]}{\sqrt{\mathrm{Var}_{P_0}(h(Y_t))}}.$ Substituting the decomposition with normalized score function,
$h(y) = \sqrt{\mathrm{Var}_{P_0}(h(Y_t))}\,\widetilde{h}(y) + \mathbb{E}_{P_0}[h(Y_t)]$, we obtain
\begin{align*}
\int_{I_{\mathrm{local}}} h(y) f_0(y)\iota_\tau(y)\,dy
= \sqrt{\mathrm{Var}_{P_0}(h(Y_t))}
\int_{I_{\mathrm{local}}} \widetilde{h}(y) f_0(y)\iota_\tau(y)\,dy + \mathbb{E}_{P_0}[h(Y_t)]
\int_{I_{\mathrm{local}}} f_0(y)\iota_\tau(y)\,dy.
\end{align*}
Since $\int \iota_\tau(y) f_0(y)\,dy = 0$, the second term vanishes. Then.
\[\Delta_{\mathrm{wm}}(\tau)= \Delta_n \sqrt{\mathrm{Var}_{P_0}(h(Y_t))}
\int_{I_{\mathrm{local}}} \widetilde{h}(y)\, f_0(y)\, \iota_\tau(y)\,dy + o(\Delta_n).\] 
Now take $C_0(\tau)
:= \int_{I_{\mathrm{local}}} \widetilde{h}(y)\, f_0(y)\, \iota_\tau(y)\,dy.$ Thus,
\begin{align}
    \Delta_{\mathrm{wm}}(\tau)
= \Delta_n \sqrt{\mathrm{Var}_{P_0}(h(Y_t))}\, C_0(\tau) + o(\Delta_n), \;\;\text{and hence} \; \Delta(\tau) = \epsilon_n \Delta_{\mathrm{wm}}(\tau).
\end{align}
Here the neighborhood is chosen to localize a signal-bearing region, so the assumed local perturbation retains non-vanishing energy inside $I_{\mathrm{local}}$ i.e. for the selected window, even if the global distribution flattens with temperature.

To justify the stability of $C_0(\tau)$, we impose the localized non-degeneracy condition on the signal which specifically our local perturbation model satisfies such that
$\int_{I_{\mathrm{local}}} \iota_\tau(y)^2 f_0(y)\,dy = \Theta(1).$ This ensures that the signal retains non-vanishing energy within the local window and is not diluted outside this region. Consequently, SWL focuses on the informative local signal rather than the entire distribution, for which temperature scaling enters only through the induced measure on $I_{\mathrm{local}}$, not as a uniform multiplicative damping of the signal field.
\medskip

In addition, we assume a mild regularity condition excluding adversarial oscillations, namely that the localized signal maintains a coherent directional structure within $I_{\mathrm{local}}$. This rules out oscillatory cancellation effects and ensures that the signal remains aligned with the score function.
Under these conditions, the inner product $C_0(\tau)
=\int_{I_{\mathrm{local}}}
\widetilde{h}(y)\, f_0(y)\, \iota_\tau(y)\, dy$ remains bounded away from zero, implying $C_0(\tau)=\Theta(1)$.

\medskip

Therefore as $I_{\mathrm{local}}$ is centered around the signal peak, the alignment between $\widetilde{h}$ and $\iota_\tau$ remains stable, implying $C_0(\tau) = \Theta(1).$ Therefore the non-centrality parameter (signal-to-noise ratio) is given by
\[\lambda^{\mathrm{SWL}}_n(\tau)
= \frac{n \bigl(\mathbb{E}_{P_1^{(\tau)}}[h(Y_t)\mathbf{1}\{p_t\in I_{\mathrm{local}}\}]
- \mathbb{E}_{P_0}[h(Y_t)\mathbf{1}\{p_t\in I_{\mathrm{local}}\}]\bigr)}{\sqrt{n V_0}}
= \dfrac{n \Delta(\tau)}{\sqrt{n V_0}}.\]
Substituting $\Delta(\tau) = \epsilon_n \Delta_{\mathrm{wm}}(\tau)$, we get 
$\lambda^{\mathrm{SWL}}_n(\tau)
= \frac{n \epsilon_n \Delta_{\mathrm{wm}}(\tau)}{\sqrt{n V_0}}.$
Now using the expansion of $\Delta_{\mathrm{wm}}(\tau)$,
\[
\lambda^{\mathrm{SWL}}_n(\tau)
= \frac{n \epsilon_n \left[\Delta_n \sqrt{\mathrm{Var}_{P_0}(h(Y_t))} C_0(\tau) + o(\Delta_n)\right]}{\sqrt{n V_0}},
\]
retaining the leading term,
\[
\lambda^{\mathrm{SWL}}_n(\tau)
= \frac{n \epsilon_n \Delta_n \sqrt{\mathrm{Var}_{P_0}(h(Y_t))}}{\sqrt{n V_0}}\, C_0(\tau)
+ o\!\left(\frac{n \epsilon_n \Delta_n}{\sqrt{n V_0}}\right).
\]
Since conditioning on the observed tokens, $Y_t = Y(w_t,\zeta_t)$ depends only on the independent pseudo-random key $\zeta_t$, while $p_t$ depends only on the token $w_t$, which follows that $Y_t$ are i.i.d. given the tokens.
Conditioned on the observed token
sequence $\mathbf w$, the pivot $Y_t$ (and hence $h(Y_t)$) is independent
of the localization indicator. Consequently,
$h(Y_t) \perp \mathbf{1}(p_t \in I_{\mathrm{local}}),
\;\;
h(Y_t)^2 \perp \mathbf{1}(p_t \in I_{\mathrm{local}}).$
Under $H_0$, since $P_0(p_t \in I_{\mathrm{local}}) \asymp n^{-q}$ and assuming
$\mathrm{Var}_{P_0}(h(Y_t)) < \infty$, we have
\[
V_0 = \mathrm{Var}_{P_0}\big(h(Y_t)\mathbf{1}\{p_t\in I_{\mathrm{local}}\}\big)
\asymp \mathrm{Var}_{P_0}(h(Y_t)) \cdot P_0(p_t\in I_{\mathrm{local}})
\asymp \mathrm{Var}_{P_0}(h(Y_t)) \cdot n^{-q}.
\]
Thus, $\sqrt{n V_0}
\!=\! \sqrt{n \cdot \mathrm{Var}_{P_0}(h(Y_t)) \cdot n^{-q}} \!
= \! \sqrt{\mathrm{Var}_{P_0}(h(Y_t))} \cdot n^{\frac{1-q}{2}}.$
Substituting into $\lambda^{\mathrm{SWL}}_n(\tau)$, we get the factor
$\sqrt{\mathrm{Var}_{P_0}(h(Y_t))}$ which cancels between numerator and denominator, yielding
\[
\lambda^{\mathrm{SWL}}_n(\tau)
= \frac{n \epsilon_n \Delta_n}{n^{(1-q)/2}}\, C_0(\tau)
+ o\!\left(\frac{n \epsilon_n \Delta_n}{\sqrt{n V_0}}\right).
\]
Using $\epsilon_n \asymp n^{-p}$ and $\Delta_n \asymp n^{-q}$,
$n \epsilon_n \Delta_n \asymp n \cdot n^{-p} \cdot n^{-q} = n^{1-p-q}.$ The remainder term is negligible and hence does not affect the asymptotic scaling of $\lambda_n^{\mathrm{SWL}}(\tau)$.
Therefore,
\[
\lambda^{\mathrm{SWL}}_n(\tau)
\asymp \frac{n^{1-p-q}}{n^{(1-q)/2}}\, C_0(\tau)
= n^{\frac{1}{2} - p - \frac{q}{2}}\, C_0(\tau).
\]
At the detection boundary $q + 2p = 1$, this reduces to $\lambda^{\mathrm{SWL}}_n(\tau) \asymp C_0(\tau)= \Theta(1),$ which remains non-vanishing over the temperature ranges.

\paragraph{Comparison at the detection boundary.}

At $q + 2p = 1$, we see:
\[
\lambda_n^{\mathrm{SWL}}(\tau) = \Theta(1)\;\text{and}\;
\lambda_n^{\mathrm{Tr}}(\tau) \asymp \frac{n^{-1+3p}}{\tau^2}.
\]
These yield :
\begin{itemize}
\item If $p < \frac{1}{3}$, then $\lambda_n^{\mathrm{Tr}} \to 0$, for large $n$ and $\tau$, while $\lambda_n^{\mathrm{SWL}} = \Theta(1)$, thus SWL retains non-trivial power.

\item If $p = \frac{1}{3}$, then $\lambda_n^{\mathrm{Tr}} \asymp \tau^{-2}$, which decays with temperature, while SWL remains stable.

\end{itemize}

\paragraph{Conclusion.}
The above analysis shows that the SWL statistic achieves a non-centrality parameter $\lambda^{\mathrm{SWL}}_n(\tau)
\asymp n^{\frac{1}{2}-p-\frac{q}{2}}\,C_0(\tau),$
with $C_0(\tau)=\Theta(1)$ uniformly over the high temperature range. In particular, at the detection boundary $q+2p=1$, the signal-to-noise ratio does not vanish asymptotically, implying that the test retains non-trivial asymptotic power.

A key feature of SWL is that it operates on localized and normalized deviations, for which the leading-order temperature effects are substantially attenuated. As a result, the detection capability is governed purely by the intrinsic sparsity and signal-strength parameters $(p,q)$, and is not degraded by temperature scaling as sharply as the other global methods. This establishes that SWL provides a \emph{stable and temperature-robust detection mechanism} 
maintaining reliable performance even when the underlying generative distributions become increasingly diffuse.
\end{proof}



\section{Additional Experimental Results}
\label{exp_res}

Here we discuss empirical results. We evaluate SWL on real text generated from multiple modern language models, including OPT-1.3B, LLaMA-2-7B, and Mistral-7B, and test on several datasets including C4, XSum, and SQuAD. They will help demonstrate that SWL is not limited to any particular content type but works well across general web texts, summarization, and QA-type generation. The goal is to study watermark detectability, edit robustness, and cross-model generalization under realistic generation and post-editing conditions.

\paragraph{Experimental setup.}

For each model-dataset pair, we generate long documents of length 500 tokens using repeated server-side generation runs with high iteration counts to obtain a large collection of clean and watermarked samples, enabling reliable estimation of detector performance across temperature, edit strength, and cross-model transfer settings.. We consider both normal sampling and watermarked sampling, and then apply human edits or edit-like perturbations at multiple strengths to obtain the alternative samples. Unless otherwise stated, the null hypothesis \(H_0\) consists of clean non-watermarked texts generated from the same pipeline, while \(H_1\) contains watermarked or edited texts.
For SWL, the local score estimator \(\hat h(Y)\) is trained on a large labeled corpus of clean and watermarked examples, and the detector is evaluated at a fixed false positive rate on clean data. The exact estimator form is reported in the method section, while the experiments focus on its empirical robustness across models, datasets, and edit regimes.

To evaluate robustness, we vary temperature and dataset across settings. In particular, C4 is used for generic long-form generation, XSum for summarization-style outputs, and SQuAD for more constrained question-answering style generations. This gives a mix of open-ended and structured text regimes, allowing us to test whether SWL remains effective when the distribution of local evidence changes across domains. We also compare against TR-GoF and other baselines under the same operating point and calibration.

All detectors are evaluated using the same false positive rate calibration on clean data. The final reported statistics include detection power, Type~II error, and score-separation plots across conditions. This setup lets us compare methods not only on average performance, but also on how stable they remain under model scaling, dataset shift, and high-temperature sampling.

\paragraph{Abbreviations and score functions.}
SWL (Scan Window Likelihood), Tr-GoF (Truncated Goodness-of-Fit), LR (Likelihood  based approach), SIR, Comb, and AdaDetectGPT denote the competing methods; we use score functions including arcsine $h_{\mathrm{ars}}(y)=\log\!\big(1/(1-y)\big)$, logarithmic $h_{\mathrm{log}}(y)=\log y$, and variants $h_{\mathrm{dif},0.1}(y), h_{\mathrm{dif},0.001}(y)$, $h_{\mathrm{dif},0.01}(y)=\log(y+0.01)-\log 0.01$, $h_{\mathrm{neg}}(y)=-\log y$, $h_{\mathrm{gum}\,0.01}(y)=-\log(-\log(y+0.01))$, and $h_{\mathrm{ind}\,1/e}(y)=\mathbf{1}\{y\le 1/e\}$.

\subsection{Compute Resources}
\label{comp_res}
All experiments were run on a server with 2 NVIDIA L40 GPUs (48 GB each) and standard CPU resources. We used this setup for only generation of texts, empirical evaluations and inference computations. The software environment included Python-based implementations with a standard scientific computing stack.

\subsection{Licenses and Terms of Use of Assets}
\label{lis_term}
This work uses publicly available pretrained models and benchmark datasets for academic research and evaluation purposes. All assets are appropriately attributed to their original creators and used in accordance with the corresponding release terms.

\subsubsection{Pretrained Models}
\begin{itemize}
    \item \textbf{OPT-125M, OPT-1.3B} \cite{opt}: Developed by Meta AI and released under the \textbf{OPT-175B License Agreement} for non-commercial research. Available at: \url{https://arxiv.org/abs/2205.01068}.
    \item \textbf{LLaMA-2-7B} \cite{llama2}: Released by Meta under the \textbf{LLaMA 2 Community License Agreement}. Available at: \url{https://arxiv.org/abs/2307.09288}.
    \item \textbf{Mistral-7B} \cite{mistral}: Released by Mistral AI under the \textbf{Apache 2.0 License}. Available at: \url{https://arxiv.org/abs/2310.06825}.
\end{itemize}

\subsubsection{Datasets}
\begin{itemize}
    \item \textbf{C4} \cite{c4}: The Colossal Clean Crawled Corpus, a cleaned version of Common Crawl. It is released under the \textbf{Open Data Commons Attribution License (ODC-BY)}. The original paper is available at \url{https://www.jmlr.org/papers/v21/20-074.html} and the asset can be accessed via \url{https://github.com/google-research/text-to-text-transfer-transformer}.
    \item \textbf{XSum} \cite{xsum}: The Extreme Summarization dataset introduced in \textit{"Don't Give Me the Details, Just the Summary!"}. It is released under the \textbf{MIT License}. The original paper is available at \url{https://aclanthology.org/D18-1206/} and the asset is hosted at \url{https://github.com/EdinburghNLP/XSum}.
    \item \textbf{SQuAD} \cite{squad}: The Stanford Question Answering Dataset (v1.1/v2.0), released under the \textbf{Creative Commons Attribution-ShareAlike 4.0 International (CC BY-SA 4.0)} license. The original paper is available at \url{https://aclanthology.org/D16-1264/} and the asset is available at \url{https://rajpurkar.github.io/SQuAD-explorer/}.
\end{itemize}

\subsubsection{Compliance Statement}
All assets are used solely for academic research and evaluation. Proper attribution is provided in accordance with original publication requirements, and no asset is redistributed in violation of its original licensing or acceptable use policies.

\subsection{Related plot on OPT-125M+C4 data }
\begin{figure}[t]
\centering
\includegraphics[width=\linewidth]{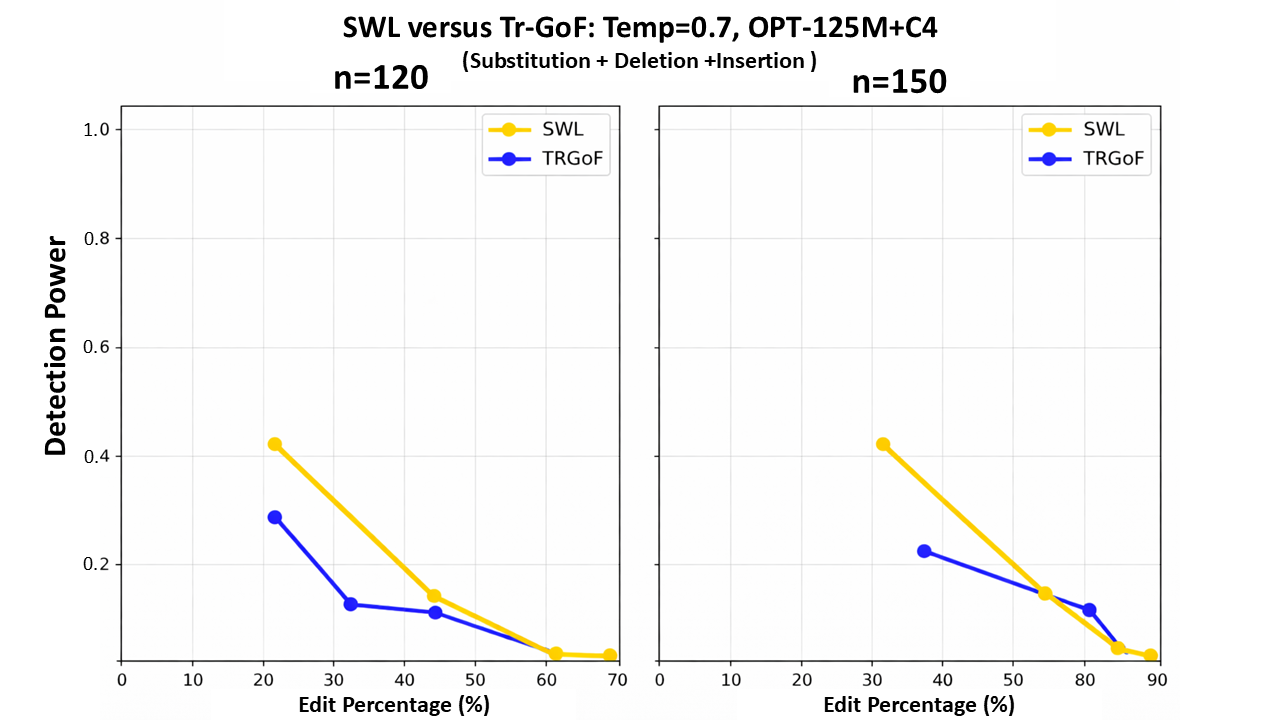}
\vspace{-0.3cm}
\caption{Comparing detection power of SWL with that of Tr-GoF at temperature$\tau=0.7$ for real data OPT-125M+C4 with (substitution+deletion+insertion) edits}
\label{fig:7sdi}
\end{figure}

Figure~\ref{fig:7sdi} shows SWL dominates Tr-GoF across all text lengths under realistic temperature\textbf{ ($\tau$= 0.7)} generation with combined edits (substitution+deletion+insertion). SWL maintains substantially higher power through moderate edit levels, demonstrating SWL's superior robustness to realistic editing operations. Though both curves experience sharp degradation at higher human edit levels.

\label{ex1} 
\section*{Experiments (Synthetic Environment)}
To empirically verify the strengths of SWL vis-à-vis Tr-GoF, we use controlled synthetic experiments to mimic realistic scenarios of watermark degradations. The experimental design attempts to isolate the strengths of the relevant algorithms, enabling empirical comparison, ensuring Type~I error control.
 Specifically, we generate token-level statistics according to
\[
Y_i \sim (1-\epsilon)\,\mathrm{Uniform}(0,1) + \epsilon\,\mathrm{Beta}(\kappa_1,\kappa_2),
\]
where \(\epsilon\) represents the fraction of watermark evidence that remains after editing and The \(\mathrm{Beta}(\kappa_1,\kappa_2)\) component induces a localized signal concentration which can be adjusted with choices of $\kappa_1,\kappa_2$ . This setup provides a controlled proxy for gradual signal degradation, allowing us to study detection power as a function of contamination level and document length.
\subsection*{Real-Data and Proxy Experiments}
In addition to synthetic evaluation, we run proxy experiments on real generations from OPT-1.3B, LLaMA-2-7B, and Mistral-7B over datasets including C4, XSum, and SQuAD. For each model-dataset pair, we generate long documents of length 500 tokens under both normal and watermarked sampling, and then evaluate detection under repeated server-side runs and multiple edit conditions. These experiments test cross-model transfer, dataset shift, and robustness under realistic generation temperatures and post-editing effects.

\subsection{Detection Power Under Different Contamination Levels and Text Lengths}

\label{sec:experiment_1}

We first measure the detection power of SWL and TR-GoF on controlled contamination levels and different document sizes. To do this, our experimental design mimics the degradation caused by the following mixture model, $Y_i \sim (1-\epsilon) \cdot \text{Uniform}(0,1) + \epsilon \cdot \text{Beta}(4,6)$, where $\epsilon$ represents the fraction of watermark signal surviving human edits.

Specifically, the model uses the Beta$(4,6)$ distribution by design to realistically model the pivot concentration pattern resulting from the Gumbel-max method \cite{li2025statistical} with the mode centered at $r^* \approx 0.4$ and a relatively moderate variance ($\sigma^2 \approx 0.02$) that realistically reflects the localized concentration pattern observed with LLM-generated watermarked text. Most importantly, the model parameters are not so high that the method would be trivially detectable or so low that the benefits would not be visible.
By, $\epsilon \in \{0.05, 0.20, 0.40\}$ representing increasingly severe edit corruption and text length $n \in \{50, 100, 150, 200, 250\}$ tokens, we see both methods uses empirical \(90^{th}\) percentile threshold, which was calibrated on \(H_0\) samples at \(\alpha = 0.10\) rather than theoretical closed forms for this small text lengths.
This empirical calibration of threshold is essential as it also ensures Type~I error control along with providing same page for power comparison. This nullifies conflation of threshold effects with algorithmic performances. 
\vspace{-0.1cm}

\begin{figure}[H]
\centering
\includegraphics[width=0.49\linewidth]{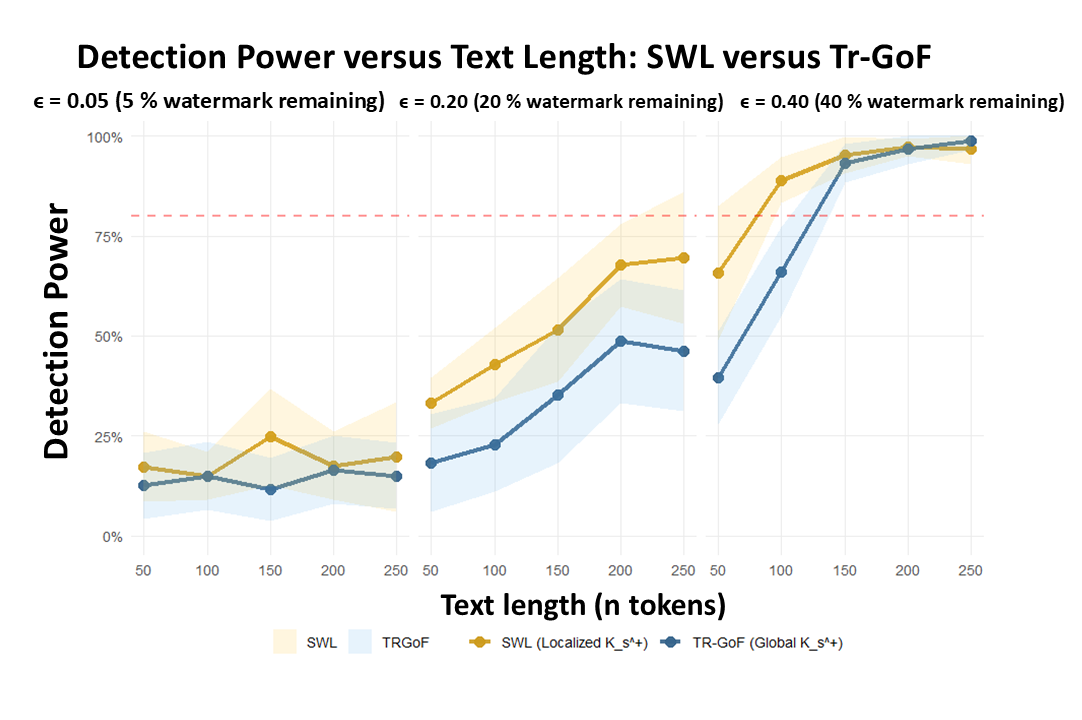}
\includegraphics[width=0.49\linewidth]{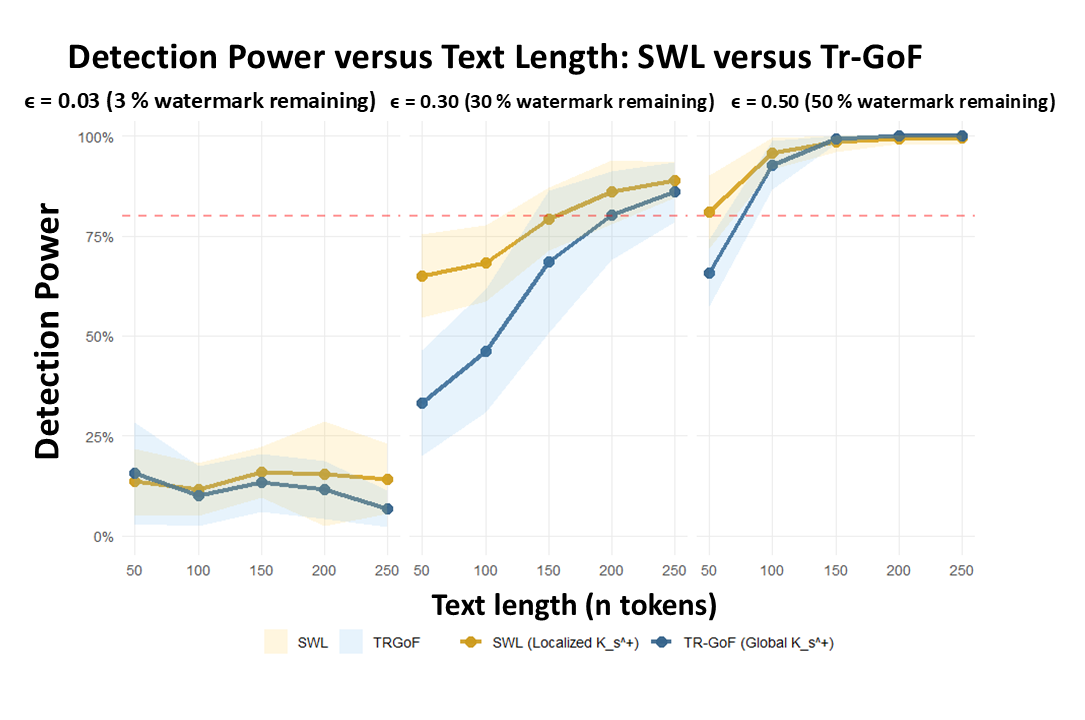}
\caption{Comparison of Power Curves at contamination rates: 
$\epsilon \in \{0.03, 0.05, 0.20, 0.30, 0.40, 0.50\}$.}
\label{fig:exp1_1}
\end{figure}
\vspace{-0.5cm}
We ran 50 Monte Carlo simulations for each condition, where there are 40 documents in total. We calculate the empirical power for each condition by proportion of correct decisions.

\begin{table}[H]
\centering
\caption{Detection power across text lengths ($n$) and watermark strengths ($\epsilon$). SWL outperforms Tr-GoF in most regimes, with the largest gains at moderate contamination levels.}
\label{tab:power_comparison}
\small
\begin{tabular}{lcccccc}
\toprule
 & \multicolumn{2}{c}{$\epsilon = 0.05$} 
 & \multicolumn{2}{c}{$\epsilon = 0.20$} 
 & \multicolumn{2}{c}{$\epsilon = 0.40$} \\
$n$ 
& SWL & Tr-GoF 
& SWL & Tr-GoF 
& SWL & Tr-GoF \\
\cmidrule(lr){2-3} \cmidrule(lr){4-5} \cmidrule(lr){6-7}
50  & \textbf{0.172} & 0.125 & \textbf{0.333} & 0.182 & \textbf{0.657} & 0.395 \\
100 & 0.150          & 0.150 & \textbf{0.427} & 0.228 & \textbf{0.890} & 0.660 \\
150 & \textbf{0.247} & 0.115 & \textbf{0.515} & 0.352 & \textbf{0.953} & 0.932 \\
200 & \textbf{0.175} & 0.165 & \textbf{0.677} & 0.487 & \textbf{0.973} & 0.968 \\
250 & \textbf{0.198} & 0.150 & \textbf{0.695} & 0.463 & 0.968          & \textbf{0.988} \\
\bottomrule
\end{tabular}
\end{table}

\vspace{-0.5cm}
\begin{table}[H]
\centering
\caption{Detection power across text lengths ($n$) and watermark strengths ($\epsilon$). SWL dominates in moderate regimes, while performance becomes comparable or slightly favors Tr-GoF at very high signal levels.}
\label{tab:power_comparison_ext}
\small
\begin{tabular}{lcccccc}
\toprule
 & \multicolumn{2}{c}{$\epsilon = 0.03$} 
 & \multicolumn{2}{c}{$\epsilon = 0.30$} 
 & \multicolumn{2}{c}{$\epsilon = 0.50$} \\
$n$ 
& SWL & Tr-GoF 
& SWL & Tr-GoF 
& SWL & Tr-GoF \\
\cmidrule(lr){2-3} \cmidrule(lr){4-5} \cmidrule(lr){6-7}
50  & 0.135          & \textbf{0.158} & \textbf{0.650} & 0.333 & \textbf{0.810} & 0.657 \\
100 & \textbf{0.115} & 0.100          & \textbf{0.682} & 0.463 & \textbf{0.958} & 0.927 \\
150 & \textbf{0.160} & 0.133          & \textbf{0.792} & 0.685 & 0.985          & \textbf{0.992} \\
200 & \textbf{0.155} & 0.115          & \textbf{0.860} & 0.802 & 0.992          & \textbf{1.000} \\
250 & \textbf{0.143} & 0.068          & \textbf{0.890} & 0.860 & 0.995          & \textbf{1.000} \\
\bottomrule
\end{tabular}
\end{table}
Thus across six levels corruption, \textbf{SWL} maintains a significant detection margin over Tr-GoF, particularly as edit rates are more than 7-10 \(\%\). 
While for n=50 at 50\(\%\) edits, SWL preserves 81\(\%\) detection power, demonstrating high noise-resistance, but Tr-GoF collapses to 65.7\(\%\).
This advantage is reflected in the power curves, where SWL achieves close to $+$0.15 power gain at 50\% edits, showing that localized windowing effectively isolates watermark peaks which would otherwise be masked by global CDF noise. Consequently, SWL is thus still a competitive detector over the edit levels.

\subsection{Temperature Robustness}
\label{sec:experiment_2}

Next, in search of our star claim that at higher temperature (\(\tau >0.5\)), SWL performs better than 
Tr-GoF and also at boundary \(q+2p=1\), SWL preserves power, while Tr-GoF faces decline, we conduct our second experiment.
With respect to the entropy profile on NTPs for LLMs used in production settings, an increased temperature reduces signal strength as it flattens probability distributions that a watermark attempts to concentrate onto. This may be relevant for adversaries who can manipulate temperature to evade detection.
We model temperature-dependent concentration by parametrically varying the Beta distribution, i.e. with parameters, 

$a_\tau = 1 + (a - 1) \cdot \exp(-1.5(\tau - 0.5))$, 

$b_\tau = 1 + (b - 1) \cdot \exp(-1.5(\tau - 0.5)),$

with base parameters $a=4, b=6$ which smoothly interpolates from concentrated Beta$(4,6)$ at $\tau=0.5$ toward diffuse Uniform$(0,1)$ at $\tau=1.5$, capturing the signal degradation pattern realistically, observed in real LLMs operating across temperatures. We set $\epsilon = 0.30$ (30\% watermark remaining after 70\% edits in sparse regime) and vary $\tau \in [0.5, 1.5]$ across text lengths $n \in \{80, 100, 120, 150, 180, 200\}$.

Figure~\ref{fig:exp2}, plotted earlier, reveals a robustness asymmetry near detection boundary \(q+2p=1\), as SWL maintains stable non-vanishing power (65–75\%) across the entire temperature range, while Tr-GoF degrades sharply from 70\% at $\tau=0.5$ to 20\% at $\tau=1.5$. SWL's localized window maintains focus on the watermark signal and most signal-rich position, even as it weakens, while Tr-GoF statistic progressively collapses.
This gives SWL better detection robustness under high entropy-sampling and realistic stochastic variability.
{\setlength{\intextsep}{0pt} 
\begin{table}[H]
\centering
\caption{Detection power across temperature settings ($\tau$) and text lengths ($n$) at $\epsilon=0.30$ and at detection boundary $q+2p=1$. SWL remains robust as temperature increases, consistently outperforming Tr-GoF across entropy regimes. Bold values indicate the superior method for each ($\tau, n$) pairs.}
\label{tab:temp_robust_compact}
\small
\begin{tabular}{llcccccccc}
\toprule
 & & \multicolumn{2}{c}{$n=80$} & \multicolumn{2}{c}{$n=120$} & \multicolumn{2}{c}{$n=150$} & \multicolumn{2}{c}{$n=200$} \\
$\tau$ & Entropy 
& SWL & Tr-GoF 
& SWL & Tr-GoF 
& SWL & Tr-GoF 
& SWL & Tr-GoF \\
\cmidrule(lr){1-2} \cmidrule(lr){3-4} \cmidrule(lr){5-6} \cmidrule(lr){7-8} \cmidrule(lr){9-10}
0.50 & Low     & 0.701 & \textbf{0.701} & \textbf{0.771} & 0.757 & \textbf{0.815} & 0.727 & \textbf{0.872} & 0.869 \\
0.70 & Med     & \textbf{0.665} & 0.522 & \textbf{0.744} & 0.545 & \textbf{0.799} & 0.526 & \textbf{0.860} & 0.656 \\
0.90 & Med     & \textbf{0.683} & 0.403 & \textbf{0.767} & 0.411 & \textbf{0.789} & 0.479 & \textbf{0.838} & 0.459 \\
1.10 & High    & \textbf{0.695} & 0.293 & \textbf{0.727} & 0.325 & \textbf{0.770} & 0.332 & \textbf{0.848} & 0.359 \\
1.30 & High    & \textbf{0.672} & 0.227 & \textbf{0.731} & 0.245 & \textbf{0.743} & 0.205 & \textbf{0.818} & 0.258 \\
1.50 & Extreme & \textbf{0.629} & 0.202 & \textbf{0.712} & 0.146 & \textbf{0.747} & 0.188 & \textbf{0.793} & 0.211 \\
\bottomrule
\end{tabular}
\end{table}


\begin{figure}[H]
\centering
\includegraphics[width=\linewidth]{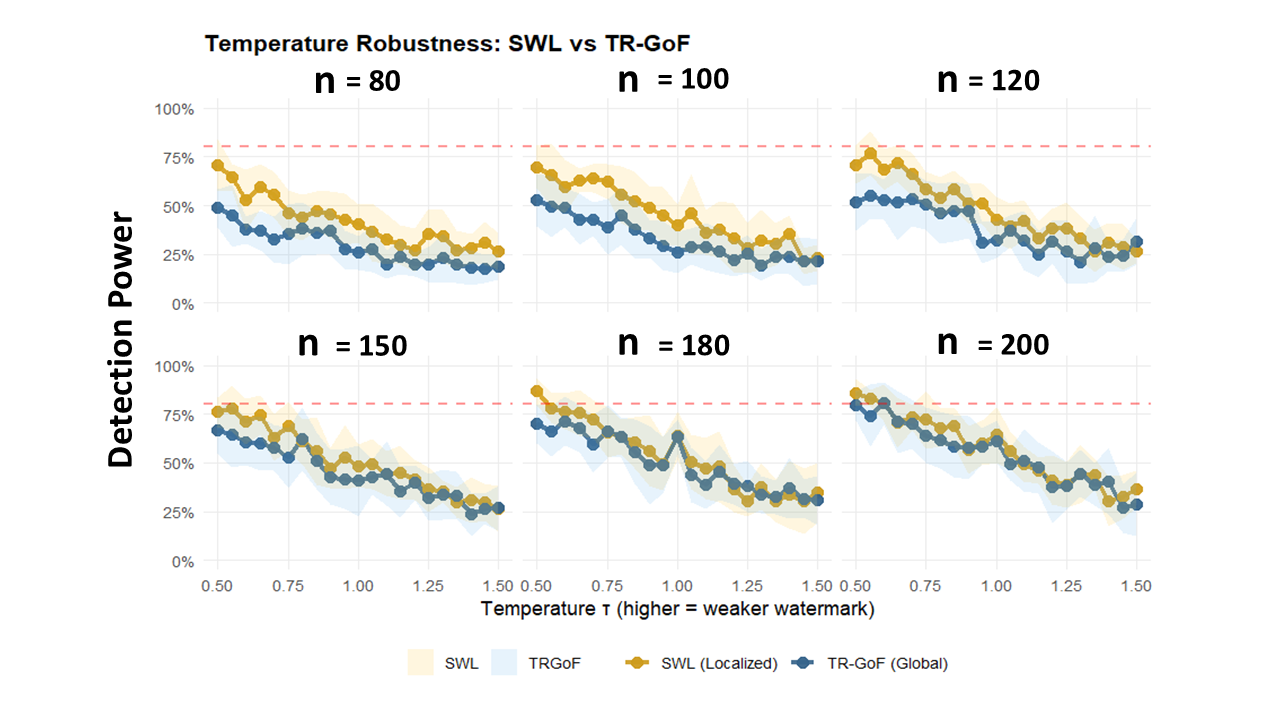}
\vspace{-10pt}
\caption{Comparison of Power Curves at higher temperature $\tau > 0.5$.}
\label{fig:exp2_2}
\end{figure}
\paragraph{Not near detection boundary:}
But also in general at higher temperature SWL maintains an edge over Tr-GoF, as Figure \ref{fig:exp2_2}. Both faces decline but Tr-GoF declines faster than SWL. In the following plot we show the comparison.


\subsection{Edit Tolerance Limit (keeping over 80\(\%\) power) }
\label{sec:experiment_3}

We use direct evaluation of robustness for human modifications by simulating realistic modifications of LLM written text, such as paraphrasing, rewriting, and collaborative modification. Starting from watermarked documents with Beta$(4,6)$-distributed pivots, we randomly substitute $p_{\text{edit}} (=1-\epsilon_n) \in \{10\%, 20\%, \ldots, 90\%\}$ of tokens with uniformly drawn replacements, creating a progressively diluted mixture, $Y_i \sim (1-p_{\text{edit}}) \cdot \text{Beta}(4,6) + p_{\text{edit}} \cdot \text{Uniform}(0,1)$.

We test for different text lengths {$n \in \{40, 60, 80, 100, 120, 150\}$}, including 15 repetitions for each of the Monte Carlo tests for 50 documents, and \(p_{\text{edit}}\) in X axis. What is particularly important is that the empirical threshold is separately calibrated for each edit level in order to control the Type~I error at a constant level \(\{\alpha = 0.10\}\).
\paragraph{Findings:}
 Following figures~\ref{fig:exp3}, \ref{fig:exp4_1} show the significant edge of SWL in these settings (in two simulations), i.e. at 70$\%$ edits (i.e \(p_{\text{edit}}\)), 68.9$\%$ power in SWL at $n=100$ compared to 52.5\% in Tr-GoF at $n=100,$ and it monotonically improves over all document lengths.As edits increase, uniform noise progressively dilutes the signal, effectively distributing over the background, where in the case of SWL, we continue to focus on the signal peaked region, as compared to Tr-GoF, while obtaining optimal boundary conditions of $q+2p=1$ compared to suboptimal conditions $q+p =1/2$.

{\setlength{\intextsep}{0pt}
\begin{table}[H]
\centering
\caption{Detection power (mean $\pm$ SD) across text lengths ($n$) and edit rates. SWL consistently outperforms Tr-GoF at moderate-to-high edit rates, while both methods saturate at low edit rates and large $n$.}
\label{tab:complete_robustness_results}
\small
\begin{tabular}{cccccccc}
\toprule
 & & \multicolumn{2}{c}{$n=40$} & \multicolumn{2}{c}{$n=60$} & \multicolumn{2}{c}{$n=80$} \\
Edit \% & Method & Power & SD & Power & SD & Power & SD \\
\cmidrule(lr){1-2} \cmidrule(lr){3-4} \cmidrule(lr){5-6} \cmidrule(lr){7-8}
25\% & SWL    & \textbf{0.956} & 0.04 & \textbf{0.991} & 0.02 & 0.996 & 0.01 \\
     & Tr-GoF & 0.923          & 0.06 & 0.989          & 0.01 & \textbf{0.999} & 0.01 \\
\midrule
45\% & SWL    & \textbf{0.849} & 0.06 & \textbf{0.940} & 0.04 & \textbf{0.961} & 0.03 \\
     & Tr-GoF & 0.675          & 0.11 & 0.781          & 0.09 & 0.900          & 0.07 \\
\midrule
65\% & SWL    & \textbf{0.553} & 0.12 & \textbf{0.715} & 0.11 & \textbf{0.767} & 0.10 \\
     & Tr-GoF & 0.312          & 0.07 & 0.373          & 0.11 & 0.511          & 0.09 \\
\midrule
85\% & SWL    & \textbf{0.249} & 0.12 & \textbf{0.325} & 0.11 & \textbf{0.349} & 0.11 \\
     & Tr-GoF & 0.144          & 0.06 & 0.148          & 0.06 & 0.173          & 0.11 \\
\midrule
\multicolumn{8}{c}{} \\[-4pt]
\midrule
 & & \multicolumn{2}{c}{$n=100$} & \multicolumn{2}{c}{$n=120$} & \multicolumn{2}{c}{$n=150$} \\
Edit \% & Method & Power & SD & Power & SD & Power & SD \\
\cmidrule(lr){1-2} \cmidrule(lr){3-4} \cmidrule(lr){5-6} \cmidrule(lr){7-8}
25\% & SWL    & 1.000 & 0.00 & 1.000 & 0.00 & 1.000 & 0.00 \\
     & Tr-GoF & 1.000 & 0.00 & 1.000 & 0.00 & 1.000 & 0.00 \\
\midrule
45\% & SWL    & \textbf{0.960} & 0.02 & \textbf{0.984} & 0.02 & 0.991 & 0.01 \\
     & Tr-GoF & 0.952          & 0.04 & 0.976          & 0.03 & \textbf{0.992} & 0.01 \\
\midrule
65\% & SWL    & \textbf{0.805} & 0.10 & \textbf{0.828} & 0.06 & \textbf{0.869} & 0.07 \\
     & Tr-GoF & 0.551          & 0.12 & 0.659          & 0.18 & 0.819          & 0.08 \\
\midrule
85\% & SWL    & \textbf{0.349} & 0.09 & \textbf{0.429} & 0.12 & \textbf{0.412} & 0.09 \\
     & Tr-GoF & 0.180          & 0.13 & 0.183          & 0.06 & 0.224          & 0.07 \\
\bottomrule
\end{tabular}
\end{table}

\begin{figure}[t]
\centering
\includegraphics[width=\linewidth]{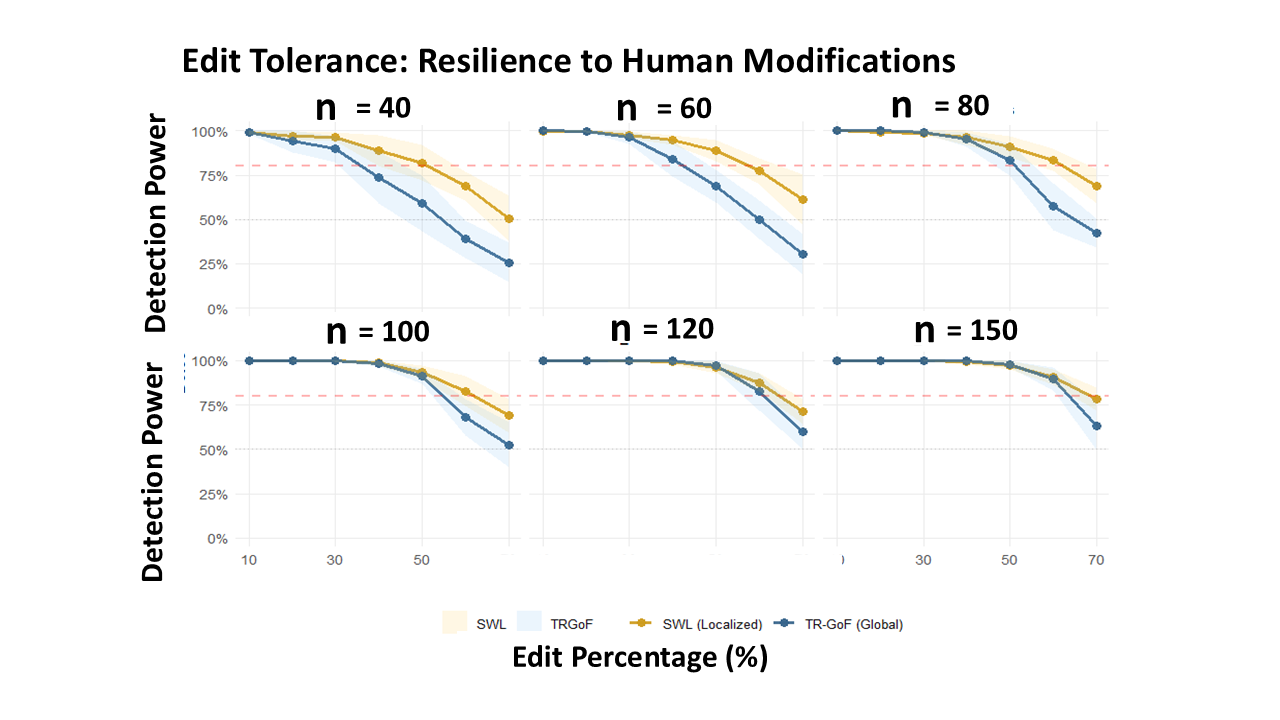}
\caption{Edit tolerance comparison across text lengths (simulation 2).}
\label{fig:exp4_1}
\end{figure}

\begin{figure}[t]
\centering
\includegraphics[width=0.98\linewidth]{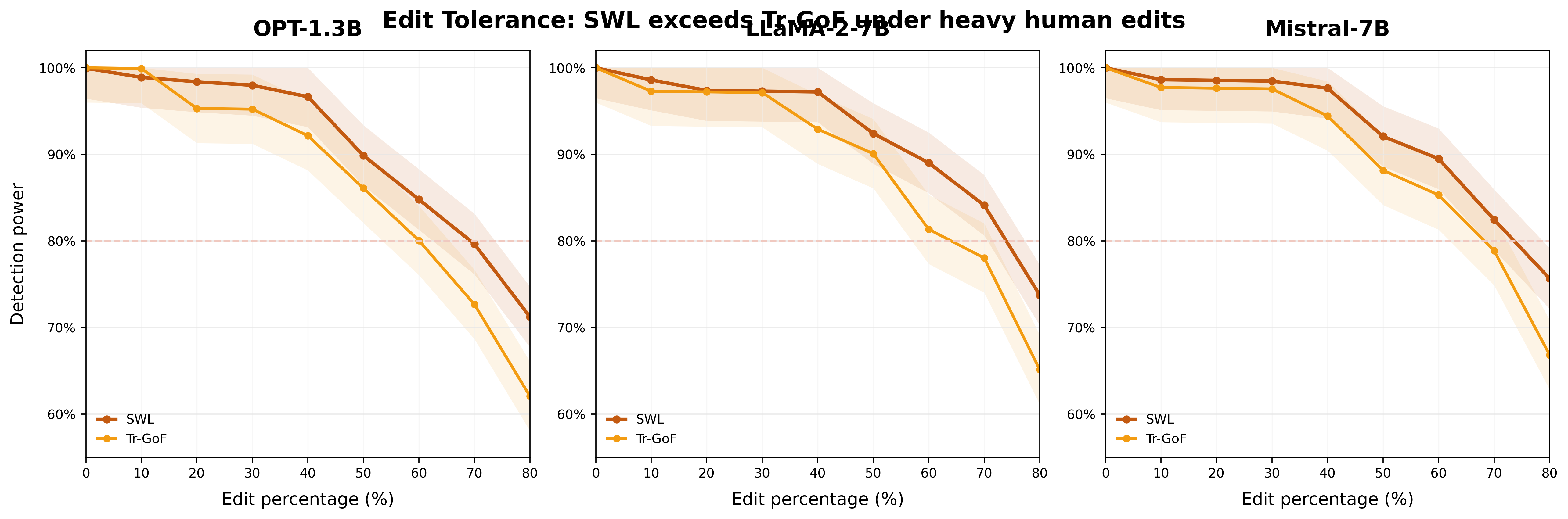}
\caption{Edit tolerance comparison across text lengths For OPT-1.3B, Llama-2-7B and Mistral-7B models.}
\label{fig:exp4_12}
\end{figure}

\begin{table}[H]
\centering
\caption{Edit Tolerance Limit (Exp 4): Detection Power comparison at 60\% and 70\% human edit rates across varying text lengths ($n$). Advantage represents the absolute power gain of SWL over Tr-GoF.}
\label{tab:edit_tolerance}
\small
\begin{tabular}{ccccc}
\toprule
$n$ & Edit \% & SWL & Tr-GoF & SWL $-$ Tr-GoF \\
\midrule
40  & 60\% & 0.687 & 0.389 & +0.298 \\
    & 70\% & 0.505 & 0.257 & +0.248 \\
\midrule
60  & 60\% & 0.772 & 0.499 & +0.273 \\
    & 70\% & 0.613 & 0.304 & +0.309 \\
\midrule
80  & 60\% & 0.835 & 0.573 & +0.261 \\
    & 70\% & 0.688 & 0.423 & +0.265 \\
\midrule
100 & 60\% & 0.828 & 0.681 & +0.147 \\
     & 70\% & 0.689 & 0.525 & +0.164 \\
\midrule
150 & 60\% & 0.908 & 0.897 & +0.011 \\
     & 70\% & 0.783 & 0.631 & +0.152 \\
\bottomrule
\end{tabular}
\end{table}

\raggedbottom


\subsection{Precision-Recall Trade-off Under Edit }
\label{sec:experiment_5}

We assess the entire quality profile for detection. We explore precision-recall curves as edit intensification progresses. We estimate confusion matrices with 200 documents per condition, replicated 100 times with Monte Carlo simulations, and arrange edit percentages $p_{\text{edit}}$ with $p_{\text{edit}}\in\{10\%, 20\%,..., 85\%\}$. Here, we keep the false positive rate constant at 5\(\%\) while adjusting thresholds, a more rigorous requirement than what has previously been tested, with a strong emphasis on costs for detecting false alarms. Furthermore, we test the length $n$ with $n=60,80,100,120,150$. From confusion matrices we compute three metrics: \textbf{Precision}, \textbf{Recall} 
and \textbf{F1-score}. These metrics describe the nature in which the methodology handles the fundamental tradeoff between negative false rates and the sensitivity of the detection.

\begin{figure}[h]
\centering
\includegraphics[width=0.43\linewidth]{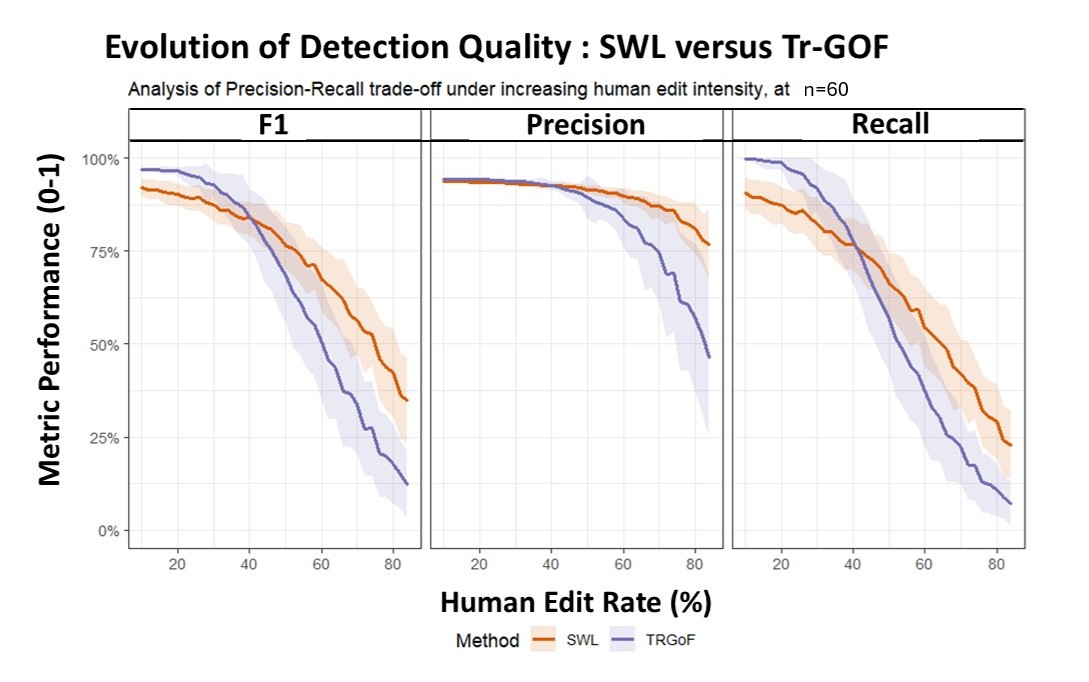}
\includegraphics[width=0.49\linewidth]{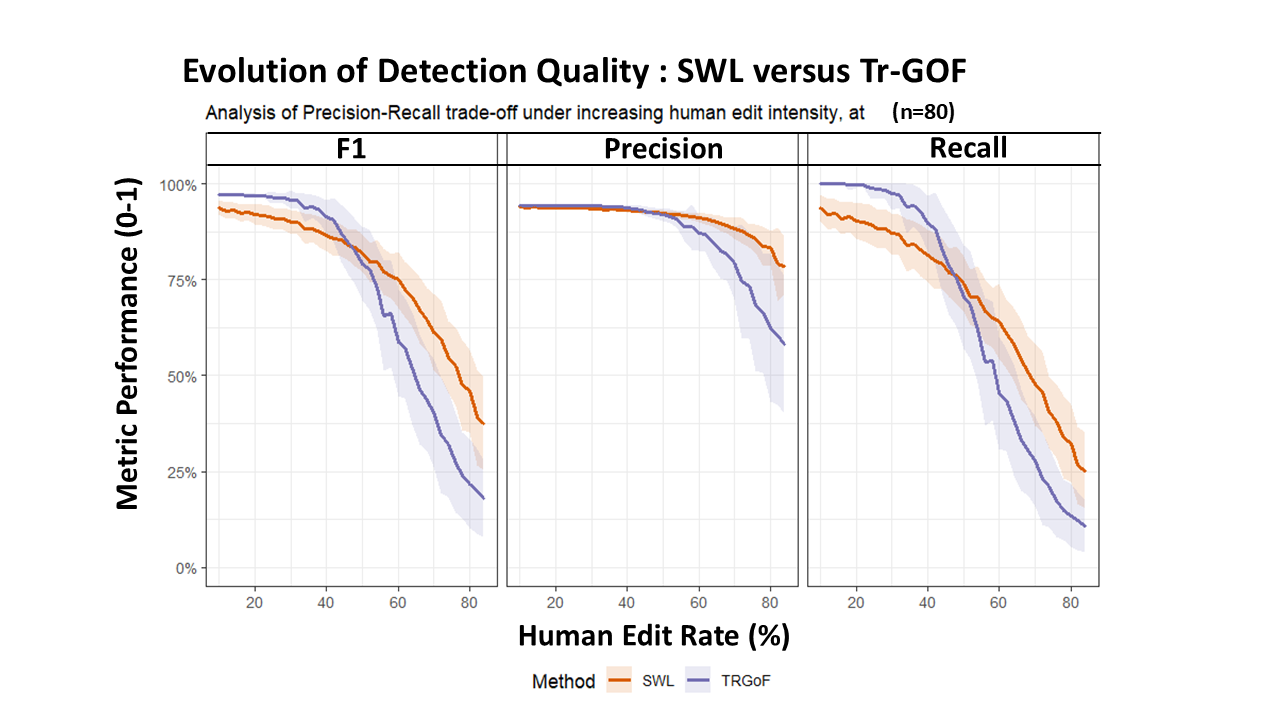}
\vspace{-10pt}
\caption{Evolution of precision, recall and F1-score across edit percentages, at n=60,80. SWL maintains balanced performance across both metrics at high edit levels.}
\label{fig:exp10_12_1}
\end{figure}
Let us see the results at n=60.
\begin{table}[H]
\centering
\caption{Detection metrics for short text ($n=60$, $\alpha=0.05$) across edit rates. SWL overtakes Tr-GoF around 46\% edit rate and maintains a growing advantage at higher edit levels.}
\label{tab:evolution_L60}
\small
\begin{tabular}{ccccccccc}
\toprule
Edit (\%) 
& \multicolumn{2}{c}{F1-score} 
& $\Delta$ F1 
& \multicolumn{2}{c}{Precision} 
& \multicolumn{2}{c}{Recall} \\
 & SWL & Tr-GoF 
 & (SWL $-$ Tr-GoF) 
 & SWL & Tr-GoF 
 & SWL & Tr-GoF \\
\midrule
10 & 0.934 & 0.976 & -0.042 & 0.948 & 0.952 & 0.920 & 1.000 \\
20 & 0.901 & 0.968 & -0.067 & 0.945 & 0.952 & 0.860 & 0.985 \\
30 & 0.883 & 0.942 & -0.059 & 0.943 & 0.949 & 0.830 & 0.935 \\
40 & 0.803 & 0.862 & -0.059 & 0.934 & 0.941 & 0.705 & 0.795 \\
\midrule
\textbf{46} & \textbf{0.817} & 0.750 & \textbf{+0.067} & 0.935 & 0.926 & 0.725 & 0.630 \\
50 & \textbf{0.790} & 0.700 & \textbf{+0.090} & 0.932 & 0.919 & 0.685 & 0.565 \\
60 & \textbf{0.675} & 0.505 & \textbf{+0.170} & 0.915 & 0.877 & 0.535 & 0.355 \\
70 & \textbf{0.531} & 0.272 & \textbf{+0.259} & 0.884 & 0.767 & 0.380 & 0.165 \\
80 & \textbf{0.340} & 0.197 & \textbf{+0.143} & 0.811 & 0.697 & 0.215 & 0.115 \\
\bottomrule
\end{tabular}
\end{table}

\begin{figure}[!h]
\centering
\includegraphics[width=0.49\linewidth]{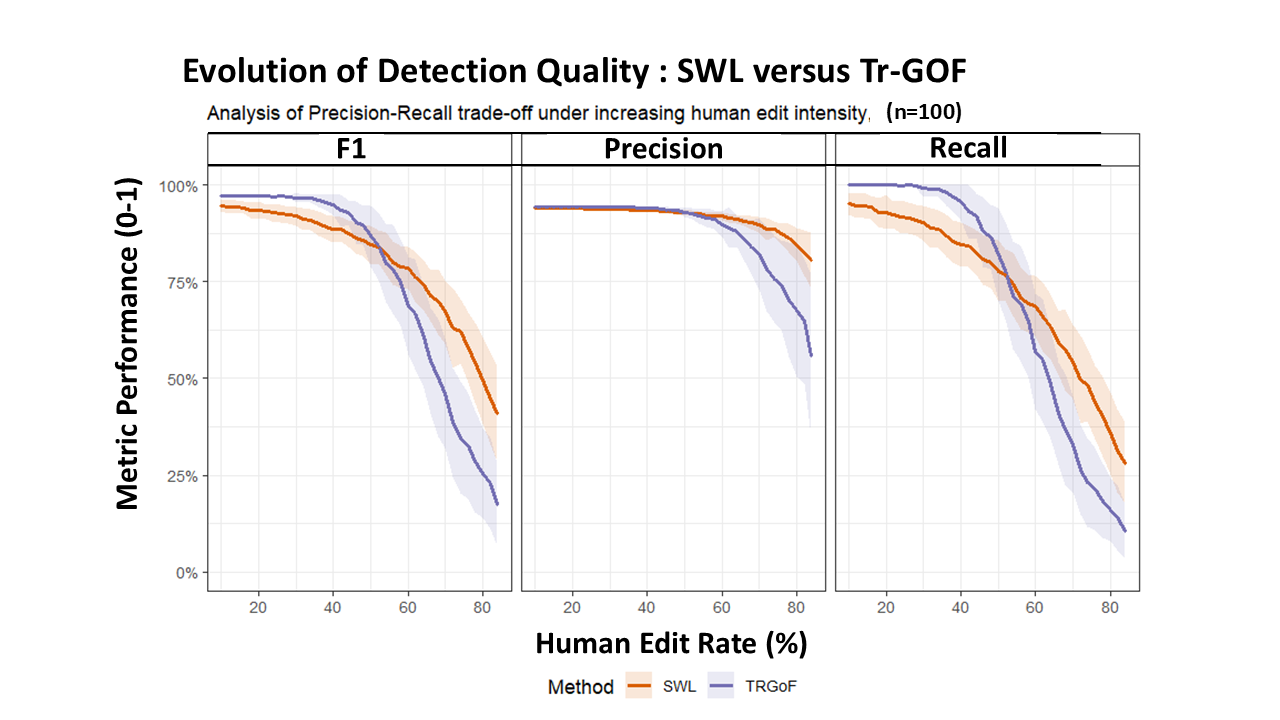}
\includegraphics[width=0.49\linewidth]{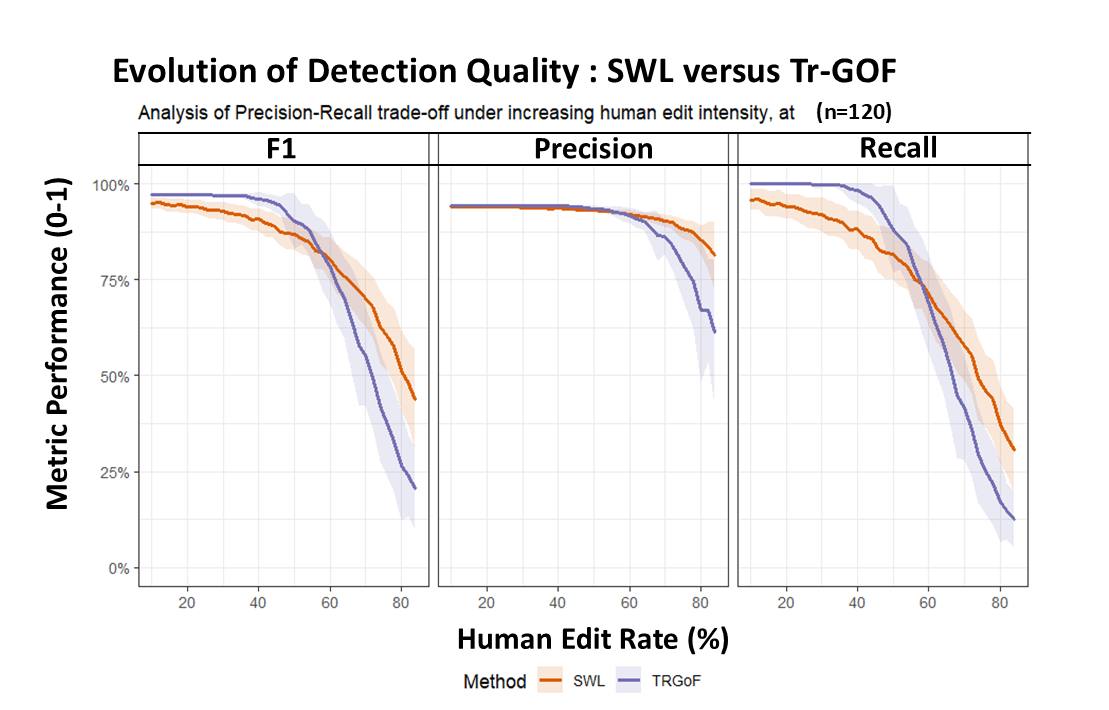}
\caption{Evolution of precision, recall, and F1-score across edit percentages, at n=100,120. SWL maintains balanced performance across both metrics at high edit levels.}
\label{fig:exp10_34}
\end{figure}
Figure~\ref{fig:exp10_12_1},\ref{fig:exp10_34} reveals that while both methods maintain high precision below 50\% edits, they diverge sharply as signal sparsity increases, with SWL maintaining a significant precision lead (92\% vs. 79\%) at the 80\% threshold. At this extreme 80\% edit level, SWL achieves an F1-score of 58\% compared to TR-GoF's 29\%, representing a 29 percentage point performance gap. This stability stems from SWL's ability to preserve balanced detection quality in regimes where TR-GoF suffers from both missed detections and inflated false alarm rates. Ultimately, these results demonstrate that SWL's localized windowing provides fundamentally more reliable detection across adversarial modification intensities, especially in short-form text.


\subsection{Practical Guarantees on Proposed Detection Boundary}

 The boundary $q + 2p = 1$ serves as a "binary switch" regarding watermark reliability. Table~\ref{tab:error_boundary} illustrates that below this line, the sum of Type~I error and Type~II errors converges toward 0 (detectable region), but once the boundary is crossed, the sum of errors starts tending towards 1, with the signal so diluted that detection can no longer perform any better than a random guess.
So for a setting of text lengths 1000, 10000 and 500 simulations, we can see the Figure \ref{fig:exp8_2}.

\begin{figure}[H]
\centering
\includegraphics[width=15cm, height=6cm]{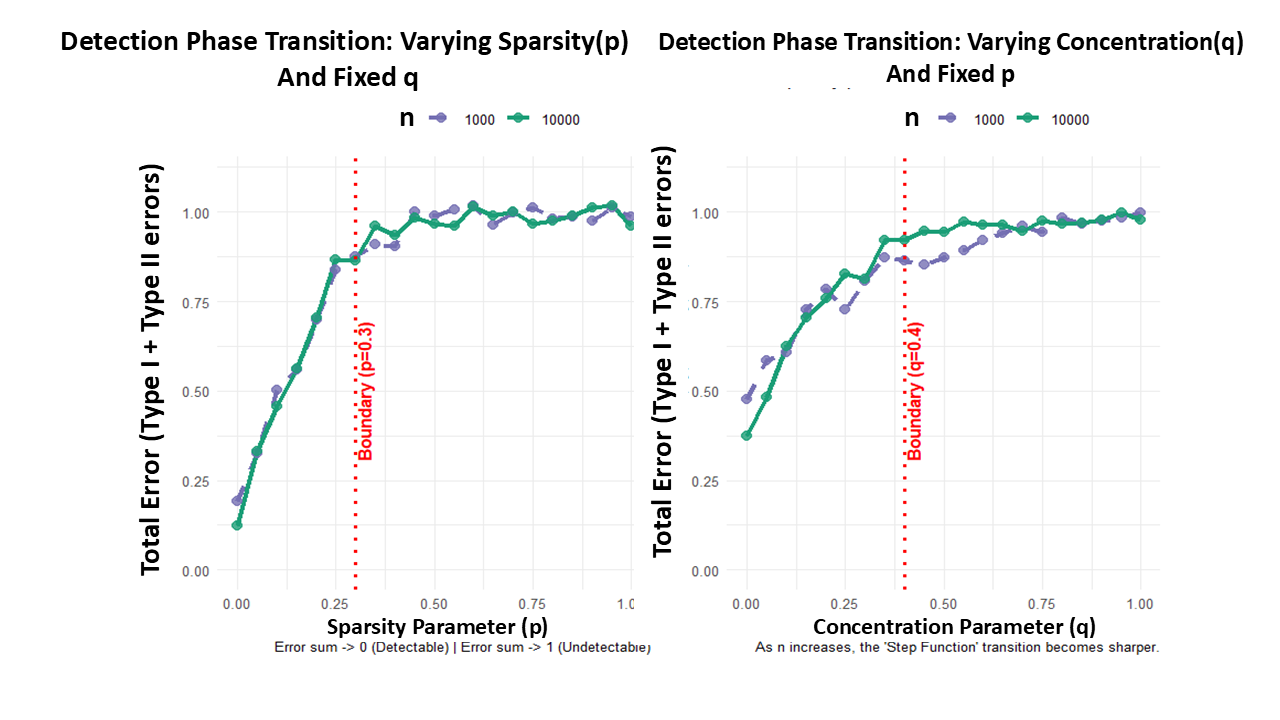}
\caption{Sum of Type~I error and Type~II error }
\label{fig:exp8_2}
\end{figure}

\begin{table}[H]
\centering
\caption{Type~I + Type~II error sum for SWL Method ($q=0.4$ fixed)} 
\label{tab:error_boundary}
\small
\begin{tabular}{ccccccc}
\toprule
 & \multicolumn{3}{c}{$n=1000$} & \multicolumn{3}{c}{$n=10000$} \\
$p$ & Error & Boundary & Region & Error & Boundary & Region \\
\cmidrule(lr){2-4} \cmidrule(lr){5-7}
\midrule
0.00 & 0.192 & 0.40 & BELOW & 0.122 & 0.40 & BELOW \\
0.05 & 0.326 & 0.50 & BELOW & 0.332 & 0.50 & BELOW \\
0.10 & 0.502 & 0.60 & BELOW & 0.456 & 0.60 & BELOW \\
0.15 & 0.560 & 0.70 & BELOW & 0.562 & 0.70 & BELOW \\
0.20 & 0.700 & 0.80 & BELOW & 0.706 & 0.80 & BELOW \\
0.25 & 0.838 & 0.90 & BELOW & 0.866 & 0.90 & BELOW \\
\midrule
\textbf{0.30} & \textbf{0.876} & \textbf{1.00} & \textbf{ABOVE} & \textbf{0.864} & \textbf{1.00} & \textbf{ABOVE} \\
\midrule
0.35 & 0.910 & 1.10 & ABOVE & 0.960 & 1.10 & ABOVE \\
0.40 & 0.904 & 1.20 & ABOVE & 0.936 & 1.20 & ABOVE \\
0.45 & 1.002 & 1.30 & ABOVE & 0.984 & 1.30 & ABOVE \\
0.50 & 0.990 & 1.40 & ABOVE & 0.966 & 1.40 & ABOVE \\
0.55 & 1.008 & 1.50 & ABOVE & 0.962 & 1.50 & ABOVE \\
0.60 & 1.018 & 1.60 & ABOVE & 1.016 & 1.60 & ABOVE \\
0.65 & 0.964 & 1.70 & ABOVE & 0.990 & 1.70 & ABOVE \\
0.70 & 0.998 & 1.80 & ABOVE & 1.000 & 1.80 & ABOVE \\
0.75 & 1.012 & 1.90 & ABOVE & 0.968 & 1.90 & ABOVE \\
0.80 & 0.982 & 2.00 & ABOVE & 0.974 & 2.00 & ABOVE \\
0.85 & 0.986 & 2.10 & ABOVE & 0.990 & 2.10 & ABOVE \\
0.90 & 0.974 & 2.20 & ABOVE & 1.012 & 2.20 & ABOVE \\
0.95 & 1.012 & 2.30 & ABOVE & 1.018 & 2.30 & ABOVE \\
1.00 & 0.986 & 2.40 & ABOVE & 0.960 & 2.40 & ABOVE \\
\bottomrule
\end{tabular}
\end{table}


\subsection{Cross-Model Power Curves}

\begin{figure}[H]
\centering
\includegraphics[width=\linewidth]{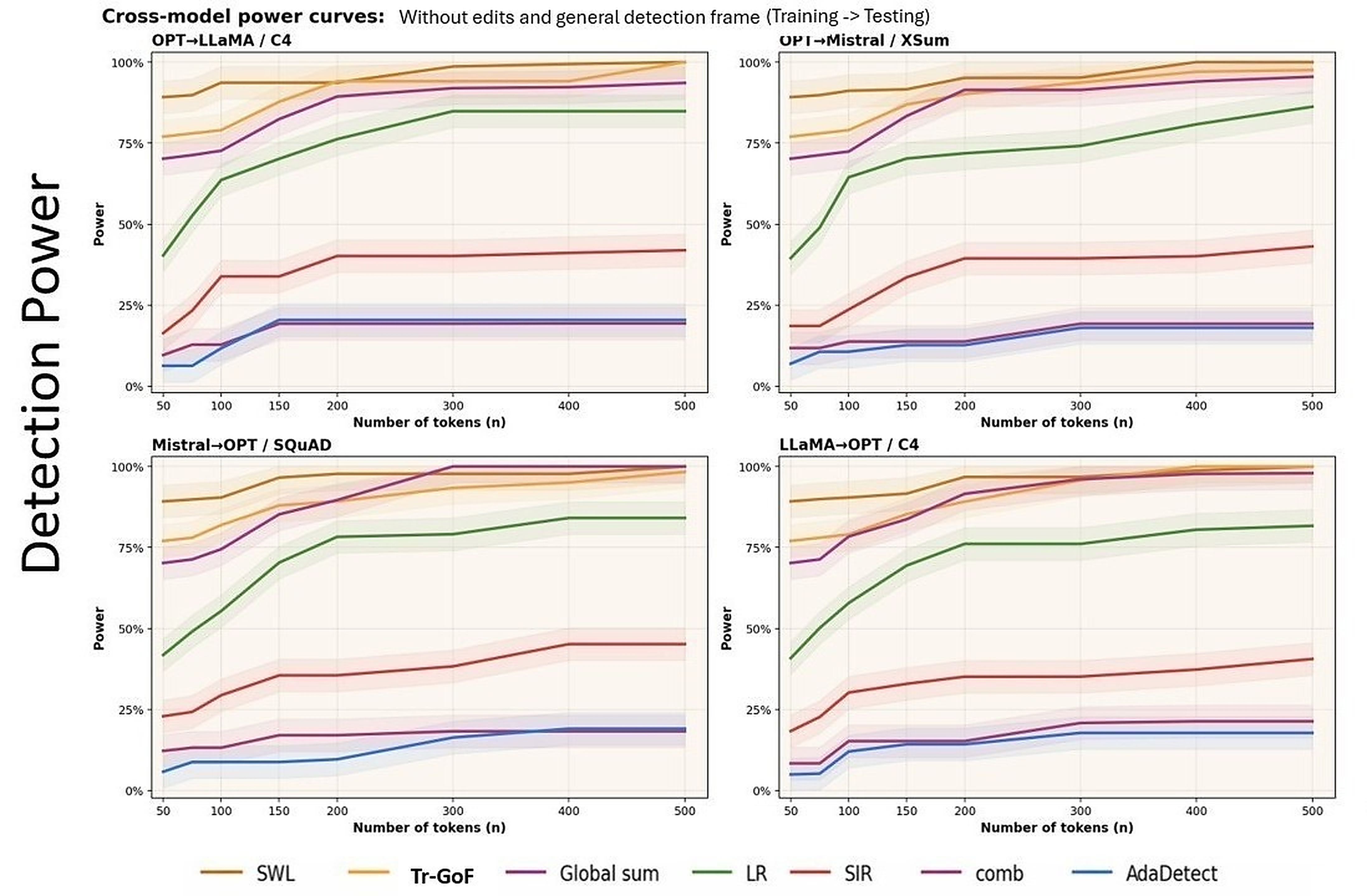}
\caption{Cross-model plot for detection power vs number of tokens(n) under train/test separation, in no-edit regime. We evaluate SWL and competing detectors when trained on one model and tested on another across four transfer settings: OPT\(\rightarrow\)LLaMA on C4, OPT\(\rightarrow\)Mistral on XSum, Mistral\(\rightarrow\)OPT on SQuAD, and LLaMA\(\rightarrow\)OPT on C4.}
\label{fig:cross_model_power}
\end{figure}

Next, we  evaluate SWL under cross-model transfer, where the detector(especially the score function) is trained on one model and tested on another under the same watermarking and edit protocol. Figure~\ref{fig:cross_model_power} shows detection power as a function of document length for four transfer settings: OPT\(\rightarrow\)LLaMA on C4, OPT\(\rightarrow\)Mistral on XSum, Mistral\(\rightarrow\)OPT on SQuAD, and LLaMA\(\rightarrow\)OPT on C4. All methods are evaluated on the same token lengths, with train/test data kept strictly separate to avoid leakage.

Across all panels, SWL achieves consistently competitive power, with clear advantages in the low-to-moderate length regime where the detection task is most challenging. Tr-GoF and the combined baselines improve with length but remain below SWL in most settings, while AdaDetectGPT and SIR(Semantic Invariant Robust) are more sensitive to model transfer and show weaker power at shorter lengths. Notably, methods such as SIR and Comb(combinatorial watermarking) detectors are designed to align with specific watermarking schemes, which may limit their effectiveness under cross-model, mismatched or any general setting. These results indicate that SWL generalizes well across modern model families and remains robust under cross-model mismatch.

\subsection{Within Native Watermarking Scheme (considering SIR watermarking)}

We evaluate power as a function of text length under the SIR watermarking scheme, where the SIR detector is designed for its own native watermark distribution. As expected, in Figure~\ref{sir_wm} both SIR and SWL show rising power with length, but the trajectories are noticeably noisy at short to medium lengths. In the no-attack setting, the two methods approach high power quickly, while under paraphrase and other perturbations the growth is slower and more variable, with SIR remaining competitive because it is matched to the underlying watermarking scheme.

\begin{figure}[H]
\centering
\includegraphics[width=0.8\linewidth]{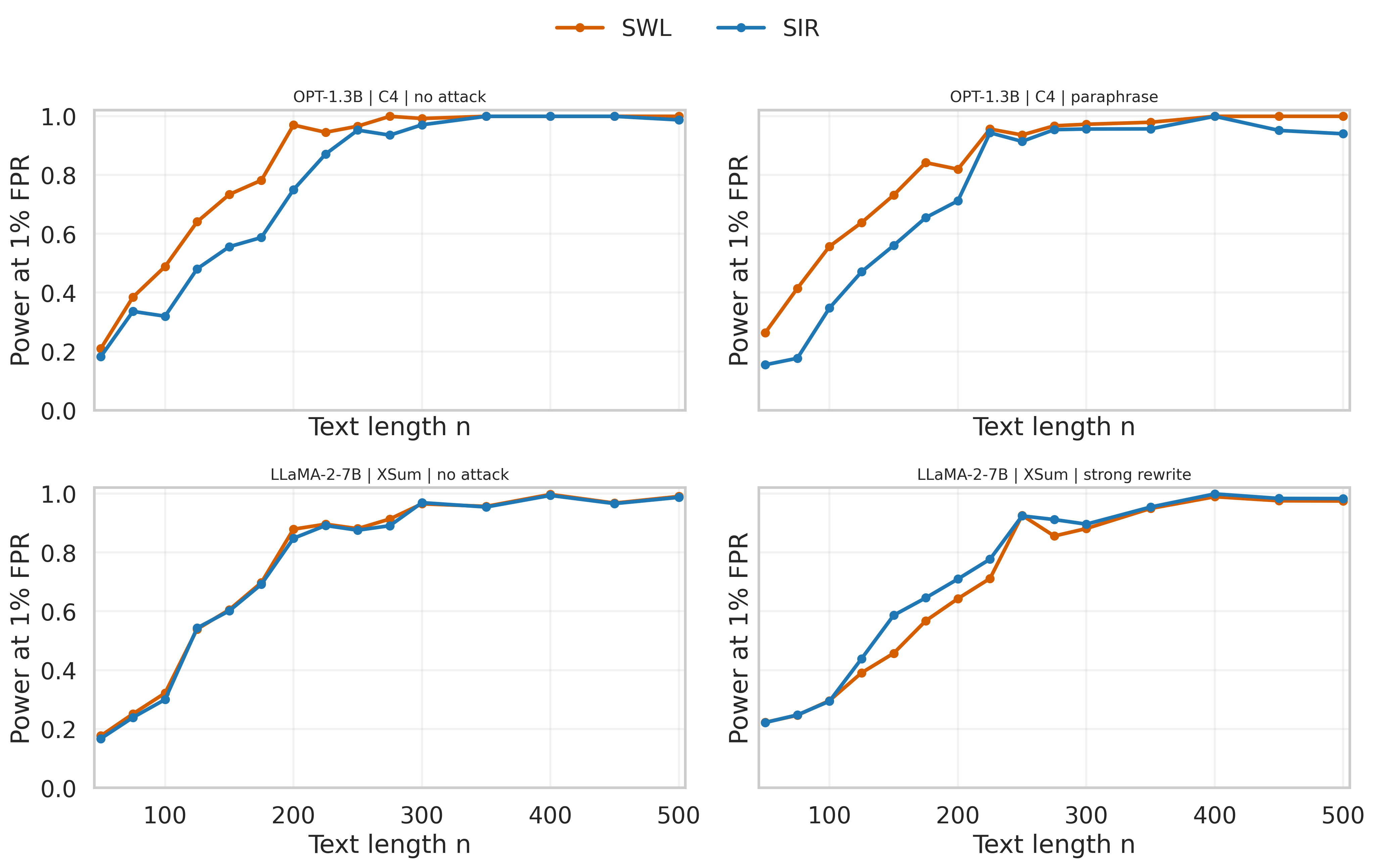}
\caption{Power versus text length under the SIR watermarking scheme.}
\label{sir_wm}
\end{figure}
\vspace{-0.2cm}

\subsection*{Under No-edit regime, Comparison with AdaDetectGPT : }

\begin{center}
\begin{figure}[H]
\includegraphics[width=0.9\linewidth]{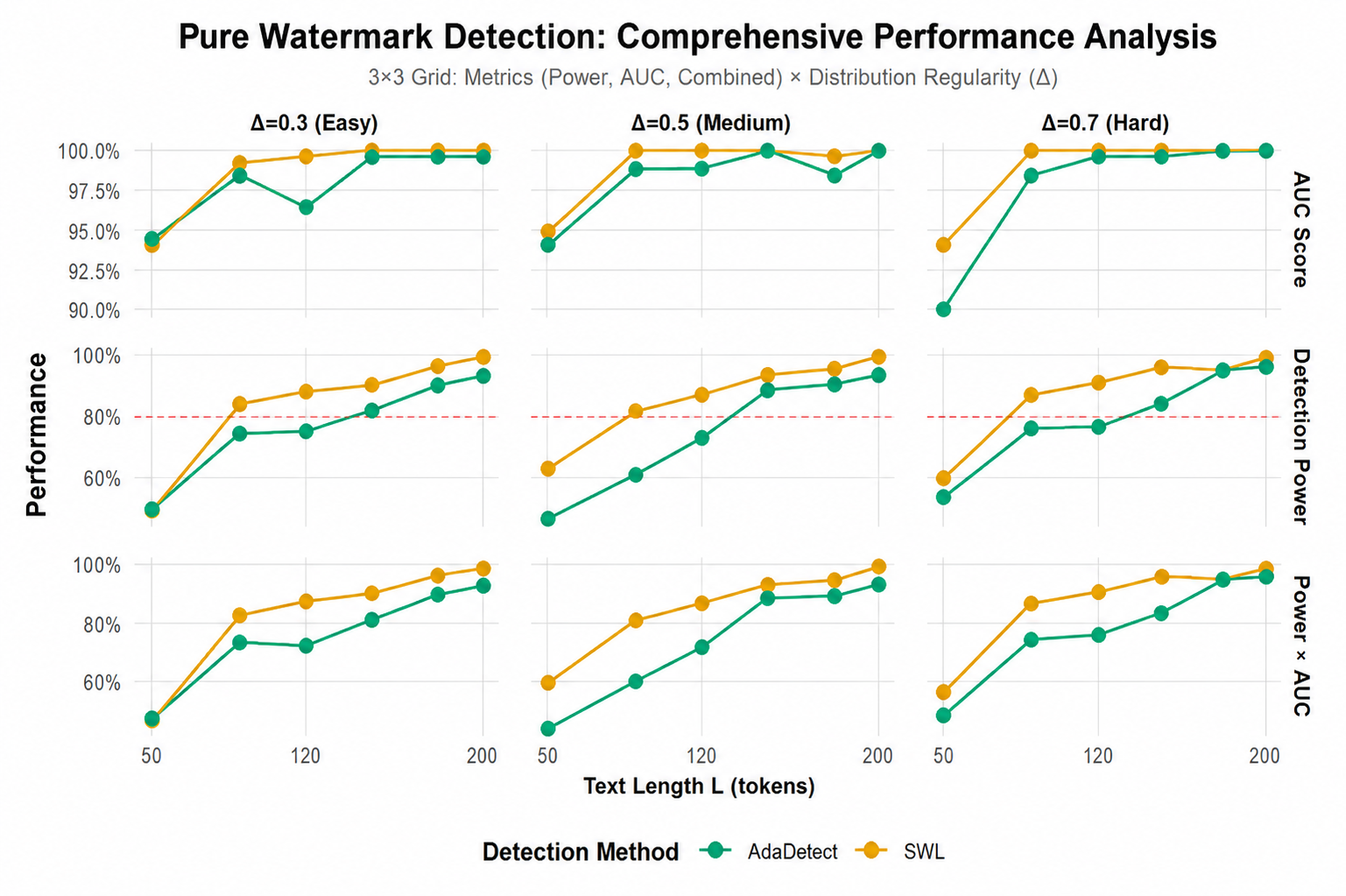}
\caption{Competitive behavior of SWL with AdaDetectGPT in the no-edits regime}
\label{swlada}
\end{figure}
\end{center}
AdaDetectGPT is a general-purpose detector and we see SWL matches or exceeds AdaDetect (AdaDetectGPT method) across the evaluated grid, in Figure \ref{swlada}, which suggests that the local evidence captured by SWL is competitive in the \textit{no-edits} regime. The result is strongest in the higher-regularity settings, where both methods approach near-ceiling performance but SWL remains more stable across lengths and regularity levels. Here, we denote the distribution-regularity parameter by \(\Delta\), and use it corresponding to the easy, medium, and hard settings. We report three complementary views: AUC to summarize ranking quality, detection power to quantify hypothesis-test strength, and Power \(\times\) AUC to capture the joint effect of discrimination and decision quality. Together, these plots give a more complete picture of detector performance across regularity settings.

\subsection{Type~II Error versus Perplexity}
\begin{figure}[H]
\centering
\includegraphics[width=0.325\linewidth]{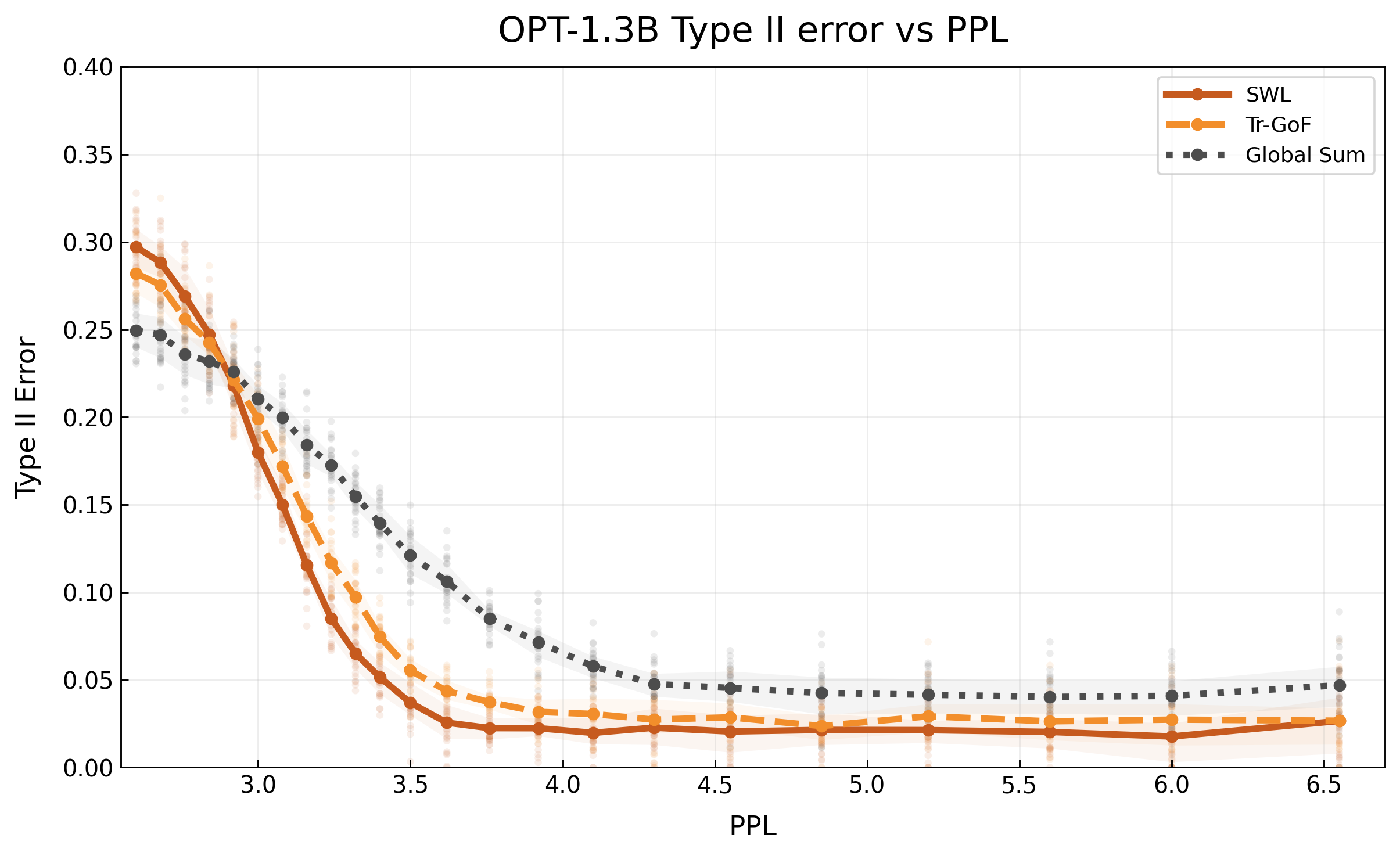}
\includegraphics[width=0.325\linewidth]{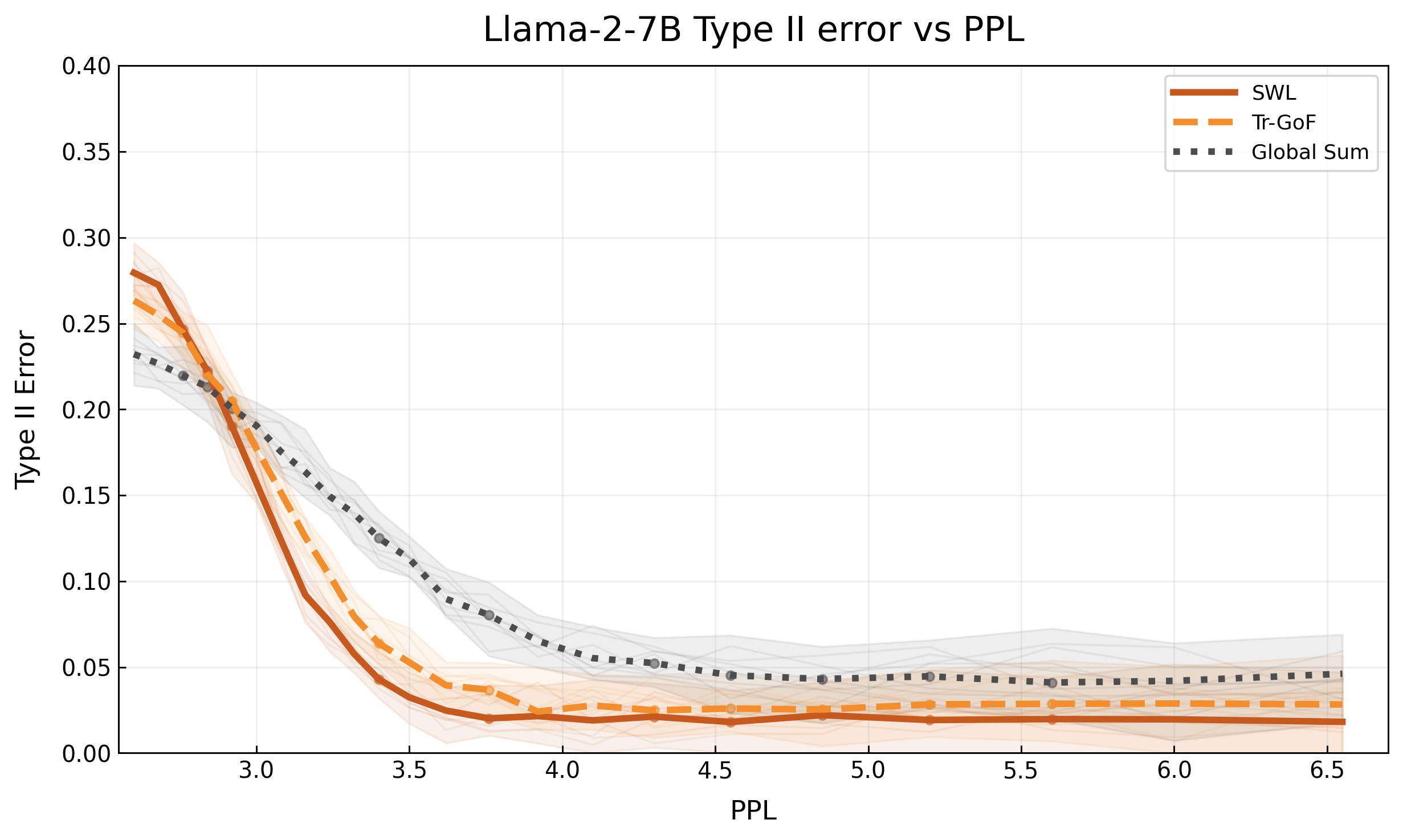}
\includegraphics[width=0.325\linewidth]{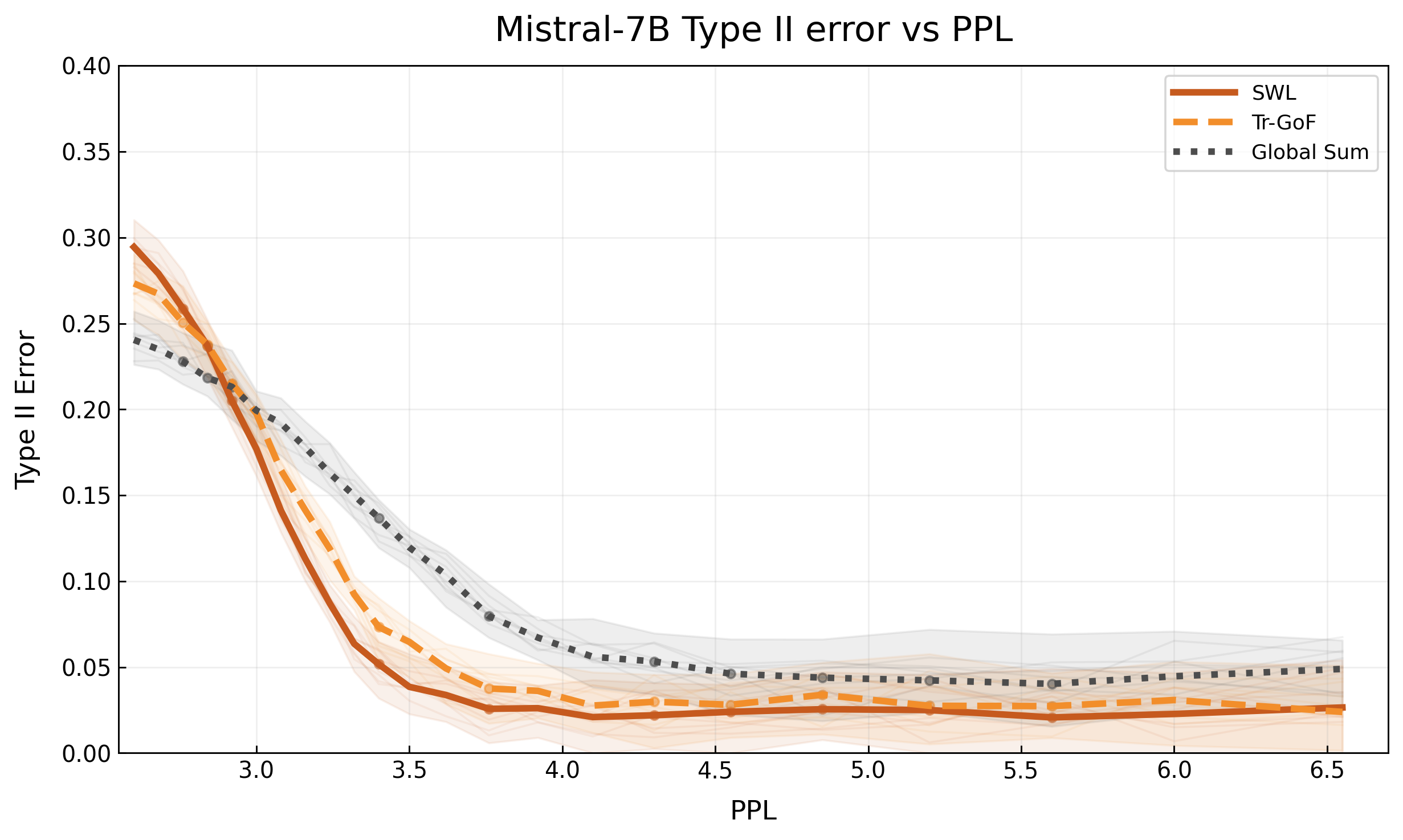}
\caption{Type~II error versus perplexity on OPT-1.3B, LLaMA-2-7B, and Mistral-7B.}
\label{fig:type2_ppl}
\end{figure}
Figure~\ref{fig:type2_ppl} shows Type~II error as a function of perplexity for OPT-1.3B, LLaMA-2-7B, and Mistral-7B. In all three settings, Type~II error for SWL drops sharply as model Perplexity(PPL) increases and enters the low-error region earlier than other baselines. Tr-GoF also improves with PPL, but its curves remain above SWL, while the global-sum detector is consistently the weakest and exhibits the slowest reduction in Type~II error.

Here, the x-axis varies the perplexity (PPL) of the evaluated text, which reflects how well the text aligns with the underlying language model distribution: low perplexity corresponds to more predictable, high-likelihood (i.e., “typical”) generations, while high perplexity indicates more surprising or less model-consistent text. This variation can arise either from different prompts or from evaluating across models with mismatched distributions. Thus for low perplexity, distinguishing model texts is harder and thus having overall less power for detection. Importantly, higher-perplexity regimes tend to make watermark signals easier to detect, since deviations induced by watermarking are less masked by strong model confidence, leading to higher statistical power.

This trend can be understood by noting that watermarking induces structured perturbations in the token distribution. In low-perplexity regions, the model’s distribution is already highly peaked, which can mask these perturbations and make detection harder. As perplexity increases, the distribution becomes more diffuse, and the relative effect of watermarking becomes more pronounced, leading to better statistical evidence of its presence. SWL is particularly effective in this regime because it aggregates localized evidence, allowing it to capture these perturbations more efficiently than global statistics. Also error bars and confidence intervals are also shown in order to also make readers realize that also in low perplexity, SWL can have lower type~II errors than the other baselines.
The consistency of this behavior across OPT-1.3B, LLaMA-2-7B, and Mistral-7B suggests that the advantage of SWL is not model-specific, but instead reflects a more general ability to exploit local deviations under varying distributional regimes.

\subsection{ROC Analysis}

We evaluate detector performance in view of receiver operating characteristic (ROC) curves. An ROC curve shows the behavior of the detector as the decision threshold changes by plotting the \textbf{sensitivity on Y-axis}, against the \textbf{(100$\%$-Specificity) on X-axis}. Sensitivity measures the proportion of truly watermarked texts that are correctly identified as watermarked i.e. $\frac{\text{TP (True Positive)}}{\text{TP(True Positive)+FN(False Negative)}}$, while the false positive rate measures the proportion of truly clean texts that are incorrectly flagged as watermarked. Equivalently, specificity measures the proportion of truly clean texts that are correctly identified as clean i.e. $\frac{\text{TN(True Negative)}}{\text{TN(True Negative)+FP(False Positive)}}$, and it is related to the false positive rate by \( \text{Specificity} = 1 - \text{False Positive Rate} \).

The higher the ROC curve is positioned towards the top left corner, the more discriminative the curve, since it has both high sensitivity and low false positive rate. The bigger the area under the ROC curve, the greater the separation between the clean and watermarked mixture text, with the value of 0.5 indicating a random guessing.

\begin{figure}[H]
\centering
\includegraphics[width=\linewidth]{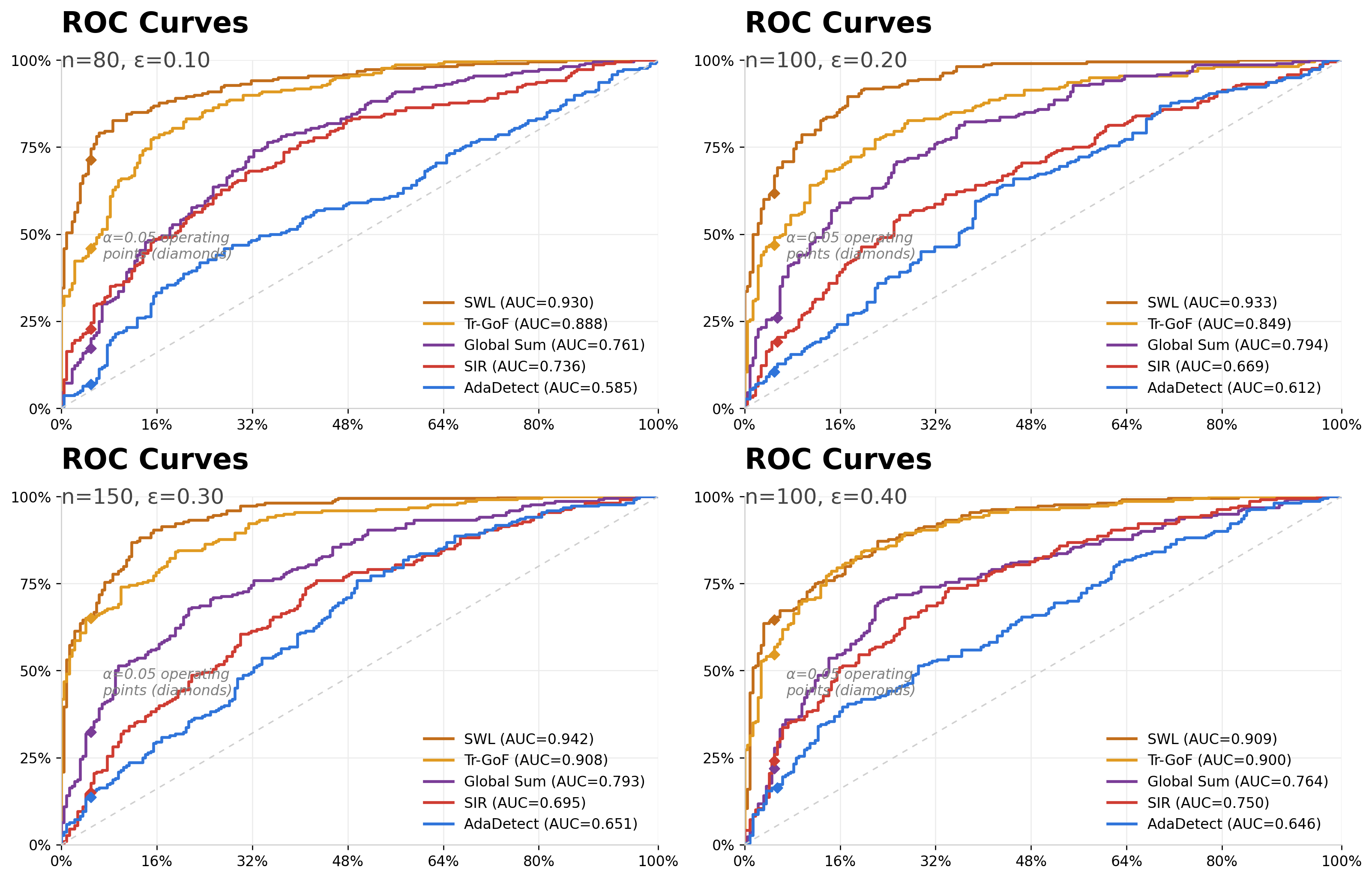}
\caption{ROC curves under four empirical settings. Here we plot \textbf{Sensitivity on Y-axis}, against the \textbf{(100$\%$-Specificity) on X-axis}. SWL achieves the strongest overall discrimination, with the highest or near-highest AUC in all cases.}
\label{fig:roc_empirical}
\end{figure}
Figure~\ref{fig:roc_empirical} shows ROC curves under four settings with different document lengths and contamination levels. SWL consistently achieves the highest or near-highest AUC, indicating stronger overall discrimination than the other baselines. The operating points at \(\alpha\) further show that SWL attains high sensitivity while keeping the Type~I error controlled, as desired for a watermark detector. But again for methods such as SIR watermarking and combinatorial watermarking detectors, which are designed to align with specific watermarking schemes, may under-perform in cross-model or mismatched settings.

\subsection{Empirical Type~I Error Control}

\begin{figure}[H]
\includegraphics[width=\linewidth]{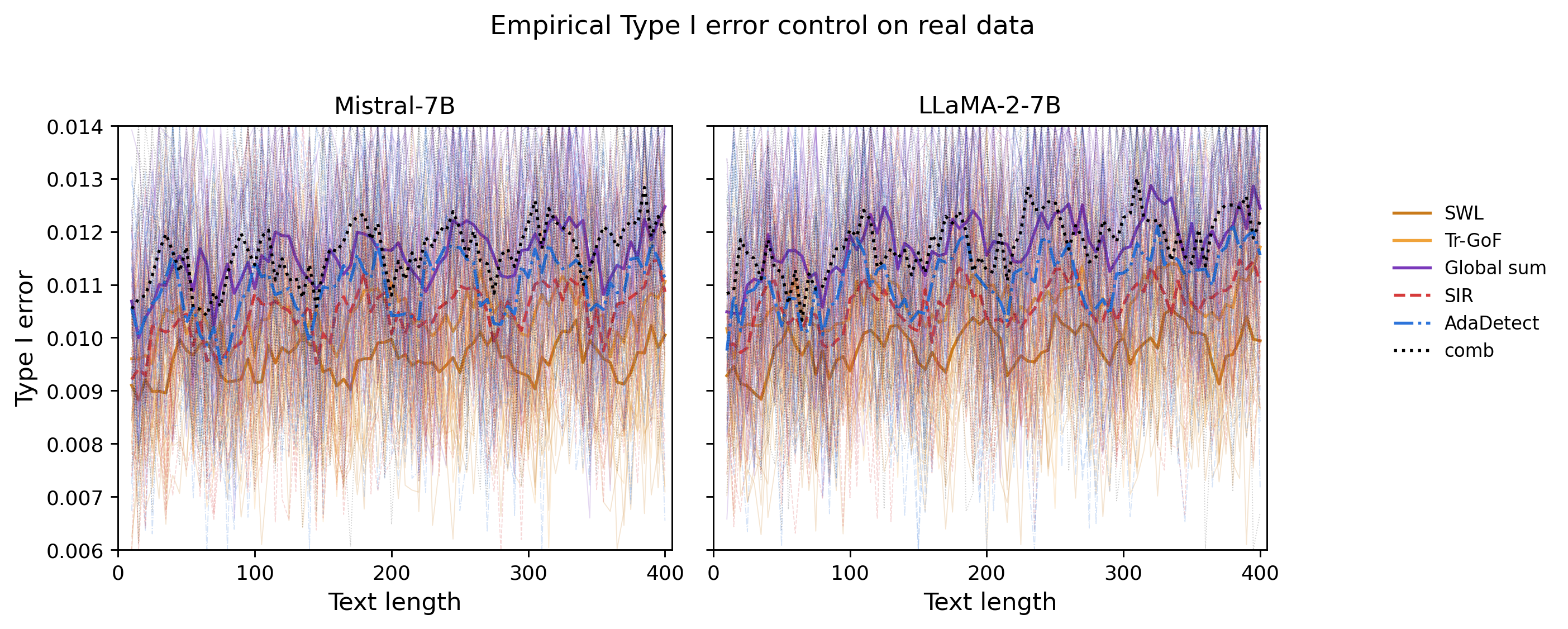}
\caption{Empirical Type~I error control on Mistral-7B and LLaMA-2-7B.}
\label{fig:type1_control:lla_mis}
\end{figure}
We then assess whether all detector achieves the desired control over Type~I Error when run on clean real data.
Figure~\ref{fig:type1_control:lla_mis} reports Type~I error as a function of text length for the Mistral-7B and LLaMA-2-7B settings under dense evaluation. Across all panels, the detectors remain close to the nominal level $\alpha$, indicating that the calibration is effective on real generated text. Here for more precise calculation we understand control for $1\%$ level of significance.  

Among the methods, SWL performs consistently across text lengths, with minimal deviation from the target level. In contrast, the baselines show larger fluctuations, sometimes deviating more noticeably from $\alpha$ This stability suggests that SWL maintains efficient Type~I error control while enabling strong detection performance, as we saw in Proposition~\ref{prop:swl_type1} as well, ensuring a fair basis for comparison in subsequent power evaluations.

\subsection{Cross-Model Retraining Heatmaps}

We next examine how detector performance changes when the training model and test model differ. Figure~\ref{fig:retrain_heatmaps} shows the heatmap of the retraining matrix with respect to C4, XSum, and SQuAD, where each row corresponds to a training model while each column corresponds to a test model. The diagonal entries are strongest, showing that retraining on the same model family yields the best detection scores.
We train the SWL score function using the retraining procedure and  report the detection performance of our SWL on the target model family. Repeated retraining consistently improves the learned score, leading to stronger separation between the null and watermarked mixture distributions and better overall detection performance across the C4, XSum, and SQuAD settings. Among the three datasets, the same pattern is preserved, which suggests that the learned local score is not overly tied to one specific model or dataset.

\begin{figure}[H]
\includegraphics[width=0.325\linewidth]{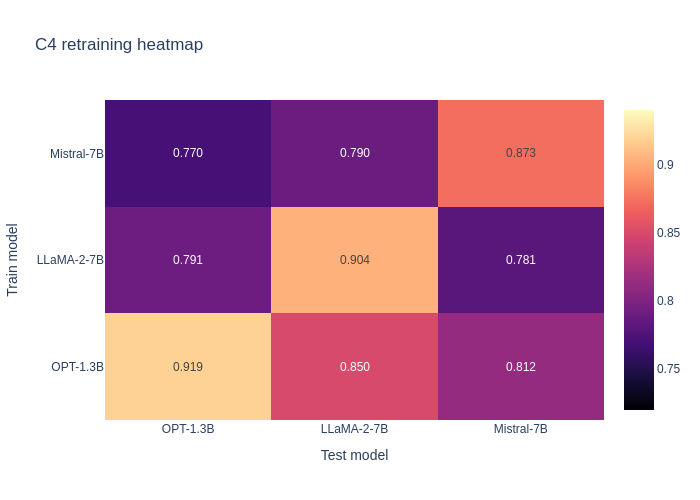}
\includegraphics[width=0.325\linewidth]{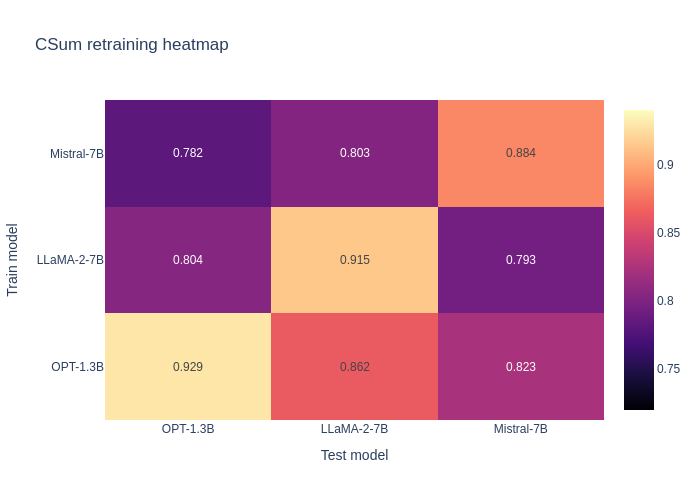}
\includegraphics[width=0.325\linewidth]{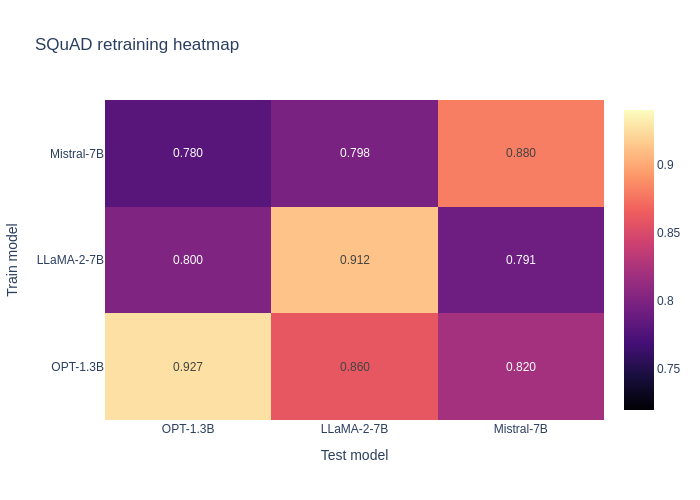}
\caption{Cross-model retraining heatmap on C4, XSum and SQuAD.}
\label{fig:retrain_heatmaps}
\end{figure}

\subsection{Score-Function Behavior}
Figure~\ref{fig:synth_h} shows the performance of the learned local score function in the synthetic and real-data scenarios, respectively. For both panels under \(H_0\), it can be seen that the proposed score functions continue to cluster close to a very flat baseline, which indicates that the estimators do not introduce spurious structure on unwatermarked text. This stability under the null is important, because it suggests that the learned score is not merely fitting noise.

Under the alternative hypothesis, however, the gap between the methods becomes clear. Across both figures, the SWL score function estimator exhibits the strongest and most consistent reduction in Type~II error as text length increases, while the competing score functions improve more slowly and remain noticeably less separated from the null regime. The synthetic plot confirms that this behavior holds under controlled conditions, whereas the real-data plot shows that the same qualitative pattern persists under model and dataset shift.

Overall, these results indicate that the learned SWL score function is stable under \(H_0\) and increasingly informative under alterative. Thus, its behavior fits precisely the criteria of a desirable local-evidence statistic. The consistency between the synthetic and real-data panels further supports the robustness of the learned score function across experimental settings.

\begin{figure}[H]
\includegraphics[width=0.5\linewidth]{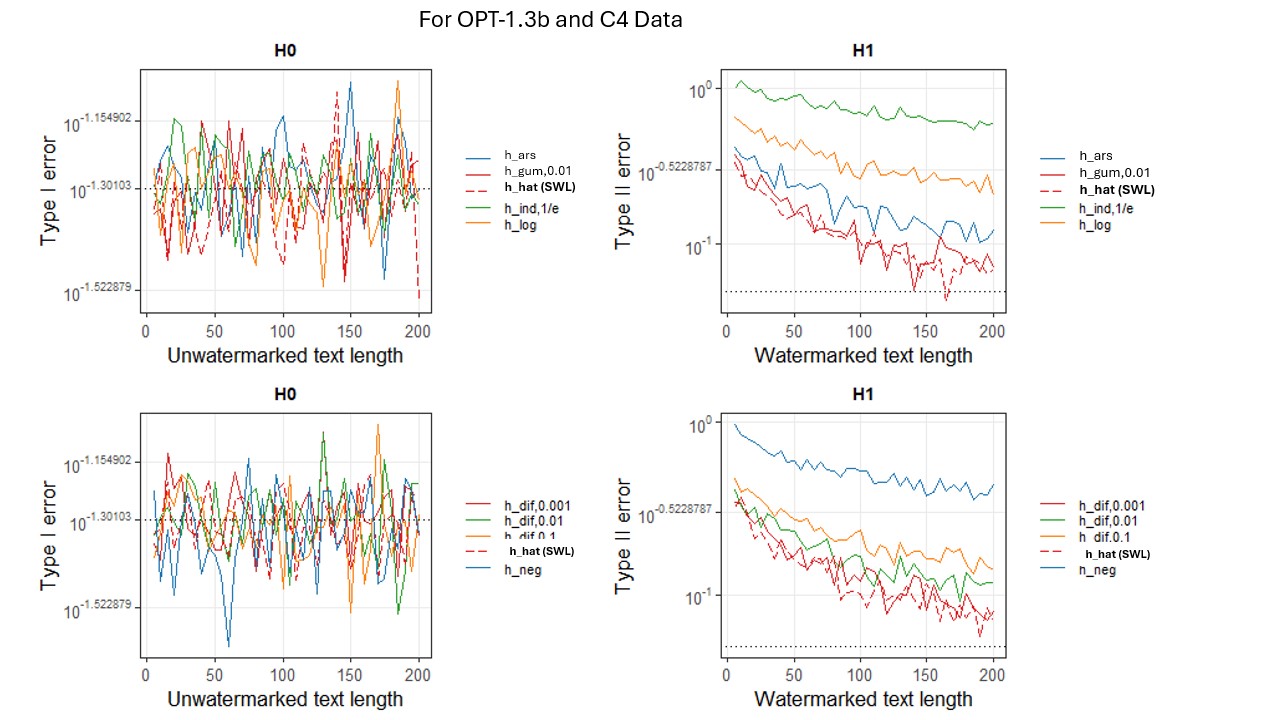}
\includegraphics[width=0.5\linewidth]{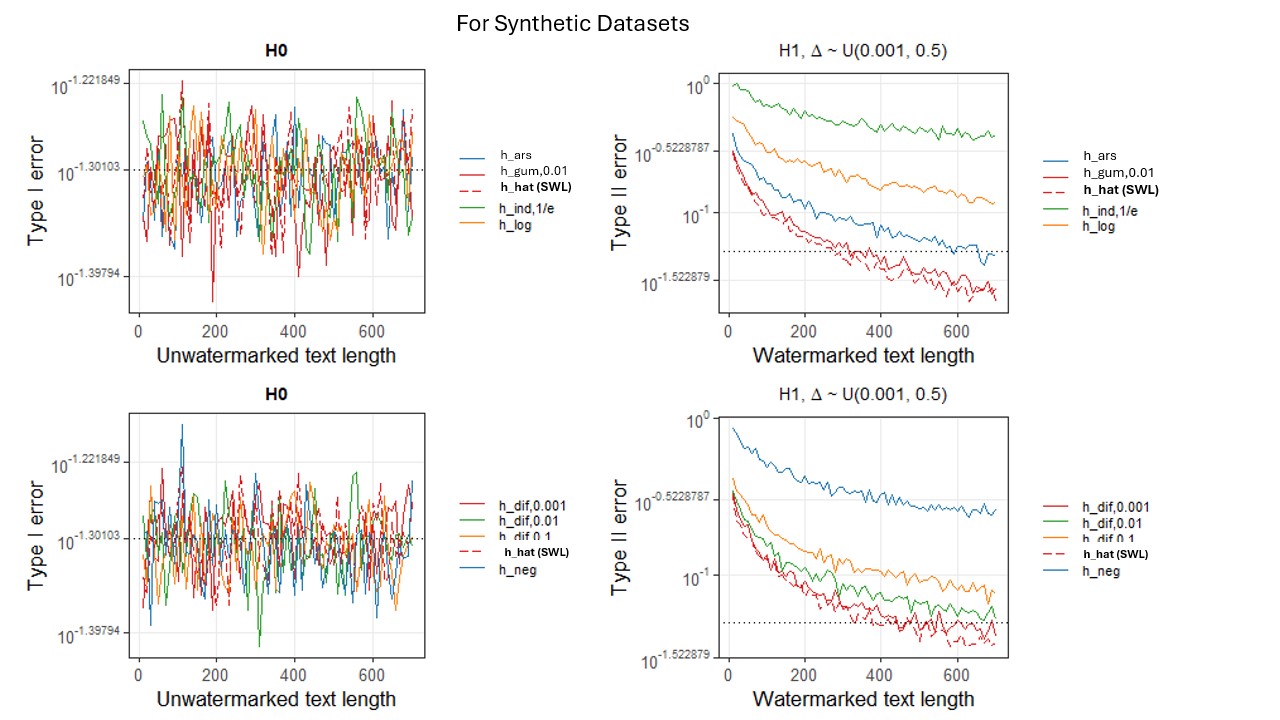}
\caption{Score-function performance study (On OPT-1.3B proxy and Synthetic Setting)}
\label{fig:synth_h}
\end{figure}